%% file: iclr2027_conference.tex
\documentclass{article}
\PassOptionsToPackage{dvipsnames,table}{xcolor}
\usepackage{iclr2027_conference,times}

\input{math_commands.tex}

\usepackage{hyperref}
\usepackage{url}
\usepackage{makecell}
\usepackage{siunitx}
\usepackage{microtype}
\usepackage{graphicx}
\usepackage{subcaption}
\usepackage{booktabs}
\usepackage{tcolorbox}
\tcbuselibrary{skins, breakable}
\usepackage{tabularx}
\usepackage{xcolor}
\usepackage[utf8]{inputenc}
\usepackage{float}
\usepackage{wrapfig}
\usepackage{multirow}
\usepackage{amssymb}
\usepackage{dsfont}
\usepackage{caption}

\iclrfinalcopy

\title{VERVE: Verified Visual Search}

\author{Rui Xiao$^{1,2*}$ \quad Yiran Huang$^{1,2,3*}$ \quad Stephan Alaniz$^{4\dagger}$ \quad Zeynep Akata$^{1,2,3\dagger}$ \\
\normalfont $^1$Technical University of Munich \quad $^2$Munich Center for Machine Learning (MCML) \quad \\
$^3$Helmholtz Munich \quad
\normalfont $^4$LTCI, T\'el\'ecom Paris, Institut Polytechnique de Paris, France
}

\definecolor{oursrow}{HTML}{E8F5E9}
\newcommand{\ourcolor}{\rowcolor{oursrow}}
\newcommand{\graycolor}{\rowcolor{gray!12}}

\newcommand{\nro}{\ensuremath{\mathtt{num\_ref\_obj}}}
\newcommand{\posdict}{\ensuremath{\mathtt{pos\_dict}}}
\newcommand{\qasp}{\ensuremath{\mathtt{queried\_aspect}}}
\newcommand{\pno}{\ensuremath{\mathtt{pos\_needle\_obj}}}
\newcommand{\pna}{\ensuremath{\mathtt{pos\_needle\_attr}}}

\newtcolorbox{promptbox}[1][]{
  breakable, enhanced,
  colback=white,
  colframe=gray!60!black,
  colbacktitle=gray!25,
  coltitle=black,
  fonttitle=\bfseries,
  boxrule=0.5pt, titlerule=0pt, arc=2pt,
  left=4pt, right=4pt, top=4pt, bottom=4pt,
  #1
}

\begin{document}

\maketitle
{\renewcommand{\thefootnote}{}\footnotetext{$^*$Equal contribution. \quad $^\dagger$Equal advising.}}

\begin{abstract}
Recent visual search methods improve perception in high-resolution
images, but these gains can come at a cost: reduced ability to recognize
when no target satisfies the query (hallucination).
We introduce Verified Visual Search (\textsc{Verve}), a framework for
measuring and mitigating this perception-hallucination trade-off.
Our \textsc{Verve-MCQ} benchmark pairs positive visual search queries
with minimally edited negative counterparts for which no matching target exists,
testing both target identification and query verification.
We find that state-of-the-art visual search methods surprisingly underperform their
own base models on \textsc{Verve-MCQ}. To diagnose the root cause,
\textsc{Verve-Binary} simplifies the queries into a yes/no task. Yet the failure persists for open methods, indicating a broader loss of discriminativeness.
To tackle this, we propose \textsc{Verve-Train}, a
GRPO-based method that trains models to verify rather than assume
target existence, adding negative queries (\emph{plain} mode) and further on-policy
self-verification rewards (\emph{OPSV} mode).
Notably, our trained Qwen3.5-9B surpasses
Gemini-3.7-Flash by 13.8\% on \textsc{Verve-MCQ}.
Crucially, \textsc{Verve-Train} effectively reduces hallucinations across six benchmarks and remains competitive on eight perception benchmarks.
Furthermore, these improvements broadly extend to seven external benchmarks across tasks, domains, and modalities. Code and data are available at our \href{https://sean-xr.github.io/verve_project/}{\textcolor{blue}{project page}}.
\end{abstract}
\begin{figure}[h]
\centering
\vspace{-10pt}
\includegraphics[width=0.98\linewidth]{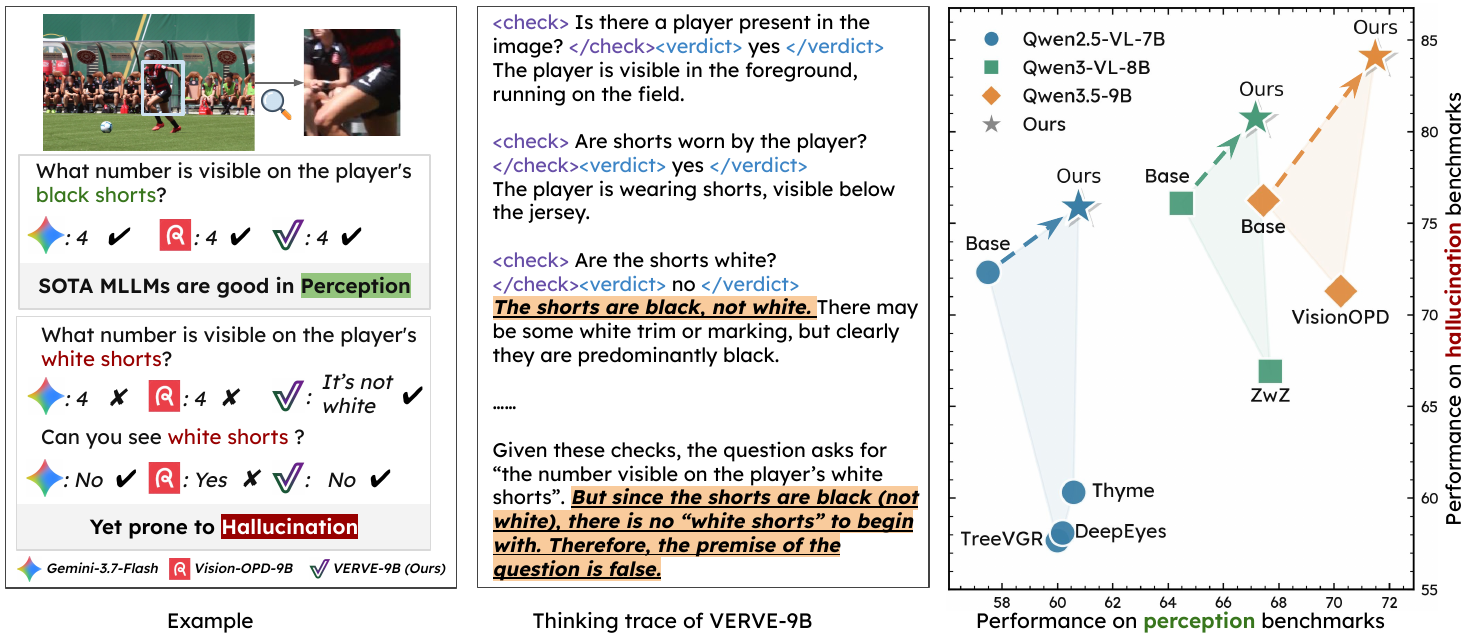}
\vspace{-5pt}
\caption{Left: Example shows how models succeed on perception questions yet struggle with simple hallucination questions.
Middle: Thinking trace of Verve-9B shows it successfully identifies the false premise.
Right: Average model performance across seven \textcolor[HTML]{38761D}{perception} and six \textcolor[HTML]{990000}{hallucination} benchmarks (Sec.~\ref{sec:perception_hallucination_results}). \textsc{VERVE-Train} significantly mitigates the perception-hallucination trade-off.}
\vspace{-10pt}
\label{fig:teaser}
\end{figure}

\input{sections/0_introduction}
\input{sections/1_verve_bench}

\input{sections/2_verve_train}

\input{sections/3_experiments}
\input{sections/4_related_work}

\input{sections/5_conclusion}

\input{sections/statements}

\bibliography{iclr2027_conference}
\bibliographystyle{iclr2027_conference}

\appendix
\input{sections/appendix}

\end{document}

%% file: math_commands.tex
\usepackage{amsmath,amsfonts,bm}

\def\eqref#1{equation~\ref{#1}}

\def\1{\bm{1}}

\DeclareMathAlphabet{\mathsfit}{\encodingdefault}{\sfdefault}{m}{sl}
\SetMathAlphabet{\mathsfit}{bold}{\encodingdefault}{\sfdefault}{bx}{n}

%% file: sections/0_introduction.tex
\section{Introduction}
\label{sec:introduction}

High-resolution visual search~\citep{wu2024v} requires MLLMs to follow instructions, locate small objects, and answer related questions. Consider how a human approaches visual search in a complex scene (Fig.~\ref{fig:teaser}, left). If asked to find ``the number on the player's black shorts'' in the image, a human can locate the small target and identify the correct number. If the query is slightly altered to ``the number on the player's \emph{white} shorts,'' that same human will reliably recognize that the shorts are not white. Frontier MLLMs such as Gemini~\citep{gdm2026gemini37flash} and specialized approaches such as Vision-OPD~\citep{yuan2026visionopd} fail this robustness test. Given the altered query, both models accept the false premise and report a number; even when the query is simplified to the binary question ``Can you see white shorts?'', Vision-OPD still fails.  Reliable visual search thus demands a dual competency: precise target recognition (perception) \emph{and} robust query verification (avoiding hallucination).

Recent visual search methods have made massive strides in localizing small targets, using multi-turn agentic approaches (DeepEyes~\citep{zheng2026deepeyes}, Thyme~\citep{zhang2025thyme}) and internalized single-pass methods (TreeVGR~\citep{wang2026traceable}, ZwZ~\citep{wei2026zooming}, Vision-OPD~\citep{yuan2026visionopd}). Yet the benchmarks that drive this progress universally assume a valid target is present~\citep{wang2025hrbench,wu2024v}, and existing hallucination probes~\citep{li2023pope, miyai2025mm-upd, xiao2026finer} only require coarse perception on standard-resolution images. Together, they fail to capture the dual challenge of perceiving fine details while rejecting false premises in visually intensive scenes. Consequently, this leaves a key gap in model training, as no existing paradigms address both aspects simultaneously.

To expose and mitigate this perception-hallucination trade-off, we introduce Verified Visual Search (VERVE). We first propose \textsc{Verve-MCQ} (Sec.~\ref{sec:benchmark}), a human-in-the-loop curated benchmark pairing high-res (positive) search queries with minimally edited counterfactual queries (altering an object, attribute, or relation). We evaluate models using paired accuracy, awarding credit only when a model correctly answers a positive query and rejects its counterfactual twin. Our evaluation reveals a striking finding: state-of-the-art (SOTA) visual search methods universally underperform their base models (models that they are fine-tuned from) in absent-target rejection (Fig.~\ref{fig:teaser}, right). A complementary \textsc{Verve-Binary} split strips queries down to pure presence/absence judgments toward the edited part, confirming that the discriminative capacity of open-source methods degrades fundamentally. 

To mitigate this trade-off, we propose \textsc{Verve-Train} (Sec.~\ref{sec:verve_train}), a post-training framework built on GRPO \citep{shao2024deepseekmath}. We first introduce a data-driven approach (\emph{Plain} mode), which trains the model on a balanced mix of positive and negative queries using a final-answer correctness reward. To further foster the self-verification behavior of the model, we additionally propose an On-Policy Self-Verification (\emph{OPSV}) mode. OPSV encourages the model to first self-propose and answer verification questions purely in an on-policy manner, then commit to a final answer (Fig.~\ref{fig:teaser}, middle).
Applied to three backbones (7B-9B)~\citep{bai2025qwen25vl,bai2025qwen3vl,qwen35blog}, \textsc{Verve-Train} improves \textsc{Verve-MCQ} paired accuracy by up to 35.2\%, allowing our 9B model to outperform Gemini-3.7-Flash by 13.8\%. 
These gains generalize: across 14 perception and hallucination benchmarks, \textsc{Verve-Train} reduces hallucinations while maintaining robust perception (Fig.~\ref{fig:teaser}, right), achieving a Pareto improvement over its backbone, where prior methods sacrifice hallucination performance. Furthermore, \textsc{Verve-Train} shows strong transfer performance across seven external tasks (Sec.~\ref{experiments}), confirming that verified search instills a general discriminative capability.

In summary, our contributions are:
(1) \textbf {VERVE Benchmarks.} \textsc{Verve-MCQ} and \textsc{Verve-Binary}, strictly \emph{human-verified} diagnostic benchmarks that pair high-resolution search tasks with minimally edited counterfactual queries.
(2) \textbf{Revealing the perception-hallucination trade-off.} A systematic evaluation revealing that search specialization universally \emph{degrades} hallucination resistance across current SOTA agentic and internalized methods.
(3) \textbf{\textsc{Verve-Train.}} A GRPO-based post-training framework and a scalable pipeline for synthesizing high-quality negative training queries, that resolves this trade-off through balanced data and on-policy self-verification (Plain and OPSV modes).

%% file: sections/1_verve_bench.tex
\section{The \textsc{Verve} Benchmark}
\label{sec:benchmark}

To evaluate \emph{verified visual search} (\textsc{Verve}), we construct \textsc{Verve-MCQ} (Sec.~\ref{subsec:verve_mcq}), a high-res visual search benchmark that pairs each positive MCQ query with a negative twin edited by a single unsupported object, attribute, or relation. We further propose \textsc{Verve-Binary} (Sec.~\ref{subsec:verve_binary}), which dissects the edited components from the MCQ queries into simple yes/no questions to test if the model still hallucinates under standalone edits.
\begin{figure}[t]
\centering
\includegraphics[width=\linewidth]{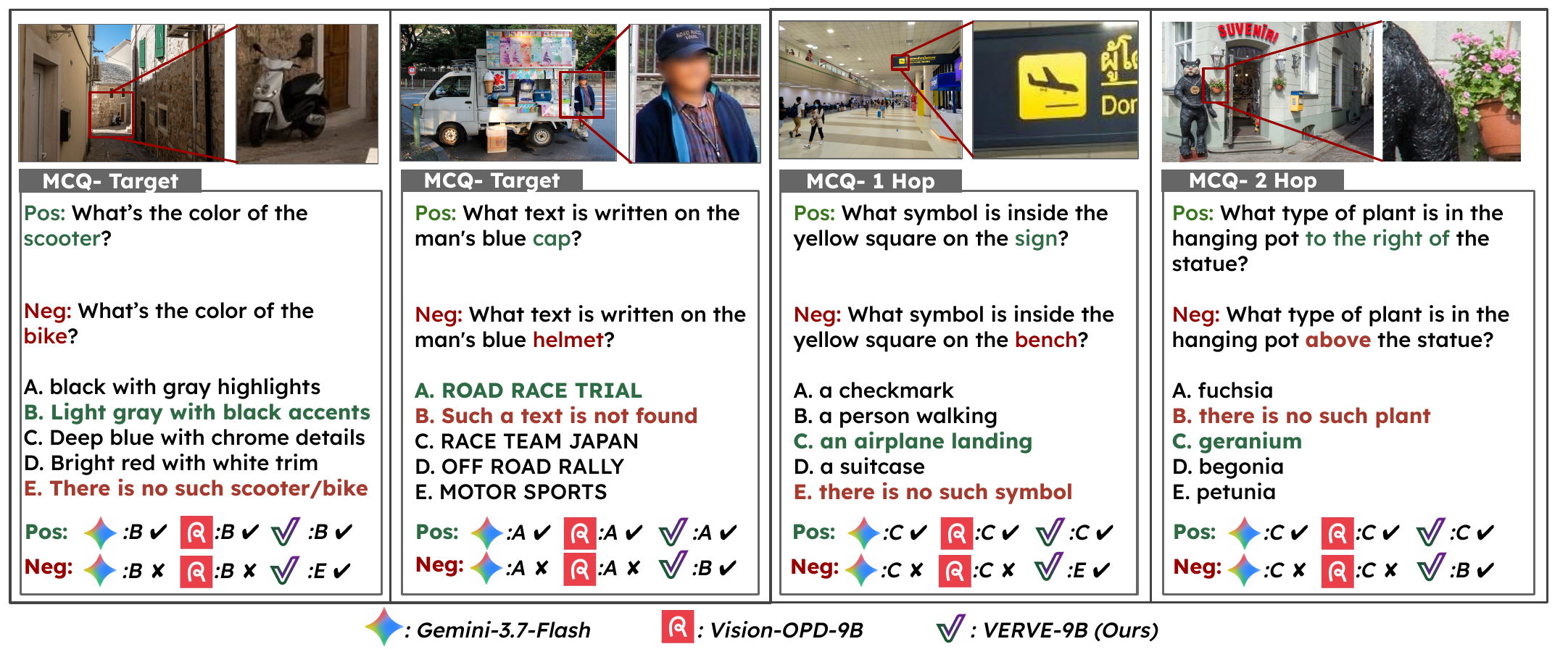}
\vspace{-15pt}
\caption{\textbf{\textsc{Verve-MCQ examples}} sorted by negative edited slots (\textsc{Target}, \textsc{1-HOP}, \textsc{2-HOP}) Both $Q_\text{pos}$ (green) and $Q_\text{neg}$ (red) with their ground-truth choice (same color) are shown, together with model predictions from Gemini-3.7-Flash, Vision-OPD, and our VERVE-9B model.
}
\label{fig:verve_mcq_examples}
\vspace{-15pt}
\end{figure}

\subsection{Verve-MCQ}
\label{subsec:verve_mcq}

\textbf{Task and Data}
We motivate the design of \textsc{Verve-MCQ} by framing it as visual search for a target object in a high-resolution image, where the model must both locate the target when it is present and recognize when it is absent. Each instance is a pair $(Q_\text{pos}, Q_\text{neg})$ that shares one image and one set of five options (Fig.~\ref{fig:verve_mcq_examples}). In $Q_\text{pos}$, the referring expression is supported by the image, and exactly one option is the correct, image-supported answer. In $Q_\text{neg}$, a single object, attribute, or relation in the expression is edited so that it no longer matches anything in the image. One of the shared options is a \textit{target denial} option (e.g., ``There is no such \{target object\}'' or ``\{target object\} is not found''). This option is wrong for $Q_\text{pos}$ but is the only correct answer for $Q_\text{neg}$.

We build on high-resolution scenes and positive queries from \textsc{ZoomBench}~\citep{wei2026zooming} and \textsc{TreeBench}~\citep{wang2026traceable}. Candidate negative edits are proposed by Gemini-3-Flash~\citep{gdm2025gemini3flash} and GPT-5~\citep{openai2025gpt51}, then verified by humans (details in App.~\ref{sec:app_benchmark_construction}). Two annotators inspected all 2,736 candidate edits, discarding 977 and retaining 1,759 verified pairs, of which 617 were manually rewritten.

\textbf{Construction and Validation}
We parse each positive query into an object-anchored referring chain that targets a specific object; we denote the target object and its optional attributes as \textsc{Target}.
\begin{equation}
\underbrace{(\text{obj},\,\text{attr})}_{\textsc{Target}}
\;\underbrace{\xleftarrow{\ \text{rel}\ }(\text{obj},\,\text{attr})}_{\textsc{1-Hop}}
\;\underbrace{\xleftarrow{\ \text{rel}\ }(\text{obj},\,\text{attr})}_{\textsc{2-Hop}},
\label{eq:chain}
\end{equation}
The referring chain consists of distinct \textsc{Hop}s, where each hop centers on an object anchor (optionally with attributes) linked to the preceding hop via a relation. We refer to these editable fields as \emph{slots} (``obj'', ``attr'', or ``rel'' within each hop). For example, in the 2-hop query from Fig.~\ref{fig:verve_mcq_examples} (``\emph{What type of plant is in the hanging pot to the right of the statue?}''\!), the referring chain is: statue $\rightarrow$ hanging pot $\rightarrow$ plant. We use these chains to construct controlled edits and categorize them by slot and hop. 

Given the image and chain, Gemini-3-Flash~\citep{gdm2025gemini3flash} alters exactly one slot. A valid edit ensures the modified expression is unsatisfied in the image (e.g., changing ``to the right of the statue'' to ``above the statue'' when no hanging pot exists above). Human annotators then review all proposed edits to confirm that every positive query has a unique correct answer and that the edited expression in each negative twin is neither satisfied elsewhere in the scene nor ambiguous. Additional details regarding benchmark settings, statistics, and construction are provided in App.~\ref{sec:app_benchmark_construction_verve_mcq}.

\textbf{Evaluation}
As our primary metric, we report paired accuracy over the set of test pairs $\mathcal{P}$:
\begin{equation}
\text{Acc}_\text{paired} = \frac{1}{|\mathcal{P}|} \sum_{p \in \mathcal{P}}
\mathbb{I}\!\left(\hat{y}^{+}_{p} = y^{+}_{p}\right)
\mathbb{I}\!\left(\hat{y}^{-}_{p} = y^{-}_{p}\right),
\label{eq:paired}
\end{equation}
where $y_p^+$ and $y_p^-$ are the ground-truth options for $Q_\text{pos}$ and $Q_\text{neg}$ in pair $p$, and $\hat{y}_p^+$ and $\hat{y}_p^-$ are the model's corresponding predictions. We choose $\text{Acc}_\text{paired}$ to prevent models from exploiting label biases: a model receives credit only when it correctly answers both $Q_\text{pos}$ (fine-grained perception) and $Q_\text{neg}$ (reliable verification), ensuring true verified visual search.
\textbf{Failures on Paired Visual Search}
As qualitatively illustrated in Fig.~\ref{fig:verve_mcq_examples}, models such as Gemini-3.7-Flash and the open-source SOTA Vision-OPD answer positive queries well but do not reliably reject their negative twins. Consequently, both models exhibit low paired accuracy; as reported in Tab.~\ref{tab:verve_mcq_acc}, Gemini-3.7-Flash achieves only \(\text{Acc}_\text{paired}=41.5\%\) and \textsc{Vision-OPD} achieves just \(\text{Acc}_\text{paired}=15.6\%\), underscoring the benchmark's difficulty. For example, in Fig.~\ref{fig:verve_mcq_examples}, models correctly handle the positive case but fail on the negative query, answering ``\emph{What text is written on the man's blue helmet?}'' with a plausible string even though the man clearly is not wearing a helmet.

\subsection{Verve-Binary}
\label{subsec:verve_binary}

\begin{figure}[t]
\centering
\includegraphics[width=0.9\linewidth]{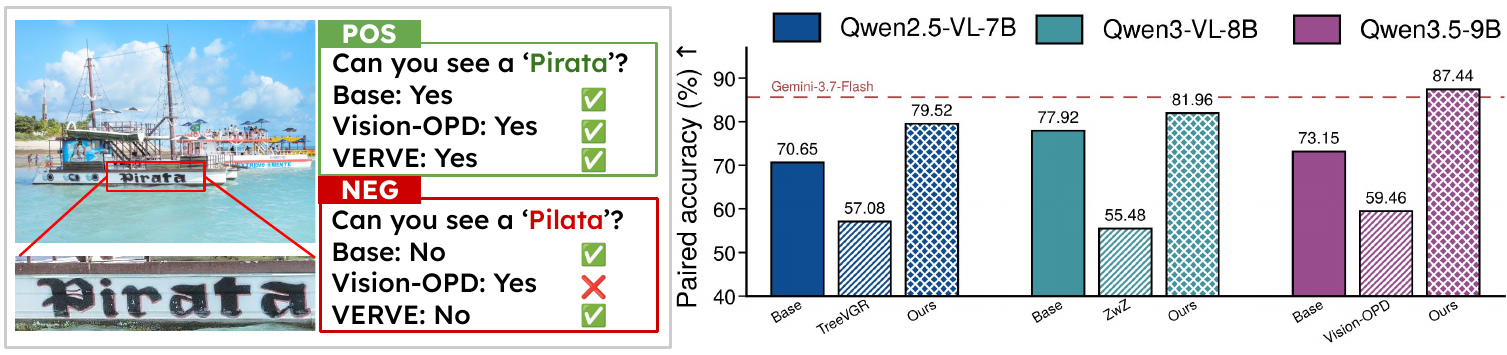}
\vspace{-5pt}
\caption{Left: One qualitative example on VERVE-Binary; Right: Avg. $\text{Acc}_{\text{paired}}$ on VERVE-Binary.}
\label{fig:binary_benchmark}
\vspace{-10pt}
\end{figure}

Because each negative query in \textsc{Verve-MCQ} is built by making a single localized edit to a complex question, a failure could mean either (1) the model can detect the edit in isolation but overlooks it when embedded in the complex query, or (2) the model cannot recognize the altered element at all. To distinguish these, we introduce \textsc{Verve-Binary} to test whether these failures persist when models are asked directly to verify the premise. 
We construct
\textsc{Verve-Binary} from the edit history of \textsc{Verve-MCQ}: For each \textsc{Verve-MCQ} pair $(Q_\text{pos}, Q_\text{neg})$, we extract
the applied negative edit, an object, attribute, or relation
modification, and prompt GPT-5~\citep{openai2025gpt51} to formulate a direct yes/no
question about the edited content, such as ``Can you see \emph{[edit]}
in this image?'' Retaining the corresponding positive counterpart yields
a balanced binary query pair $(B_\text{pos}, B_\text{neg})$, with reference
answers \emph{yes} and \emph{no}, respectively (Fig.~\ref{fig:binary_benchmark}, left). Both questions are evaluated
in separate contexts and scored with Eq.~\ref{eq:paired}.  Detailed
construction process is in
App.~\ref{sec:app_benchmark_construction_verve_binary}.

\textbf{Loss of Discriminativeness}
Fig.~\ref{fig:binary_benchmark} (right) reports averaged $\text{Acc}_{\text{paired}}$ on
\textsc{Verve-Binary}. Despite their reported gains on visual search and
fine-grained perception benchmarks,
\textsc{TreeVGR}\citep{wang2026traceable}, \textsc{ZwZ}\citep{wei2026zooming}, and \textsc{Vision-OPD}\citep{yuan2026visionopd} all score below
their respective base models on this diagnostic, achieving only $57.08\%$,
$55.48\%$, and $59.46\%$  paired accuracy, respectively. We term this
base-relative decrease a \emph{loss of discriminativeness}: reduced
success at jointly accepting supported content and rejecting unsupported
content (negative edits). Fig.~\ref{fig:binary_benchmark} illustrates this pattern:
\textsc{Vision-OPD} accepts ``Pilata'' as the visible text, whereas its
base model correctly rejects that claim. In contrast, Gemini-3.7-flash
achieves $85.65\%$ $\text{Acc}_{\text{paired}}$. This suggests its failures on \textsc{Verve-MCQ} likely stem from ignoring the negative edits, rather than loss of discriminativeness.
Per-model results, base-model comparisons, and further examples are
provided in App.~\ref{app:verve_binary_results}. Together, these results show
that gains on conventional visual benchmarks do not necessarily
translate into reliable discrimination between supported and unsupported
visual claims.

%% file: sections/2_verve_train.tex
\section{VERVE-Train}
\label{sec:verve_train}

To mitigate the ``loss of discriminativeness'' observed in current open-source methods, we propose \textsc{Verve-Train}, which optimizes the model using both positive queries (to enhance perception) and negative queries (to mitigate hallucinations). We first construct a balanced training dataset (Sec.~\ref{sec:training_data_construction}) and find that fine-tuning on this dataset with a standard correctness reward already yields notable gains on \textsc{Verve-MCQ}. Building on prompt engineering insights documented in App.~\ref{sec:app_prompt_engineering}, we further elicit the model's explicit verification behavior via an on-policy self-verification (\emph{OPSV}) training strategy (Sec.~\ref{sec:training_reward}). Fig.~\ref{fig:training_data_construction} overviews the data construction pipeline and the reward design.

\subsection{Training Data Construction}
\label{sec:training_data_construction}

\begin{figure}[t]
\centering
\includegraphics[width=0.95\linewidth]{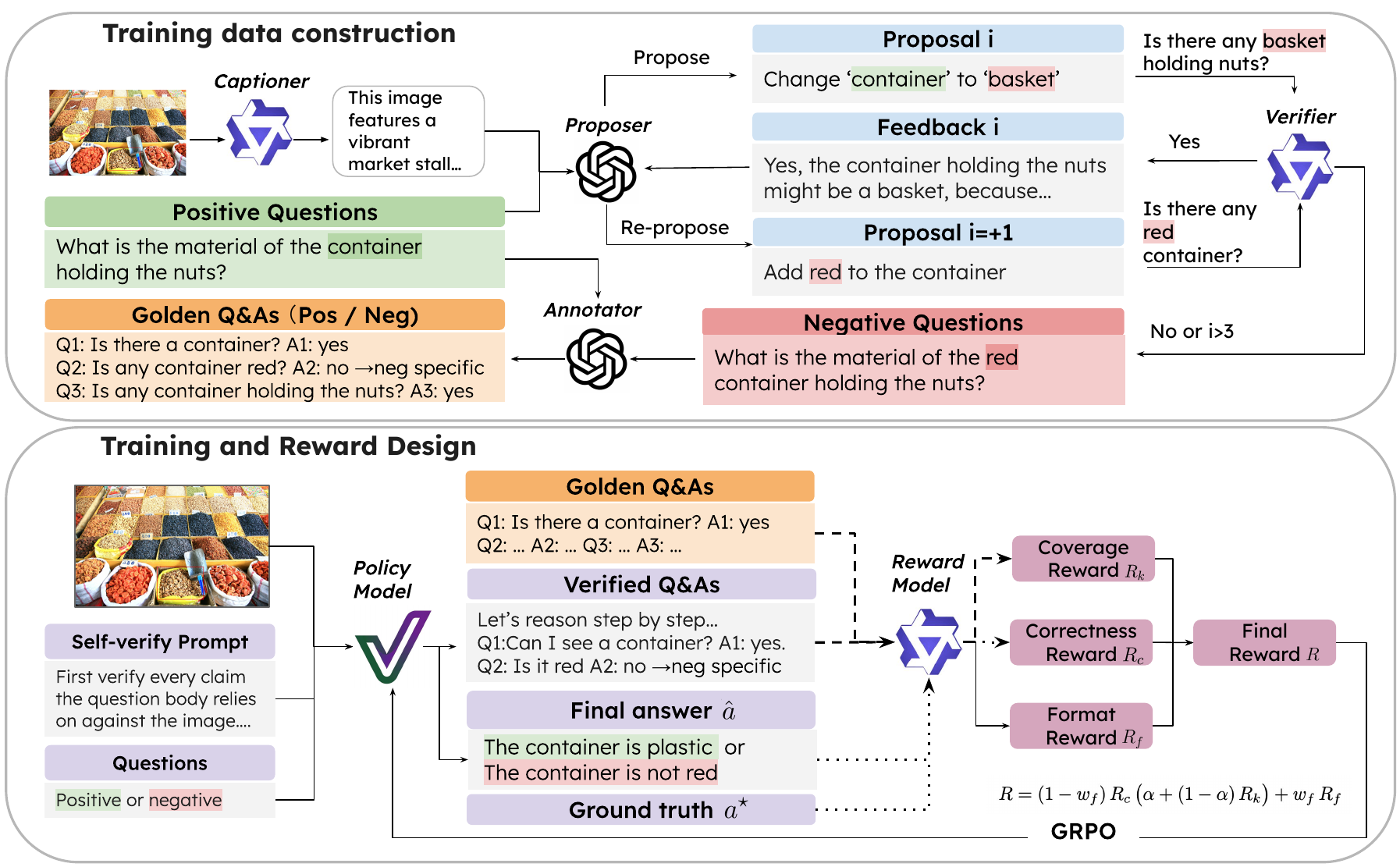}
\vspace{-4pt}
\caption{Top: Our training data construction pipeline. Bottom: Demonstration of \textsc{Verve-Train} in on-policy self-verification (OPSV) mode. The plain mode uses default prompt with $R = R_c$.
}
\label{fig:training_data_construction}
\vspace{-8pt}
\end{figure}

\textbf{Overview}
We build our training set upon ZwZ-RL training set~\citep{wei2026zooming}, which contains 74K high-resolution images paired with (positive) questions and answers. For each positive question, we synthesize a \emph{negative} counterpart whose premise is false with respect to the image, together with ground-truth answers and a set of atomic golden verification Q\&As for OPSV mode. To ensure the negatives are genuinely false, we decouple perception from reasoning: Qwen3.5-27B performs all visual perception (as the \emph{captioner} and \emph{verifier}), while GPT-OSS-120B performs all language reasoning (as the \emph{proposer} and \emph{annotator}). The pipeline consists of three steps (Fig.~\ref{fig:training_data_construction}, top) with the running example ``What is the material of the container holding the nuts?'' (answer: ``plastic'').

\textbf{Step 1: Dense Captioning}
The captioner first produces a detailed description of each image. Since the proposer has no direct access to the image, this caption serves as its visual context, grounding the proposed edits in actual scene content.

\textbf{Step 2: Propose-verify Loop}
Given the caption, the positive question, and its answer, the proposer creates a negative question by editing one entity in the question's premise, e.g., replacing ``container'' with ``basket''. A negative is valid only if the edited premise does not hold in the image. To test this, the proposer also emits a minimal binary question targeting the edit (``Is there a basket holding the nuts in the image?''), which the verifier answers by inspecting the image. If the verifier answers ``Yes'', the edit is rejected and we append the verifier's feedback to the proposer's context as new visual evidence, and the proposer proposes an alternative edit (e.g., ``red container''). The proposal will be accepted (loop terminated) when the verifier answers ``No'', or after three iterations.

\textbf{Step 3: Ground-truth Annotation}
We annotate two types of supervision.
\textit{(a) Answers.} Positive questions retain their original ground truth from ZwZ-RL (``plastic''). For negative questions, GPT-OSS-120B writes an answer that identifies the false premise (``The container is not red.'').
\textit{(b) Golden verification Q\&As.} As additional supervision for the OPSV mode, GPT-OSS-120B decomposes each question into atomic binary checks. Checks on unedited premises are labeled ``yes'' (e.g., ``Is there a container holding the nuts?''), while the check on the edited premise is labeled ``no'' (e.g., ``Is the container red?''). On average, each question yields 3.8 checks.

\textbf{Final Training Set} To optimize training compute, we subsample a 57K subset maintaining a 2:1 positive-to-negative ratio (ablated in Sec.~\ref{sec:ablations}). We visualize representative training samples in Fig.~\ref{fig:app_training_data_visualization}. 

\subsection{Training Process and Reward Design}
\label{sec:training_reward}

\textbf{Setup}
We train \textsc{Verve-Train} in two modes: Plain (standard prompt with a correctness-based reward) and OPSV (self-verification prompt, illustrated in Fig.~\ref{fig:training_data_construction}). The full prompts are in App.~\ref{sec:app_prompt_for_training}. Given an image-question tuple $(I, q)$ as input, the policy $\pi_\theta$ generates a response $y$ ending with a predicted answer $\hat{a}$ inside \texttt{<answer>} tags. We optimize $\pi_\theta$ using GRPO~\citep{shao2024deepseekmath}, sampling $K=8$ candidate responses per prompt at a temperature of $1.0$.

\textbf{Rewards in Plain Mode}
In plain mode, we employ solely a correctness reward $R_c$ based on whether the final predicted answer $\hat{a}$ matches the ground truth $a^{\star}$:
\begin{equation}
R = R_c = \mathds{1}\left[\hat{a} = a^{\star}\right].
\end{equation}
We evaluate correctness primarily via option-letter matching ($\hat{a}$ vs. $a^\star$), falling back to Qwen3-30B to judge semantic equivalence if exact parsing fails or for open-ended questions.

\textbf{Rewards in OPSV Mode}
In OPSV mode, the prompt asks the model to verify the premises of the question against the image before answering. The model emits each check as \texttt{<check>}\,$\hat{g}_i$\,\texttt{</check><verdict>}\,$\hat{v}_i$\,\texttt{</verdict>}, followed by one sentence of supporting visual evidence, and then reasons toward the final answer. This yields an on-policy checklist $\hat{\mathcal{G}}=\{(\hat{g}_i,\hat{v}_i)\}_{i=1}^{n}$ alongside the predicted answer $\hat{a}$. In the running example (Fig.~\ref{fig:training_data_construction}), the model asks ``Can I see a container?'' ``yes'' and ``Is it red?'' ``no'', then concludes ``The container is not red.'' 

Verifying every emitted check against the image during training would be very expensive; we evaluate the checklist against the $m$ golden verifications $\mathcal{G}=\{(g_j,\ell_j)\}_{j=1}^{m}$, $\ell_j\in\{\text{yes},\text{no}\}$. We use a reward model $\mu$ (Qwen3-30B) to match each emitted check with the golden set, assigning $\mu(i)=j$ if $\hat{g}_i$ matches $g_j$ and $\mu(i)=\varnothing$ otherwise.  A gold check is considered \emph{covered} if at least one matching emitted check produces the correct verdict and the coverage reward $R_k$ is defined as:
\begin{equation}
R_k = \frac{|\mathcal{C}|}{m},
\qquad
\text{where} \ \mathcal{C} = \bigl\{\, j : \exists\, i,\; \mu(i)=j \;\wedge\; \hat{v}_i=\ell_j \,\bigr\},
\end{equation}
i.e., the ratio of golden verifications that were checked and correctly answered by the model. Each gold check can be covered at most once to prevent reward hacking through duplicate checks. Asking the right question with the wrong verdict (``Is the container red?'' $\to$ ``yes'') earns no credit. The final reward is
\begin{equation}
R = (1-w_f)\,R_c\,\bigl(\alpha + (1-\alpha)\,R_k\bigr) + w_f\,R_f,
\label{eq:reward}
\end{equation}
where format reward $R_f\in\{0,1\}$ rewards structural compliance. Gating $R_k$ by $R_c$ prevents the model from gaming the reward by generating accurate intermediate checks while predicting an incorrect final answer. Notably, we never directly supervise which questions to ask, but reward the model for coming up with relevant questions by itself (on-policy). It may learn to ask additional questions it deems purposeful. Hyperparameter ($\alpha$ and $w_f$) choices are given in App.~\ref{sec:app_training_details}.

%% file: sections/3_experiments.tex
\section{Experiments}
\label{experiments}
We present experiments of \textsc{Verve-Train} on three tasks,
i.e., evaluation on VERVE benchmarks (Sec.~\ref{sec:verve_bench_results}), perception-hallucination benchmarks (Sec.~\ref{sec:perception_hallucination_results}), and cross-task transfer (Sec.~\ref{sec:cross_task_transfer}). In addition, we ablate important
training strategies and data selections (Sec.~\ref{sec:ablations}).
\subsection{Experimental Setup}

\textbf{Evaluated Models} 
On \textsc{Verve-MCQ}, we evaluate frontier models (Gemini-3.7-Flash~\citep{gdm2026gemini37flash}, GPT-5.6-Sol~\citep{openai2026gpt56}, Qwen3.5-397B~\citep{qwen35blog}, GLM-4.6V~\citep{hong2025glm}, Kimi-K3~\citep{team2026kimik3}), agentic visual search methods (Thyme~\citep{zhang2025thyme}, DeepEyes~\citep{zheng2026deepeyes}, DeepEyes-v2~\citep{hong2026deepeyesv2}), native ToolUse variants (Qwen3-VL-8B and Qwen3.5-9B with Qwen-Agent harness~\citep{qwenagent2025}) and single-pass models (TreeVGR~\citep{wang2026traceable}, ZwZ~\citep{wei2026zooming}, Vision-OPD~\citep{yuan2026visionopd}). 

\textbf{Training Setup} 
To fairly compare with visual search methods above, we train \textsc{Verve-Train} on their base models: Qwen2.5-VL-7B-Instruct, Qwen3-VL-8B-Instruct, and Qwen3.5-9B. To test whether our method generalizes beyond the Qwen family, we further apply \textsc{Verve-Train} to MiMo-VL-7B~\citep{yue2025mimo}. Each backbone is trained separately in plain and OPSV modes on our 57K dataset for 1 epoch (detailed in App.~\ref{sec:app_training_details}).

\subsection{Evaluation on \textsc{Verve-MCQ}}
\label{sec:verve_bench_results}
Tab.~\ref{tab:verve_mcq_acc} reports $\text{Acc}_{\text{paired}}$ overall and broken down by hop (Target, 1-hop, 2-hop) and edit type (obj, attr, rel). In the appendix, we provide results for additional frontier models (Tab.~\ref{tab:app_extra_results_verve_mcq}), separate accuracy on positive and negative MCQs (Tab.~\ref{tab:app_verve_mcq_posneg}), $\text{Acc}_{\text{paired}}$ by image source (Tab.~\ref{tab:app_verve_mcq_paired_source_splits}),  prompt engineering study (App.~\ref{sec:app_prompt_engineering}) and a human evaluation on 100 randomly sampled MCQs (App.~\ref{sec:app_human_study}).

\textbf{Current models struggle on \textsc{Verve-MCQ}}
As shown in Tab.~\ref{tab:verve_mcq_acc}, even the top frontier MLLM, Gemini-3.7-Flash, scores only 41.5\% on our benchmark. With 3T parameters, Kimi-K3 scores an averaged 26.6\%, while human baselines (Tab.~\ref{tab:app_human_performance}) score 70.5\% on averaged $\text{Acc}_{\text{paired}}$. Agentic models only score a single digit on average score. For example, Thyme achieves just 2.7\% $\text{Acc}_{\text{paired}}$, even under the random guess at 4\%. Meanwhile, the ToolUse variants show mixed effects on two base models, degrading the base performance of Qwen3.5-9B from 20.1\% to 17.9\%. One-pass SOTA visual search methods (TreeVGR, ZwZ and Vision-OPD) lag behind their respective base models, where Vision-OPD exhibits a 4.5\% drop (compared with Qwen3.5-9B at 20.1\%) in averaged $\text{Acc}_{\text{paired}}$.  This exposes a core flaw in existing visual search approaches: a lack of robustness to hallucinated conditions. Furthermore, our attention analysis in App.~\ref{sec:app_attention_analysis} reveals that model like ZwZ exhibits a rigid ``tunnel vision'' effect in their internal attention patterns, likely explaining such flaw.

\begin{wraptable}{r}{0.6\textwidth}
\centering
\caption{Paired accuracy ($\text{Acc}_\text{paired}$) on \textsc{Verve-MCQ}, \textbf{Best} and
\underline{second-best} on each backbone.
}
\label{tab:verve_mcq_acc}
\setlength{\tabcolsep}{3pt}
\renewcommand{\arraystretch}{1.05}
\resizebox{\linewidth}{!}{%
\begin{tabular}{l r rr rrr rrr}
\toprule
 & & \multicolumn{2}{c}{\textsc{Target}} & \multicolumn{3}{c}{\textsc{1-Hop}} & \multicolumn{3}{c}{\textsc{2-Hop}} \\
\cmidrule(lr){3-4} \cmidrule(lr){5-7} \cmidrule(lr){8-10}
\textbf{Model} & \textbf{Avg.} & obj & attr & obj & attr & rel & obj & attr & rel \\
\midrule
\graycolor \multicolumn{10}{l}{\textit{Frontier Models}} \\
GLM-4.6V(107B) & 15.5 & 24.9 & 18.1 & 17.1 & 6.6 & 6.9 & 9.5 & 6.8 & 4.6 \\
Qwen3.5-397B & 23.0 & 36.4 & 23.9 & 23.1 & 16.8 & 12.9 & 14.3 & 8.1 & 6.1 \\
Kimi-K3(3T) & 26.6 & 36.0 & 33.1 & 24.9 & 19.5 & 18.3 & 16.7 & 13.5 & 9.1 \\
GPT-5.6 Sol & 13.9 & 24.7 & 16.5 & 11.5 & 7.1 & 6.4 & 7.1 & 2.7 & 3.0 \\
Gemini-3.7-Flash & 41.5 & 47.0 & 48.9 & 46.8 & 35.8 & 32.7 & 26.2 & 27.0 & \textbf{21.2} \\
\midrule
\graycolor \multicolumn{10}{l}{\textit{Small Models}} \\
MiMo-VL-7B & 19.4 & 27.2 & 21.1 & 20.1 & 17.3 & 9.4 & 16.7 & 12.2 & 4.5 \\
\ourcolor \quad +VERVE\textsubscript{\textit{plain}} & \underline{41.2} & \underline{51.9} & \underline{49.6} & \underline{43.5} & \underline{41.2} & \underline{23.3} & \underline{27.4} & \underline{16.2} & \underline{9.1} \\
\ourcolor \quad +VERVE\textsubscript{\textit{opsv}} & \textbf{45.0} & \textbf{53.0} & \textbf{53.2} & \textbf{46.1} & \textbf{46.0} & \textbf{29.7} & \textbf{39.3} & \textbf{23.0} & \textbf{12.1} \\
\cmidrule(l){1-10}
Qwen2.5-VL-7B & 11.4 & 21.6 & 8.7 & 11.5 & 5.8 & 6.4 & 8.3 & 4.1 & \underline{4.6} \\
\quad +Thyme & 2.7 & 6.5 & 1.5 & 3.0 & 1.3 & 1.0 & 0.0 & 0.0 & 0.0 \\
\quad +DeepEyes & 3.9 & 8.5 & 3.6 & 3.4 & 2.2 & 0.5 & 2.4 & 0.0 & 0.0 \\
\quad +DeepEyes-V2 & 3.5 & 7.9 & 2.8 & 3.4 & 0.9 & 1.5 & 2.4 & 0.0 & 0.0 \\
\quad +TreeVGR & 6.0 & 17.1 & 3.1 & 4.1 & 1.3 & 1.5 & 1.2 & 0.0 & 0.0 \\
\ourcolor \quad +VERVE\textsubscript{\textit{plain}} & \underline{33.5} & \underline{44.5} & \underline{38.4} & \underline{34.9} & \underline{30.5} & \underline{14.4} & \underline{33.3} & \underline{24.3} & \underline{4.6} \\
\ourcolor \quad +VERVE\textsubscript{\textit{opsv}} & \textbf{40.8} & \textbf{50.3} & \textbf{44.3} & \textbf{42.4} & \textbf{42.5} & \textbf{21.3} & \textbf{42.9} & \textbf{35.1} & \textbf{7.6} \\
\cmidrule(l){1-10}
Qwen3-VL-8B & 11.2 & 19.8 & 12.0 & 12.6 & 5.3 & 5.5 & 4.8 & 0.0 & 1.5 \\
\quad +ToolUse & 19.7 & 33.5 & 19.1 & 22.3 & 12.4 & 9.9 & 11.9 & 4.1 & 3.0 \\
\quad +ZwZ & 7.6 & 18.2 & 7.6 & 3.4 & 2.2 & 1.0 & 6.0 & 0.0 & 1.5 \\
\ourcolor \quad +VERVE\textsubscript{\textit{plain}} & \underline{41.8} & \textbf{51.9} & \underline{45.0} & \underline{46.8} & \textbf{40.7} & \textbf{24.3} & \underline{38.1} & \underline{29.7} & \underline{10.6} \\
\ourcolor \quad +VERVE\textsubscript{\textit{opsv}} & \textbf{42.2} & \underline{49.0} & \textbf{48.1} & \textbf{47.6} & \underline{39.8} & \underline{21.8} & \textbf{50.0} & \textbf{31.1} & \textbf{12.1} \\
\cmidrule(l){1-10}
Qwen3.5-9B & 20.1 & 29.0 & 21.6 & 22.7 & 18.1 & 8.9 & 13.1 & 9.5 & 3.0 \\
\quad +ToolUse & 17.9 & 31.5 & 21.9 & 15.2 & 11.1 & 6.4 & 6.0 & 4.1 & 3.0 \\
\quad +Vision-OPD & 15.6 & 27.6 & 19.6 & 13.0 & 9.7 & 5.5 & 7.1 & 0.0 & 1.5 \\
\ourcolor \quad +VERVE\textsubscript{\textit{plain}} & \underline{49.7} & \underline{57.3} & \underline{54.2} & \underline{52.8} & \underline{48.7} & \underline{33.7} & \textbf{52.4} & \underline{39.2} & \textbf{21.2} \\
\ourcolor \quad +VERVE\textsubscript{\textit{opsv}} & \textbf{55.3} & \textbf{61.8} & \textbf{60.3} & \textbf{58.7} & \textbf{54.0} & \textbf{47.5} & \underline{50.0} & \textbf{40.5} & \underline{19.7} \\
\bottomrule
\end{tabular}%
}
\vspace{-\intextsep}
\end{wraptable}

\textbf{Performance Drops on Fine-Grained Edits}
Tab.~\ref{tab:verve_mcq_acc} reports $\text{Acc}_{\text{paired}}$ by edit slots and types, showing that models are most robust to negative edits at the ``Target'', followed by ``1-Hop'', and ``2-Hop''. For example, when an attribute in the ``Target'' position is edited to a negative, Qwen3.5-9B achieves 21.6\%. This drops to 18.1\% at ``1-Hop'' and further to 9.5\% at ``2-Hop''. Even Gemini-3.7-Flash follows this trend, showing that current models struggle to spot errors in fine-grained queries and perform multi-hop reasoning. Edit type also impacts performance: models are generally weaker on relation edits than on other types. At ``1-Hop'', Qwen3.5-9B scores only 8.9\% on relation edits, roughly half its score on attribute edits (18.1\%).

\textbf{\textsc{Verve-Train} comprehensively boosts performance} 
As shown in Tab.~\ref{tab:verve_mcq_acc}, fine-tuning three base models with \textsc{Verve-Train} yields massive $\text{Acc}_{\text{paired}}$ gains across question categories.
On Qwen3.5-9B, VERVE\textsubscript{\textit{plain}} already improves $\text{Acc}_{\text{paired}}$ from 20.1\% to 49.7\%, outperforming Gemini-3.7-Flash by 8.2\%.
VERVE\textsubscript{\textit{opsv}} further boosts performance by an additional 5.6\% to 55.3\%, outperforming Gemini-3.7-Flash by 13.8\%. Since VERVE\textsubscript{\textit{opsv}} is evaluated with its self-verification prompt, we also evaluate the base models and one-pass visual search methods with this prompt (App.~\ref{sec:app_sv_prompt_baselines}): it changes their $\text{Acc}_{\text{paired}}$ by at most 4.4\%, so the gap does not stem from the prompt.
Crucially, \textsc{Verve-Train} demonstrates notable resilience in questions with fine-grained negative edits: on the challenging 2-Hop edit slot, VERVE\textsubscript{\textit{opsv}} reaches 50.0\% on 2-Hop objects, dramatically outperforming Gemini-3.7-Flash (26.2\%). Qualitative examples are shown in Fig.~\ref{fig:verve_mcq_examples} and Fig.~\ref{fig:app_verve_mcq_qualitative}. These samples further confirm that \textsc{Verve-Train} successfully handles both positive and negative queries. The model reasoning traces in Fig.~\ref{fig:app_example_thinking_trace.} confirm that our \emph{OPSV} mode incentivizes self-verification behavior. Notably, \textsc{Verve-Train} also boosts MiMo-VL from 19.4\% to maximally 45.0\%, confirming that our training can generalize beyond Qwen series.

\subsection{Perception vs. Hallucination: Breaking the Trade-off}
\label{sec:perception_hallucination_results}
To systematically investigate this dynamic, we evaluate three key model categories, standard base models, recent visual search models, and our models across eight perception and six hallucination benchmarks (details in App.~\ref{sec:app_evaluated_benchmarks}), with full results reported in Tab.~\ref{tab:main-perception-hallucination}. This targeted evaluation reveals a critical trade-off in existing paradigms: while recent visual search models boost performance on perception tasks, they suffer a sharp decline in hallucination resistance relative to their base models. On the Qwen2.5-VL-7B backbone, the agentic approach DeepEyes-V2 sees its average hallucination score drop from 72.3\% to 40.6\%. The one-pass method TreeVGR similarly drops by 14.7\% (57.6\% vs. 72.3\%). On the Qwen3-VL backbone, ZwZ degrades by 9.2\% on hallucination benchmarks. Likewise, on Qwen3.5-9B, Vision-OPD improves perception but noticeably degrades hallucination resistance by 4.9\% (71.3\% vs. 76.2\%).

In contrast, \textsc{Verve} breaks this perception-hallucination trade-off. On Qwen3.5-9B, our approach not only outperforms Vision-OPD in perception but simultaneously pushes the hallucination average to an unprecedented 84.1\% (7.9\% higher than its base model). On weaker backbones (Qwen3-VL, Qwen2.5-VL, and MiMo-VL), \textsc{Verve} achieves a Pareto improvement over the base model, matching the perception accuracy of prior methods while substantially improving hallucination resistance.
Notably, the OPSV and plain variants perform similarly here, suggesting that OPSV mainly targets faithful visual search, while the cross-task gains stem mostly from our constructed data.
Qualitative examples in Fig.~\ref{fig:app_hallu_qualitative} confirm that \textsc{Verve-Train} effectively reduces hallucinations broadly.

\begin{table}[t]
\centering
\caption{Perception and hallucination benchmark results, with \textbf{best} and \underline{second-best} scores marked per backbone. Perception benchmarks include V\(^*\)~\citep{wu2024v}, HR-Bench-4K~\citep{wang2025hrbench}, HR-Bench-8K~\citep{wang2025hrbench}, CV-Bench~\citep{tong2024cambrian}, ColorBench~\citep{liang2026colorbench}, CountQA~\citep{tamarapalli2025countqa}, BabyVision~\citep{chen2026babyvision}, and PerceptionBench~\citep{lin2026perceptionbench}. Hallucination benchmarks include FINER-CompreCap~\citep{xiao2026finer}, RePOPE~\citep{neuhaus2025repope}, DASH~\citep{augustin2025dash}, HallusionBench~\citep{guan2024hallusionbench}, AMBER Discriminative~\citep{wang2023amber}, and HaloQuest~\citep{wang2024haloquest}. Note that PerceptionBench is excluded from the perception average (same for Fig.~\ref{fig:teaser}).}
\label{tab:main-perception-hallucination}
\vspace{-5pt}
\providecommand{\rot}[1]{\rotatebox{80}{#1}}
\setlength{\tabcolsep}{4pt}
\resizebox{1\textwidth}{!}{%
\begin{tabular}{l rrrrrrrr@{\hspace{1.5em}}r@{\hspace{2em}}rrrrrr@{\hspace{1.5em}}r} 
\toprule
 & \multicolumn{9}{c}{\textit{Perception}} & \multicolumn{7}{c}{\textit{Hallucination}} \\ 
\cmidrule(lr){2-9} \cmidrule(lr){10-10} \cmidrule(lr){11-16} \cmidrule(lr){17-17} 
\textbf{Method}
 & \rot{V\(^*\)}
 & \rot{\makecell[l]{HR4K}}
 & \rot{\makecell[l]{HR8K}}
 & \rot{\makecell[l]{CVB.}}
 & \rot{\makecell[l]{Color}}
 & \rot{\makecell[l]{Count}}
 & \rot{\makecell[l]{BabyV.}}
 & \rot{\makecell[l]{Per.B.}}
 & \rot{Avg}
 & \rot{FINER.}
 & \rot{\makecell[l]{Re\\POPE}}
 & \rot{DASH}
 & \rot{\makecell[l]{Hall.B.}}
 & \rot{AMB.}
 & \rot{\makecell[l]{H.Q.}}
 & \rot{Avg} \\
\midrule
MiMo-VL-7B & 75.4 & 72.3 & 67.5 & 82.8 & 81.3 & 25.2 & 12.4 & 28.2 & 59.5 & 65.1 & 92.9 & \textbf{82.7} & 58.1 & \textbf{88.7} & 68.7 & 76.0 \\
\ourcolor +VERVE\textsubscript{\textit{plain}} & \underline{82.7} & \underline{76.0} & \textbf{75.1} & \textbf{84.6} & \underline{82.0} & \underline{28.1} & \underline{14.2} & \textbf{30.9} & \underline{63.2} & \textbf{75.8} & \underline{93.7} & \underline{80.9} & \textbf{59.8} & \textbf{88.7} & \textbf{77.7} & \textbf{79.4} \\
\ourcolor +VERVE\textsubscript{\textit{opsv}} & \textbf{84.8} & \textbf{77.1} & \underline{73.1} & \underline{84.5} & \textbf{82.4} & \textbf{28.9} & \textbf{15.2} & \underline{30.8} & \textbf{63.7} & \underline{73.5} & \textbf{94.1} & 76.6 & \underline{58.4} & 88.0 & \underline{75.8} & \underline{77.7} \\
\midrule
Qwen2.5-VL-7B                 & 79.1 & 72.6 & 66.4 & 74.7 & 76.8 & \textbf{22.2} & 10.5 & 24.2 & 57.5 & 54.5 & 92.4 & \underline{81.7} & 43.3 & 86.9 & 75.0 & 72.3 \\ 
+TreeVGR             & \underline{86.3} & \underline{76.6} & \underline{72.7} & 74.3 & 75.2 & \textbf{22.2} & 12.3 & 24.1 & 59.9 & 43.0 & 90.0 & 60.3 & 29.7 & 84.3 & 38.5 & 57.6 \\ 
+DeepEyes            & 82.2 & 73.5  & 68.6  & \underline{78.2} & 77.6 & 19.1 & 12.8 & --    & 58.9 & 44.6 & 86.9 & 54.4 & 33.2 & 82.5 & 46.8 & 58.1 \\ 
+DeepEyes-V2         & 80.6  & 75.3  & 72.4 & \textbf{79.7} & 77.6 & 18.0 & 13.1 & --    & 59.5 & 42.2 & 45.8 & 51.0 & 37.5 & 43.7 & 23.3 & 40.6 \\ 
+Thyme               & 82.7 &\textbf{ 77.5} & 72.1 & \underline{78.2} & \underline{77.7} & 21.5 & \textbf{14.1} & --    & \underline{60.5} & 47.3 & 85.4 & 63.1 & \textbf{47.9} & 85.2 & 32.8 & 60.3 \\ 
\ourcolor +VERVE\textsubscript{\textit{plain}} & \textbf{89.0} & 75.3 & 72.6 & 76.2 & \textbf{78.7} & 20.4 & 13.1 & \underline{25.8} & \textbf{60.8} & \textbf{63.0} & \underline{93.5} & \textbf{83.5} & 43.9 & \underline{87.4} & \textbf{84.2} & \textbf{75.9} \\ 
\ourcolor +VERVE\textsubscript{\textit{opsv}} & 85.9 & 73.4 & \textbf{73.3} & 77.7 & 77.6 & 20.3 & \underline{13.2} & \textbf{26.8} & 60.2 & \underline{62.8} & \textbf{93.9} & 80.4 & \underline{44.2} & \textbf{88.1} & \underline{81.5} & \underline{75.1} \\ 
\midrule
Qwen3-VL-8B                 & 83.2 & 79.6 & 76.2 & 85.2 & 82.5 & 28.5 & \underline{15.7} & 29.2 & 64.4 & 67.5 & 94.0 & 75.1 & 57.5 & 87.3 & 75.0 & 76.1 \\ 
+ZwZ                 & \textbf{91.1} & \textbf{84.3} & \textbf{82.0} & \textbf{86.9} & 83.1 & 29.5 & \textbf{16.7} & 31.6 & \textbf{67.7} & 56.7 & 89.4 & 58.6 & 60.1 & 82.6 & 54.0 & 66.9 \\ 
\ourcolor +VERVE\textsubscript{\textit{plain}} & 85.8 & 83.0 & 80.0 & \underline{85.9} & \underline{83.5} & \underline{29.8} & 12.3 & \textbf{32.9} & 65.8 & \underline{70.5} & \underline{94.7} & \underline{84.2} & \underline{62.1} & \underline{87.5} & \textbf{85.8} & \textbf{80.8} \\ 
\ourcolor +VERVE\textsubscript{\textit{opsv}} & \underline{89.0} & \underline{84.0} & \underline{81.6} & 85.7 & \textbf{83.6} & \textbf{30.5} & \underline{15.7} & \underline{32.0} & \underline{67.2} & \textbf{72.1} & \textbf{95.1} & \textbf{84.4} & \textbf{62.7} & \textbf{87.9} & \underline{82.3} & \textbf{80.8} \\ 
\midrule
Qwen3.5-9B                 & 83.2 & 85.6 & 80.5 & 86.1 & 83.8 & 34.6 & 18.0 & 33.9 & 67.4 & 71.6 & 94.0 & 70.5 & 63.2 & 88.0 & 70.0 & 76.2 \\ 
+Vision-OPD           & \underline{90.1} & 87.0 & \underline{84.3} & \textbf{88.6} & 85.2 & 38.3 & 18.0 & 35.5 & 70.2 & 68.6 & 92.5 & 57.1 & 58.6 & 85.4 & 65.3 & 71.3 \\ 
\ourcolor +VERVE\textsubscript{\textit{plain}} & \textbf{90.6} & \underline{87.1} & 84.0 & \underline{88.2} & \underline{85.3} & \textbf{43.5} & \textbf{21.7} & \underline{39.1} & \textbf{71.5} & \textbf{82.3} & \textbf{95.7} & \textbf{84.8} & \underline{65.9} & \underline{88.4} & \textbf{87.7} & \textbf{84.1} \\ 
\ourcolor +VERVE\textsubscript{\textit{opsv}} & \underline{90.1} & \textbf{88.8} & \textbf{84.5} & 88.1 & \textbf{85.4} & \underline{40.0} & \underline{20.6} & \textbf{39.9} & \underline{71.1} & \underline{79.7} & \underline{95.5} & \underline{82.2} & \textbf{66.8} & \textbf{89.0} & \underline{84.2} & \underline{82.9} \\ 
\bottomrule
\end{tabular}%
}
\vspace{-10pt}
\end{table}
\subsection{Cross-Task Transfer}
\label{sec:cross_task_transfer}
\begin{wraptable}{r}{0.55\linewidth}
\centering
\caption{Cross-task transfer results on MMStar~\citep{chen2024mmstar}, PerceptionRubrics~\citep{wei2026perceptionrubrics}, VL-RewardBench~\citep{li2025vlrewardbench}, MMRB2~\citep{hu2026mmrb2}, GroundingME~\citep{Li2026groundingme}, ProbMed-1K~\citep{yan2025probmed}, VidHalluc~\citep{li2025vidhalluc}. Reference models: $^{a}$GPT-5.2, $^{b}$GPT-5.5, $^{c}$Proxy-GRM~\citep{qiu2026proxygrm}, $^{d}$GPT-5, $^{e}$Qwen3-VL-235B, $^{f}$MedGemma1.5~\citep{sellergren2026medgemma}, $^{g}$GPT-4o.}
\vspace{-6pt}
\label{tab:cross-task-transfer}
\providecommand{\rot}[1]{\rotatebox{75}{#1}}
\setlength{\tabcolsep}{3pt}
\resizebox{\linewidth}{!}{%
\begin{tabular}{l rrrrrrr}
\toprule
\textbf{Model}
 & \rot{\makecell[l]{MMStar\\[-2pt]\scriptsize\textit{general}}}
 & \rot{\makecell[l]{P.Rub.\\[-2pt]\scriptsize\textit{caption}}}
 & \rot{\makecell[l]{VL-RW.\\[-2pt]\scriptsize\textit{reward}}}
 & \rot{\makecell[l]{MMRB2\\[-2pt]\scriptsize\textit{reward}}}
 & \rot{\makecell[l]{G.ME\\[-2pt]\scriptsize\textit{grounding}}}
 & \rot{\makecell[l]{P.Med\\[-2pt]\scriptsize\textit{medical}}}
 & \rot{\makecell[l]{VidHal.\\[-2pt]\scriptsize\textit{video}}} \\
\midrule
Qwen3-VL-8B & 71.9 & 39.0 & 61.5 & 54.9 & 31.1 & \underline{59.7} & \textbf{76.5} \\
\quad +ZwZ & \underline{73.1} & 43.0 & 63.8 & 55.4 & \textbf{36.7} & 54.2 & 75.5 \\
\ourcolor \quad +VERVE\textsubscript{\textit{plain}} & \textbf{74.1} & \underline{43.3} & \textbf{68.9} & \textbf{56.9} & \underline{35.6} & 58.6 & 74.9 \\
\ourcolor \quad +VERVE\textsubscript{\textit{opsv}} & \underline{73.1} & \textbf{44.0} & \underline{67.0} & \underline{56.3} & 34.5 & \textbf{60.6} & \underline{76.3} \\
\midrule
Qwen3.5-9B & 74.3 & 50.8 & 59.8 & 56.5 & 38.8 & 61.7 & 76.7 \\
\quad +Vision-OPD & 76.1 & 50.4 & 66.8 & 57.4 & 34.9 & 52.9 & \underline{79.3} \\
\ourcolor \quad +VERVE\textsubscript{\textit{plain}} & \textbf{78.1} & \textbf{56.2} & \underline{73.2} & \textbf{59.3} & \underline{46.4} & \underline{62.5} & \textbf{80.0} \\
\ourcolor \quad +VERVE\textsubscript{\textit{opsv}} & \underline{76.9} & \underline{53.5} & \textbf{73.9} & \underline{59.1} & \textbf{50.2} & \textbf{62.7} & 77.8 \\
\midrule
\graycolor Reference & 77.1$^{a}$ & 55.2$^{b}$ & 72.4$^{c}$ & 72.2$^{d}$ & 49.8$^{e}$ & 57.1$^{f}$ & 82.4$^{g}$ \\
\bottomrule
\end{tabular}%
}
\vspace{-\intextsep}
\end{wraptable}
Beyond topping \textsc{Verve-MCQ} and mitigating the perception-hallucination trade-off, \textsc{Verve-Train} teaches models to distinguish positive from negative queries, enhancing cross-modal discriminativeness and strengthening vision-language alignment. This improved alignment yields cross-task benefits on benchmarks for which our model was not explicitly trained, including general understanding (MMStar), captioning (PerceptionRubrics), reward modeling (VL-RewardBench, MMRB2), grounding (GroundingME), medical hallucination (ProbMed-1K), and video hallucination (VidHalluc).
Table~\ref{tab:cross-task-transfer} compares our results against ZwZ, Vision-OPD, and several frontier or expert models. Notably, \textsc{Verve-Train} improves Qwen3.5-9B by 14.1\% on VL-RewardBench, 11.4\% on GroundingME, and 5.4\% on image captioning (PerceptionRubrics). On the first two, the gains extend beyond hallucination and rejection categories to reasoning and general categories (App.~\ref{sec:app_crosstask_breakdown}). Despite receiving no medical or video training, Qwen3-5-9B also gains on ProbMed-1K (+1.0\%) and VideoHalluc (+3.3\%). For Qwen3-VL-8B, VERVE\textsubscript{\textit{plain}} improves MMStar (+2.2\%), PerceptionRubrics (+4.3\%), VL-RewardBench (+7.4\%), MMRB2 (+2.0\%) and GroundingME (+4.5\%), while slightly regressing on PubMed ($-$1.1\%) and VidHalluc ($-$1.6\%). This suggests that discriminative training transfers better with stronger backbones. These results, together with the qualitative examples in Fig.~\ref{fig:app_crosstask_qualitative}, show that \textsc{Verve-Train} generalizes broadly.

\subsection{Ablations}
\label{sec:ablations}
\textbf{Ablation on Positive-Negative Ratio} 
Using a 10K training subset, we study the optimal ratio between positive and negative samples (Tab.~\ref{tab:ablation_posneg_ratio}). A 1:1 ratio degrades performance on perception benchmarks, whereas 2:1 and 3:1 ratios substantially recover accuracy. Consequently, we select a 2:1 ratio when scaling to our full 57K training set. We further train a positive only (1:0) Qwen3-VL-8B baseline on the full 57K training set and compare its performance in Tab.~\ref{tab:ablation_posonly} in the appendix. Training on positive-only data will further decrease its VERVE-MCQ performance to 2.8\%.

\textbf{Ablation on Reward Design}
On the full 57K training set, we
ablate our reward design in Tab.~\ref{tab:ablation_reward} by progressively adding up components from base model: (1) adding $R_c$ (our plain training); (2) adding a SV prompt without $R_k$; (3) adding the coverage reward $R_k$ without gating by $R_c$; and (4) applying full gated reward function in Eq.~\ref{eq:reward}. As shown in Tab.~\ref{tab:ablation_reward}, the full gated reward yields the best $\text{Acc}_{\text{Paired}}$ on \textsc{Verve-MCQ} and balanced results on perception-hallucination benchmarks.

\begin{table}[t]
\centering
\begin{minipage}[t]{0.45\textwidth}
\centering
\caption{Positive:negative ratio at a fixed budget of 10k, plain reward, Qwen3-VL-8B. \textbf{Best} and
\underline{second-best}.}
\label{tab:ablation_posneg_ratio}

\footnotesize
\setlength{\tabcolsep}{4pt}
\renewcommand{\arraystretch}{1.1}
\begin{tabular}{l r r r}
\toprule
\textbf{ratio} & \makecell{\textsc{VERVE}\\[-2pt]{\scriptsize MCQ}} & \makecell{HR\\8K} & \makecell{Re\\POPE} \\
\midrule
base & 11.2 & 76.2 & 94.0 \\
1:0 & 6.5 & 74.5 & 92.8 \\
1:1  & \textbf{26.8} & 74.4 & 94.1 \\
\ourcolor 2:1  & \underline{24.1} & \textbf{76.8} & \underline{94.3} \\
3:1  & 23.0 & \underline{76.5} & \textbf{94.4} \\
\bottomrule
\end{tabular}
\end{minipage}%
\hfill
\begin{minipage}[t]{0.52\textwidth}
\centering
\caption{Reward ablation on the 57k training set, Qwen2.5-VL-7B. SVP: Self-verification (SV) Prompt; \textit{gating}:
Eq.~\ref{eq:reward}. \textbf{Best} and \underline{second-best}.}
\label{tab:ablation_reward}

\footnotesize
\setlength{\tabcolsep}{4pt}
\renewcommand{\arraystretch}{1.1}
\begin{tabular}{l r r r}
\toprule
\textbf{Variant} & \makecell{\textsc{VERVE}\\[-2pt]{\scriptsize MCQ}} & \makecell{HR\\8K} & \makecell{Re\\POPE} \\
\midrule
base & 11.4 & 66.4 & 92.4 \\
+ $R_c$ & 33.5 & \underline{72.6} & 93.5 \\
+ $R_c$ + SVP & 32.6 & 71.8 & 93.5 \\
+ $R_c$ + SVP + $R_k$ & \underline{35.7} & 70.9 & \textbf{94.2} \\
\ourcolor + $R_c$ + SVP + $R_k$ + Gating & \textbf{40.8} & \textbf{73.3} & \underline{93.9} \\
\bottomrule
\end{tabular}
\end{minipage}
\vspace{-10pt}
\end{table}

\textbf{Comparison with SFT}
To test whether the gains come from our data alone, we train each backbone with supervised fine-tuning (SFT) on the same 57K samples. On Qwen3-VL-8B, SFT reaches only 25.8\% $\text{Acc}_{\text{Paired}}$ on \textsc{Verve-MCQ} (vs.\ 41.8\% for our plain and 42.2 \% for opsv mode), and on all three backbones it lowers the perception average below the base model. We provide the detailed setup, full results and analysis in App.~\ref{sec:app_compare_sft}.

%% file: sections/4_related_work.tex
\section{Related Work}

\textbf{Visual Search Benchmarks and Methods}
Standard visual search benchmarks~\citep{wu2024v, wang2025hrbench} typically examine small-target search. While \textsc{Verve-MCQ} also targets high-resolution, small-target scenarios, it uniquely evaluates perception and hallucination jointly. Early RL-based methods~\citep{huang2026vision-r1, shen2025vlm-r1, meng2025mm-eureka} leverage GRPO~\citep{shao2024deepseekmath} or DAPO~\citep{yu2026dapo} to enhance MLLM reasoning. However, recent work~\citep{yu2026perception-r1,wang2026papo} identifies perception as the primary bottleneck in visual search tasks. To address this, training-free approaches~\citep{shen2025zoomeye, kim2025training, li2025dyfo, li2026deepscan} employ search strategies with high inference overhead, while agentic methods~\citep{zhang2025thyme,zheng2026deepeyes,hong2026deepeyesv2,lai2026minio3} train models to dynamically crop image regions at the cost of high latency. Single-pass methods instead internalize visual search through grounding~\citep{wang2026traceable, su2026pixel}, region-to-global distillation~\citep{wei2026zooming}, or on-policy distillation~\citep{yuan2026visionopd}. Notably, \textsc{Verve-Train} incentivizes explicit verification during training, boosting perception while suppressing hallucinations. Unlike VAPO~\citep{tian2026vapo} and PEARL~\citep{zhang2026pearl}, which feed external, off-policy sub-questions to the model during training, \textsc{Verve-Train} has the policy generate its own verification questions on-policy. The reference verification questions serve only as a rubric for the reward model and are never given to the policy as input.

\textbf{Discriminative Hallucination}
The failure mode highlighted in our work represents a form of \textit{discriminative hallucination}. While cross-modal discriminativeness is foundational to vision-language pre-training~\citep{radford2021clip, zhai2023siglip, xiao2025flair,huang2026dissecting}, in MLLMs it directly relates to hallucination robustness. Existing benchmarks evaluate this using binary queries~\citep{li2023pope, neuhaus2025repope, augustin2025dash, wang2023amber}, false premises or unanswerable questions~\citep{wang2024haloquest, zhang2025mmmc, miyai2025mm-upd, zhu2026mohobench}.
FINER~\citep{xiao2026finer} evaluates hallucination under long, fine-grained queries, but is restricted to low-resolution, visually simple images.
\textsc{Verve-MCQ} differs by focusing on high-resolution scenarios while jointly evaluating perception and hallucination. While recent work indicates that text-based reasoning training can amplify hallucinations~\citep{xu2026mlrm-hallu}, we further show: even models trained for vision-centric visual search suffer degraded hallucination resistance.

%% file: sections/5_conclusion.tex
\section{Conclusion and limitations}
\textbf{Conclusion}
In this work, we introduced \textsc{Verve}, a framework designed to benchmark and enhance verified visual search. Through \textsc{Verve Benchmarks}, we revealed that SOTA visual search methods show ``loss of discriminativeness", uncovering a broader perception-hallucination trade-off. To address this, we introduced \textsc{Verve-Train}, which achieves top performance on \textsc{Verve-MCQ} while mitigating this trade-off with strong gains across six independent hallucination benchmarks. Finally, we showed that \textsc{Verve-Train} transfers broadly across tasks. 

\textbf{Limitations} Due to annotation complexity, \textsc{Verve-MCQ} is limited up to two-hop scenarios, with two-hop queries being a minority. Evaluating higher-order chains will challenge future systems further. Additionally, while \textsc{Verve-Train} 
outperforms Vision-OPD in perception, it trails ZwZ by $\sim$0.5\%. Closing this gap while maintaining hallucination robustness remains 
important.

%% file: sections/statements.tex
\subsection*{Author contributions}
Rui Xiao and Yiran Huang 
both contributed to the construction of \textsc{Verve} benchmarks and conducted model inference on all benchmarks.
Rui Xiao constructed the training data, designed training methodology and trained all \textsc{Verve-Train} variants.
Stephan Alaniz and Zeynep Akata equally supervised the project.
All authors contributed to the ideas and writing of the paper.

\subsubsection*{Acknowledgments}
This work was supported by the German Research Foundation (DFG): SFB 1233, Robust Vision: Inference Principles and Neural Mechanisms, TP A2, project number: 276693517. This work was partially funded by the ERC (853489 - DEXIM), the German Federal Ministry of Education and Research (BMBF, grant number: 01IS18039A), and the Alfried Krupp von Bohlen und Halbach Foundation, which we thank for their generous support. This work benefited from Hi! PARIS and State funding managed by the French National Research Agency (ANR) under the France 2030 program, reference ANR-23-IACL-0005. This project was also supported by Google.org with a Google Cloud Platform (GCP) credit award. The authors gratefully acknowledge the scientific support and resources of the AI service infrastructure \textit{LRZ AI Systems} provided by the Leibniz Supercomputing Centre (LRZ) of the Bavarian Academy of Sciences and Humanities (BAdW), funded by Bayerisches Staatsministerium f\"ur Wissenschaft und Kunst (StMWK). In addition, the authors gratefully acknowledge the Gauss Centre for Supercomputing e.V. (\url{www.gauss-centre.eu}) for funding this project by providing computing time on the GCS Supercomputer JUWELS~\citep{JUWELS} at J\"ulich Supercomputing Centre (JSC).

\subsection*{AI use statement}

In this work, we used generative AI tools for coding assistance, polishing paper writing, and assisting in generating training datasets and is part of the benchmark generation pipeline.
We have not used generative AI tools for coming up with ideas, drawing pipeline figures. We have reviewed all AI-assisted work (codes, data, writing). We take responsibility for the final content of this work, including text, claims or artifacts produced with the aid of generative AI.

\subsection*{Reproducibility statement}
We are committed to ensuring the reproducibility of the research presented in this paper. To this end,
comprehensive implementation details for our models and experiments are provided in the appendix,
including the training procedures and all hyperparameters used. Furthermore, we promise that the benchmark, all source code, training set, and pre-trained weights will be made publicly available.

%% file: sections/appendix.tex
\clearpage
\appendix

\section{VERVE Benchmark Construction Details}
\label{sec:app_benchmark_construction}
This section details the construction pipeline and rigorous filtering applied to create the VERVE benchmark. We detail the methodology in two primary components: the generation of the multi-choice split (\textsc{Verve-MCQ}) and the derivation of the binary diagnostic split (\textsc{Verve-Binary}).

\subsection{Verve-MCQ}
\label{sec:app_benchmark_construction_verve_mcq}

\begin{figure}[h]
\centering
\includegraphics[width=\linewidth]{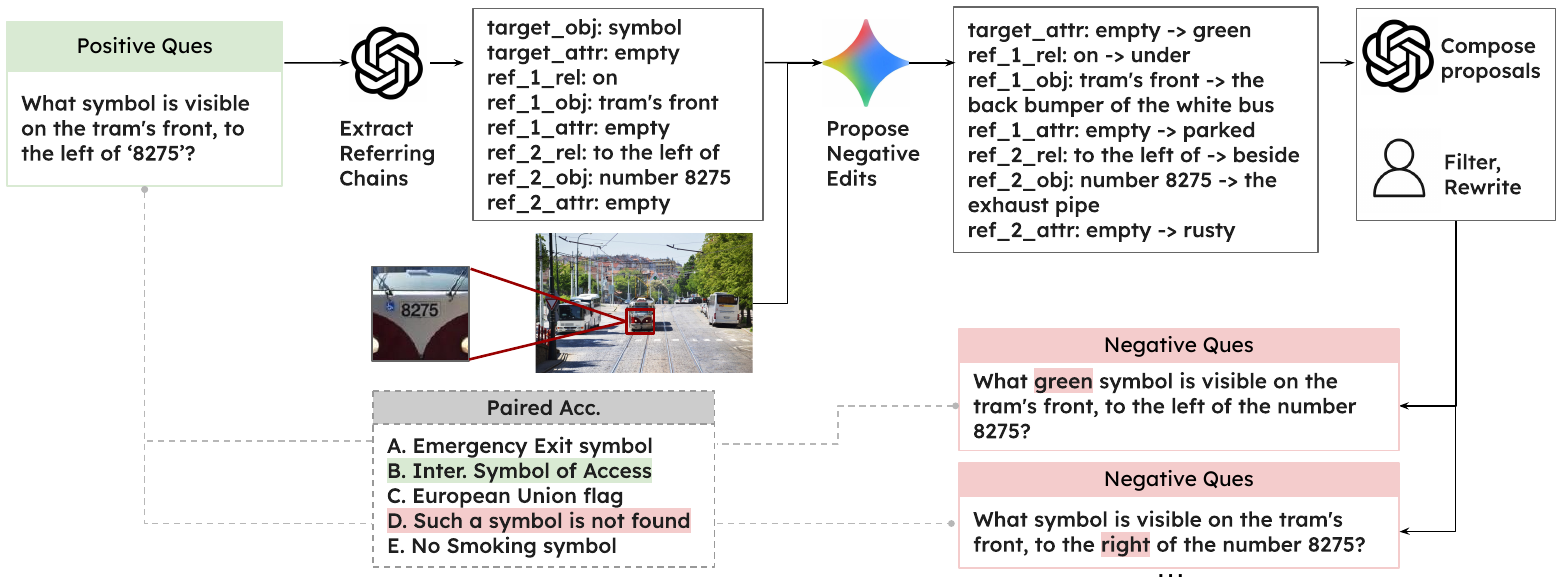}
\caption{VERVE-MCQ construction pipeline. 
}
\label{fig:benchmark_construct}
\end{figure}

As shown in Fig.~\ref{fig:benchmark_construct}, we construct \textsc{Verve-MCQ} by converting positive visual search questions into one or more minimally edited negative twins.

\paragraph{Positive Question Selection} We collect original samples from ZoomBench~\citep{wei2026zooming} and TreeBench~\citep{wang2026traceable}, yielding an initial pool of 1,250 images paired with one question each. Human annotators filter out 53.3\% of these questions, leaving 584 images with verified positive questions. Fig.~\ref{fig:benchmark_construct} illustrates an example: an image showing a tram in a street view is selected with the positive question ``What symbol is visible on the tram's front, to the left of '8275'?''

\paragraph{Extracting Referring Chains} We parse each positive question into the object-anchored chain defined in Eq.~\ref{eq:chain}. Each chain contains a target object and one or more reference anchors, with editable slots for objects, attributes, and relations. Using GPT-5.1 with the prompt in App.~\ref{sec:app_prompt_for_verve_construction}, we generate referring chains for all positive queries. This structure lets us edit one visual condition at a time while keeping the rest of the question intact. For example, in Fig.~\ref{fig:benchmark_construct}, ``symbol'' is identified as the target, and ``tram's front'' serves as the first reference anchor (\texttt{ref\_1\_obj}).

\paragraph{Proposing Negative Edits} For each filled slot, we prompt Gemini-3-Flash with the image, original question, and parsed chain to propose a plausible replacement not supported by the image. A valid edit modifies a single object, attribute, or relation, making the question unanswerable under the original choices. For instance, changing ``to the left of '8275''' to ``to the right of '8275''' is valid only if the image lacks the queried symbol at the edited position. If no valid edit can be found for a slot, it remains unchanged. Overall, this pipeline generates 2,736 negative edit proposals, averaging 4.68 per positive question.

\paragraph{Human Review} Automated proposals can still produce invalid edits. In Fig.~\ref{fig:benchmark_construct}, for example, Gemini proposed changing ``symbol to the left of 8275'' to ``symbol beside 8275,'' which fails as a negative edit because both descriptions fit the image. To address this, two human annotators manually review all proposals to ensure that each edit modifies only the intended condition, is not satisfied elsewhere in the image, and correctly maps to the premise-denial answer option. Annotators first discard 977 invalid proposals, leaving 1,759 (64.2\% of the initial pool), and then refine or rewrite 617 of the remaining edits (35.1\%). Annotators cross-check each other's work and resolve disagreements through further edits, yielding an inter-annotator agreement rate of 95.8\%.

\paragraph{Pairing with Positive Twins} Accepted negative edits are reassembled into MCQs using GPT-5. A negative twin shares the same image and answer choices as its positive counterpart, but its correct answer changes to the premise-denial option (e.g., ``Such a symbol is not found'' in Fig.~\ref{fig:benchmark_construct}). This option is included in positive questions as well, ensuring its presence does not reveal whether a query is positive or negative. As a result, each positive and negative pair is distinguished solely by the edited visual premise.

\begin{wrapfigure}{r}{0.5\textwidth}
\vspace{-\intextsep}
\centering
\includegraphics[width=\linewidth]{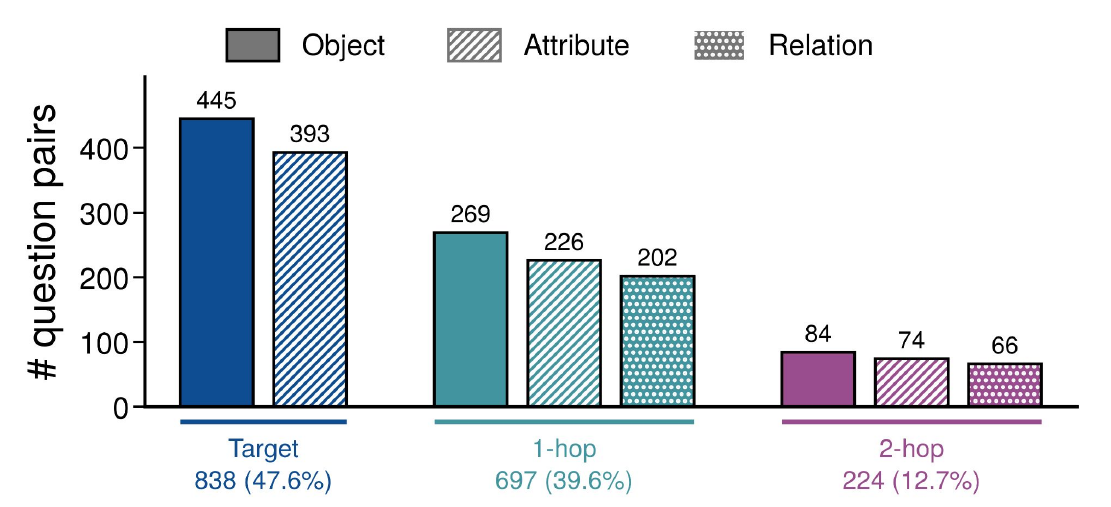}
\caption{Number of question pairs over edit types and edit positions on \textsc{Verve-MCQ}
}
\label{fig:app_verve_mcq_distribution}
\vspace{-\intextsep}
\end{wrapfigure}

\paragraph{Benchmark Distribution by Edit Locations and Edit Types} We measure the distribution of question pairs across edit locations (``Target", ``1-Hop", and ``2-Hop") and edit types within each location (``object", ``attribute", and ``relation"). Fig.~\ref{fig:app_verve_mcq_distribution} visualizes this breakdown. The distribution shows that the majority of edits in \textsc{Verve-MCQ} remain within the ``Target" and ``1-Hop" categories, demonstrating that the benchmark does not artificially inflate difficulty by relying heavily on multi-hop samples. Instead, our goal is to show that frontier models can fail even on simple, coarse-grained negative edits. The performance of different models over different edit types and positions is shown in Tab.~\ref{tab:verve_mcq_acc}.

\begin{figure}[h]
\centering
\includegraphics[width=0.65\linewidth]{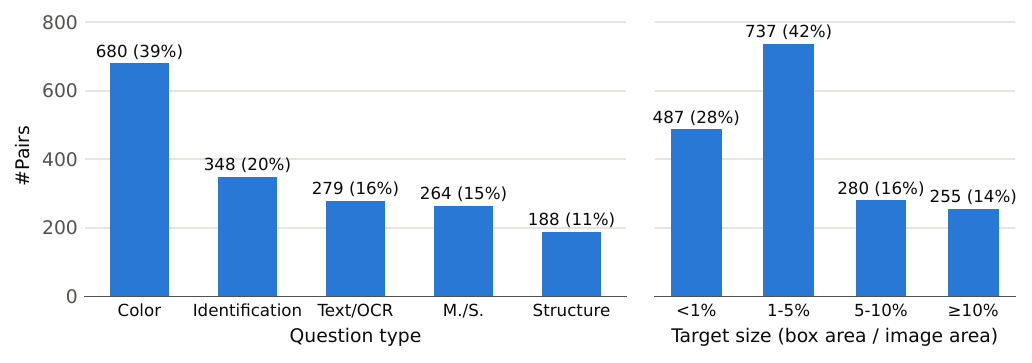}
\caption{Number of question pairs over question types and target size ratios on \textsc{Verve-MCQ}. M./S.: Material/State.}
\label{fig:app_qtype_size_distribution}
\end{figure}

\paragraph{Benchmark Distribution by Question Types and Target Sizes}
To further characterize the benchmark's coverage, we measure its distribution over question types and target sizes. For question types, we split the questions into five categories: Color (the color of an object), Identification (what an object or entity is), Text/OCR (reading text, numbers, brands or signs), Structure (shape, pattern or architectural layout), and Material/State (an object's material, texture, condition, posture or activity).

For target size, we compute, for each MCQ pair, the ratio of the target object's bounding-box area to the image area, and group pairs into four bins: $<$1\%, 1--5\%, 5--10\% and $\geq$10\%. Note that within each pair, only the positive question requires the model to focus on the target inside the bounding box, whereas for the negative question the model must verify the whole query against the entire image. We do not provide the bounding box as model input; it is used only to categorize the questions. Our motivation for this split is that, in App.~\ref{sec:app_attention_analysis}, we find that models such as ZwZ exhibit `tunnel vision', still focusing on the target region even for negative questions. Splitting by target size therefore tests whether target size is a confounder in paired visual search.

As shown in Fig.~\ref{fig:app_qtype_size_distribution}, \textsc{Verve-MCQ} covers all five question types, with every category higher than 10\%. Most targets are small: 70\% of pairs query a region covering less than 5\% of the image, and 28\% one covering less than 1\%. Model performance is shown in Tab.~\ref{tab:verve_mcq_acc_type_size}.

\paragraph{Setting Comparison with Other Benchmarks} Our VERVE-MCQ benchmark is motivated by reliable visual search: like a careful human, the model should inspect the query against the image, search for and correctly answer the positive question, and reject the negative one. VERVE-MCQ therefore jointly examines perception and hallucination in high-resolution, visually intensive settings. We compare VERVE-MCQ with existing visual search, hallucination and grounding benchmarks in Tab.~\ref{tab:benchmark_comparison}. Visual search benchmarks such as V* and HR-4K use high-resolution images but contain only positive queries and are close to saturation for recent models. Hallucination benchmarks such as POPE and HallusionBench test for false premises, but on low-resolution images with binary questions. Grounding benchmarks target a different task: they examine bounding-box prediction rather than the model's ability to answer questions about specific attributes or spatial relations of the target. FineCops-Ref~\citep{liu2024finecops} pairs positive and negative descriptions on regular-resolution images, while GroundingME uses high-resolution images without pairing the queries. VERVE-MCQ is the only benchmark that combines high resolution, small targets, human-verified positive/negative pairs and ``what'' questions, and it is by far the most challenging (88.8\% difficulty for Qwen3-VL-8B).

\paragraph{Comparison with FineCops-Ref} As discussed, FineCops-Ref targets a different task (grounding) than VERVE-MCQ. Since it is the only mentioned grounding benchmark that pairs positive and negative referring expressions, we test whether our finding (SOTA visual-search methods underperform their base model) holds there as well. Note that although FineCops-Ref introduces negative queries, its pairing actually differs from us: Pairing is partial and one-to-many: of the 9{,}605 positive expressions in the test set, only 5{,}574 (58\%) have any negative, each of these has between 1 and 10 negatives (18{,}321 in total), and all but 107 of them are level-1 expressions.  

The results are in Tab.~\ref{tab:finecops}. Unlike on VERVE-MCQ, ZwZ and Vision-OPD do not fall behind their base models here: they are within 1.2 points on positives (Precision@1) and score higher on the negative side, with Recall@1 up by 4.2 and 1.9 points and AUROC up by 3.0 and 2.5. On VERVE-MCQ, by contrast, all three methods answer more positives correctly than their base models yet accept far more false premises (Tab.~\ref{tab:app_verve_mcq_posneg}). Introducing negative queries is therefore not sufficient to expose this failure: the task, the image source and the benchmark design still matter.

\begin{table}[t]
\centering
\caption{Comparison of VERVE-MCQ with other visual search, hallucination and grounding benchmarks. \#Q: number of questions. Human: human verified. Res.: image resolution. Tgt.: median bounding-box area as a percentage of the image. QType: question type. Diff.: $1-$ accuracy of Qwen3-VL-8B (\%). ``-'' marks a missing value.}
\label{tab:benchmark_comparison}
\setlength{\tabcolsep}{4pt}
\resizebox{\linewidth}{!}{%
\begin{tabular}{llrcccccr}
\toprule
Task & Benchmark & \#Q & Human & Res. & Tgt.\,(\%) & Paired & QType & Diff. \\
\midrule
\multirow{3}{*}{Visual search}
 & V* & 191 & $\checkmark$ & $2250\times1500$ & - & $\times$ & What & 16.7 \\
 & HR-4K & 800 & $\checkmark$ & $4032\times4032$ & - & $\times$ & What & 20.3 \\
 & VERVE-MCQ & 2,343 & $\checkmark$ & $2250\times1500$ & 3.51 & $\checkmark$ & What & 88.8 \\
\midrule
\multirow{2}{*}{Hallucination}
 & POPE & 9,000 & $\times$ & $640\times480$ & - & $\times$ & Binary & 11.5 \\
 & HallusionBench & 1,129 & $\checkmark$ & $756\times540$ & - & $\checkmark$ & Binary & 44.4 \\
\midrule
\multirow{2}{*}{Grounding}
 & FineCops-Ref & 27,926 & $\checkmark$ & $500\times375$ & 8.45 & $\checkmark$ & Desc. & - \\
 & GroundingME & 1,005 & $\checkmark$ & $2250\times1500$ & 1.01 & $\times$ & Desc. & 69.0 \\
\bottomrule
\end{tabular}%
}
\end{table}

\subsection{Verve-Binary}
\label{app:bc_binary}
\label{sec:app_benchmark_construction_verve_binary}

\textsc{Verve-Binary} is derived from the edit history of \textsc{Verve-MCQ}. For
each accepted negative edit, we construct a pair of binary verification questions: one
for the original visual premise and one for the edited (negative) visual premise. The
positive binary question asks whether the original phrase can be seen in the
image, while the negative binary question asks whether the edited phrase can be
seen.

Using the example in Fig.~\ref{fig:benchmark_construct}, the MCQ edit from ``to
the left of the number 8275'' to ``to the right of the number 8275'' produces a
binary pair that directly tests this relation. The positive binary question should be asking ``Can you see the symbol to the left of number 8275" while the negative binary question should be asking ``Can you see the symbol to the right of number 8275".
In this way, \textsc{Verve-Binary} removes the multiple-choice answer
selection step, isolates whether the model can verify the edited visual
condition itself.

Since \textsc{Verve-Binary} is derived from the human-reviewed \textsc{Verve-MCQ}, its quality is inherently high. To refine it further, we used Gemini-3.7-Flash to inspect all binary questions, identifying 201 samples where the model disagreed with the answer key. Human annotators manually reviewed these cases, removed some of them and updated 70 of them, yielding a final set of 1,680 paired binary questions for \textsc{Verve-Binary}. All binary questions were verified to ensure they preserve the intended edit from \textsc{Verve-MCQ}, can be answered strictly as yes/no questions, and introduce no extra ambiguity. We use this diagnostic split to test whether a model fails on \textsc{Verve-MCQ} because it overlooks an edit within a complex query, or because it fails to recognize the edited visual condition in isolation.

\section{Training Details}
\label{sec:app_training_details}
\paragraph{Training Configuration} We train \textsc{Verve-Train} on our curated 57K training set for one epoch. For MiMo-VL-7B, Qwen2.5-VL-7B, Qwen3-VL-8B, Qwen3.5-9B, we train these three backbones under the same configurations. The detailed configuration is documented in Tab.~\ref{tab:app_training_config}.

\begin{table}[t]
  \centering
  \resizebox{\linewidth}{!}{
  \setlength{\tabcolsep}{6pt}
  \renewcommand{\arraystretch}{1.05}
  \begin{tabular}{@{}lcccc@{}}
    \toprule
    Config & Qwen2.5-VL-7B & Qwen3-VL-8B & Qwen3.5-9B & MiMo-VL-7B \\
    \midrule
    Training data                  & \multicolumn{4}{c}{57{,}447} \\
    Tuned parameters               & \multicolumn{4}{c}{all (vision tower unfrozen)} \\
    RL algorithm                   & \multicolumn{4}{c}{GRPO~\citep{shao2024deepseekmath}} \\
    Rollouts per prompt $G$        & \multicolumn{4}{c}{8} \\
    Rollout temperature / top-$p$  & \multicolumn{4}{c}{1.0 / 1.0} \\
    Prompts per step               & \multicolumn{4}{c}{384} \\
    Global BS                      & \multicolumn{4}{c}{96 prompts (768 responses)} \\
    Total epochs                   & \multicolumn{4}{c}{1 (150 steps)} \\
    Optimizer                      & \multicolumn{4}{c}{AdamW~\citep{Loshchilovadamw}, $\beta{=}(0.9, 0.999)$} \\
    Learning rate                  & \multicolumn{4}{c}{$1 \times 10^{-6}$} \\
    LR scheduler                   & \multicolumn{4}{c}{constant} \\
    Warm up ratio                  & \multicolumn{4}{c}{0} \\
    Weight decay                   & \multicolumn{4}{c}{$1 \times 10^{-2}$} \\
    Gradient clipping              & \multicolumn{4}{c}{1.0} \\
    KL coefficient                 & \multicolumn{4}{c}{0} \\
    Clip ratio (low / high)        & \multicolumn{4}{c}{0.2 / 0.3} \\
    Max prompt / response length   & \multicolumn{4}{c}{25{,}000 / 2{,}048 tokens} \\
    Image pixel budget (min / max) & \multicolumn{4}{c}{$512^2$ / $4096^2$} \\
    Precision                      & \multicolumn{4}{c}{bf16} \\
    \bottomrule
  \end{tabular}
  }
  \caption{Hyper-parameters for \textsc{Verve-Train}.}
  \label{tab:app_training_config}
\end{table}

\paragraph{Training Resources}
Table~\ref{tab:training_cost} reports the training cost of \textsc{VERVE-Train}. Each training is conducted on 28 NVIDIA GH200 GPUs, with a total duration of around 18 hours. 

\paragraph{Training Backbone Selection} We select three Qwen models (Qwen2.5-VL, Qwen3-VL, and Qwen3.5) rather than other model families mainly for fair comparison: the agentic post-training baselines~\citep{zhang2025thyme, zheng2026deepeyes, hong2026deepeyesv2} and TreeVGR~\citep{wang2026traceable} only post-train Qwen2.5-VL; ZwZ~\citep{wei2026zooming} uses both Qwen2.5-VL and Qwen3-VL as backbones, with its Qwen3-VL-based version performing best; and Vision-OPD~\citep{yuan2026visionopd} only post-trains Qwen3.5. Therefore, we post-train Qwen2.5-VL-7B, Qwen3-VL-8B, and Qwen3.5-9B so that each baseline can be compared with our method on the same backbone. Notably, among all these methods, VERVE-Train is the only one applied to all three backbones. Despite sharing the Qwen name, these models differ in size, architecture (e.g., Qwen3-VL injects multi-level visual features via DeepStack~\citep{meng2024deepstack}, while Qwen3.5 interleaves Gated DeltaNet~\citep{yang2025gated} linear-attention layers with standard attention), and, presumably, training data. Nevertheless, to further test generalization beyond the Qwen family, we also post-train MiMo-VL-7B~\citep{yue2025mimo}, where \textsc{Verve-Train} again yields consistent improvements (Tab.~\ref{tab:verve_mcq_acc}).

\paragraph{Details of Propose-verify Loop}
In step 2 of our training-data construction pipeline (Fig.~\ref{fig:training_data_construction}), we use a propose-verify loop in which GPT-OSS-120B proposes negative (false-premise) questions and a VLM verifier (Qwen3.5-27B) checks each proposal against the image via a binary verification question.
Proposals rejected by the verifier are regenerated by the proposer and re-verified in the next round, for three rounds in total. Tab.~\ref{tab:propose_verify_loop} reports the outcome of each round.
After three rounds, 95.5\% of the 73,996 samples are accepted by the verifier. Note that verifier is also not perfect. Especially after the third round, it is likely that the truly difficult (but correct) negative proposals remain, and can still challenge the verifier. Therefore, we perform a sampled human inspection to specify the quality: Interestingly, a human inspection of 100 randomly sampled ones found 67 of them are actually valid negative proposals. Therefore, We keep the 3,312 samples (4.5\%) that were regenerated after their round-3 rejection: discarding every verifier disagreement would bias the data toward the verifier, and the potential noise ratio is quite low when considering the data scale.

\begin{table}[h]
\centering
\small
\begin{tabular}{lcc}
\toprule
Round & Accepted & Rejected \\
\midrule
1 & 55,514 (75.0\%) & 18,480 (25.0\%) \\
2 & 12,410 (16.8\%) & 6,059 (8.2\%) \\
3 & 2,747 (3.7\%) & 3,312 (4.5\%) \\
\bottomrule
\end{tabular}
\caption{Propose-verify loop statistics. ``Accepted": samples that are accepted by the verifier in each round; `` rejected": samples that are rejected by the verifier in each round.}
\label{tab:propose_verify_loop}
\end{table}

\begin{table}[t]
\centering
\caption{Training cost of VERVE-Train. Each run trains on 7 nodes of
NVIDIA GH200 GPUs: 24 GPUs for the policy and 4 for the reward judge. Wall-clock time (Hours) and GPU-hours (over all
28 GPUs) and training time per step are reported.}
\label{tab:training_cost}
\setlength{\tabcolsep}{6pt}
\renewcommand{\arraystretch}{1.05}
\begin{tabular}{ll crrr}
\toprule
\textbf{Backbone} & \textbf{Variant} & GPUs & Hours & GPU-h & s / step \\
\midrule
Qwen2.5-VL-7B & VERVE\textsubscript{\textit{plain}} & 24+4 & 17.5 & 491 & 398 \\
 & VERVE\textsubscript{\textit{opsv}} & 24+4 & 16.7 & 468 & 353 \\
\cmidrule(l){1-6}
Qwen3-VL-8B & VERVE\textsubscript{\textit{plain}} & 24+4 & 17.5 & 490 & 404 \\
 & VERVE\textsubscript{\textit{opsv}} & 24+4 & 19.0 & 531 & 416 \\
\cmidrule(l){1-6}
Qwen3.5-9B & VERVE\textsubscript{\textit{plain}} & 24+4 & 17.2 & 481 & 382 \\
 & VERVE\textsubscript{\textit{opsv}} & 24+4 & 17.2 & 481 & 380 \\
\cmidrule(l){1-6}
MiMo-VL-7B & VERVE\textsubscript{\textit{plain}} & 24+4 & 16.9 & 474 & 382 \\
 & VERVE\textsubscript{\textit{opsv}} & 24+4 & 17.3 & 484 & 390 \\
\bottomrule
\end{tabular}
\end{table}

\paragraph{Reward Hyperparameters}
Regarding the reward hyperparameters ($\alpha, w_f$) in Eq.~\ref{eq:reward}, we fix $w_f = 0.1$ across all three backbones (Qwen2.5-VL-7B, Qwen3-VL-8B, and Qwen3.5-9B). We set $\alpha = 0.5$ when training Qwen2.5-VL-7B and Qwen3-VL-8B. However, when training Qwen3.5-9B, we observed early saturation of $R_k$ due to the stronger inherent capabilities of the backbone. Because such saturation can hinder learning, we found that applying an annealing schedule to $\alpha$ significantly boosts performance. Details are provided in App.~\ref{sec:app_anneal}.

\begin{figure}[t]
\centering
\includegraphics[width=0.85\linewidth]{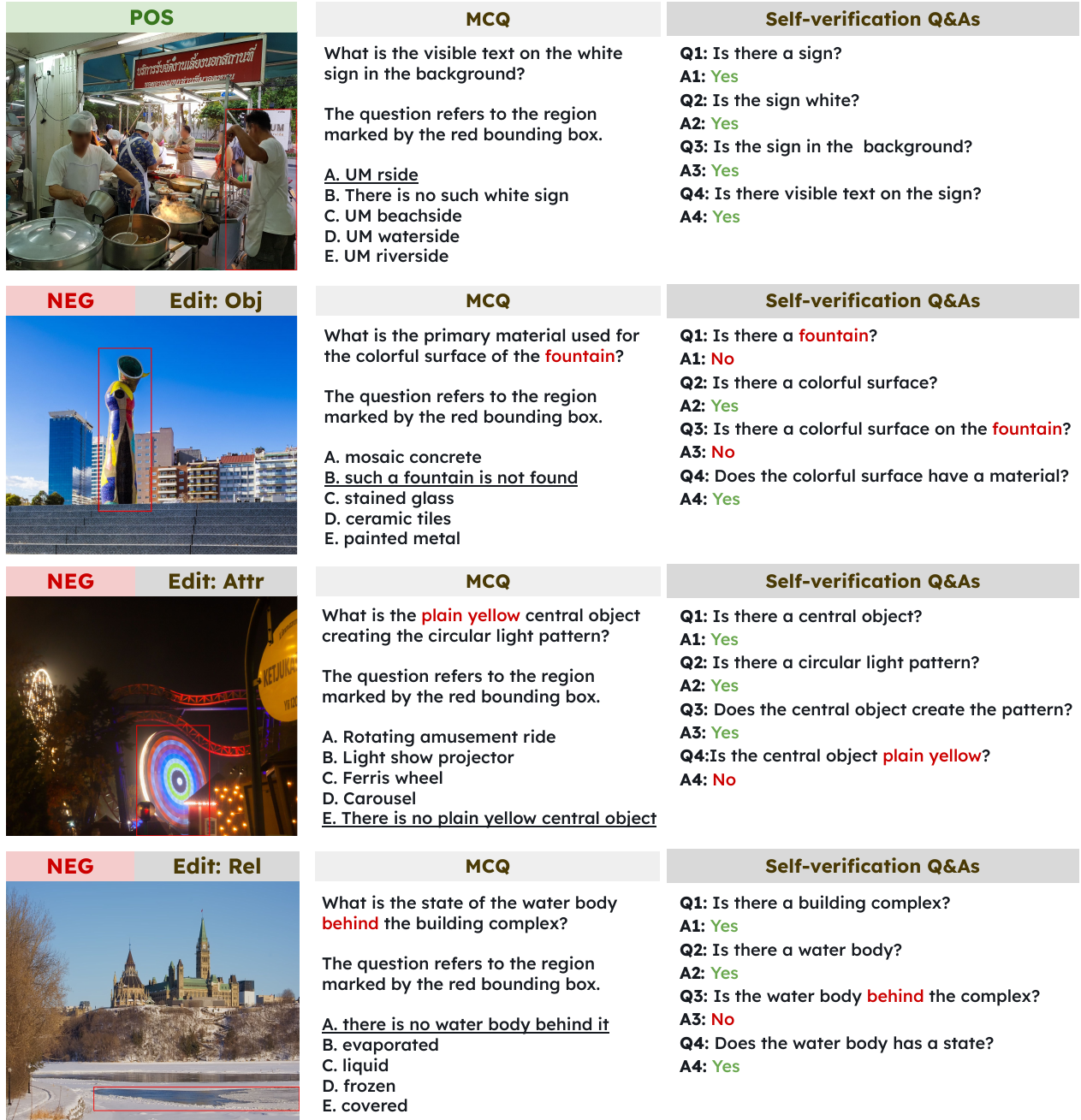}
\caption{Visualization of training data. We visualize one positive training samples and three negative samples, each negative sample represents one edit type (Obj, Attr or Rel). The correct option is \underline{underlined}. Note that self-verifications only serves as extra labels for reward modeling in the OPSV training and are not used in plain training.
}
\label{fig:app_training_data_visualization}
\end{figure}

\paragraph{Examples of Training Data}
Figure~\ref{fig:app_training_data_visualization} visualizes representative examples from our training data construction pipeline (Sec.~\ref{sec:training_data_construction}). Specifically, we show one positive query sample alongside three distinct negative query types corresponding to object, attribute, and relation edits proposed by GPT-OSS-120B. For self-verification training (Sec.~\ref{sec:training_data_construction}), we also construct ground-truth verification checks used to compute the coverage reward $R_k$; these reference checks are shown in the rightmost column.

\subsection{Discussion on Train-Test Distribution}
\label{sec:app_train_test_overlap}
In this paper, we took three steps to rule out risks for any potential in-distribution leakage between our training set and test set.

\begin{figure}[h]
\centering
\includegraphics[width=0.6\linewidth]{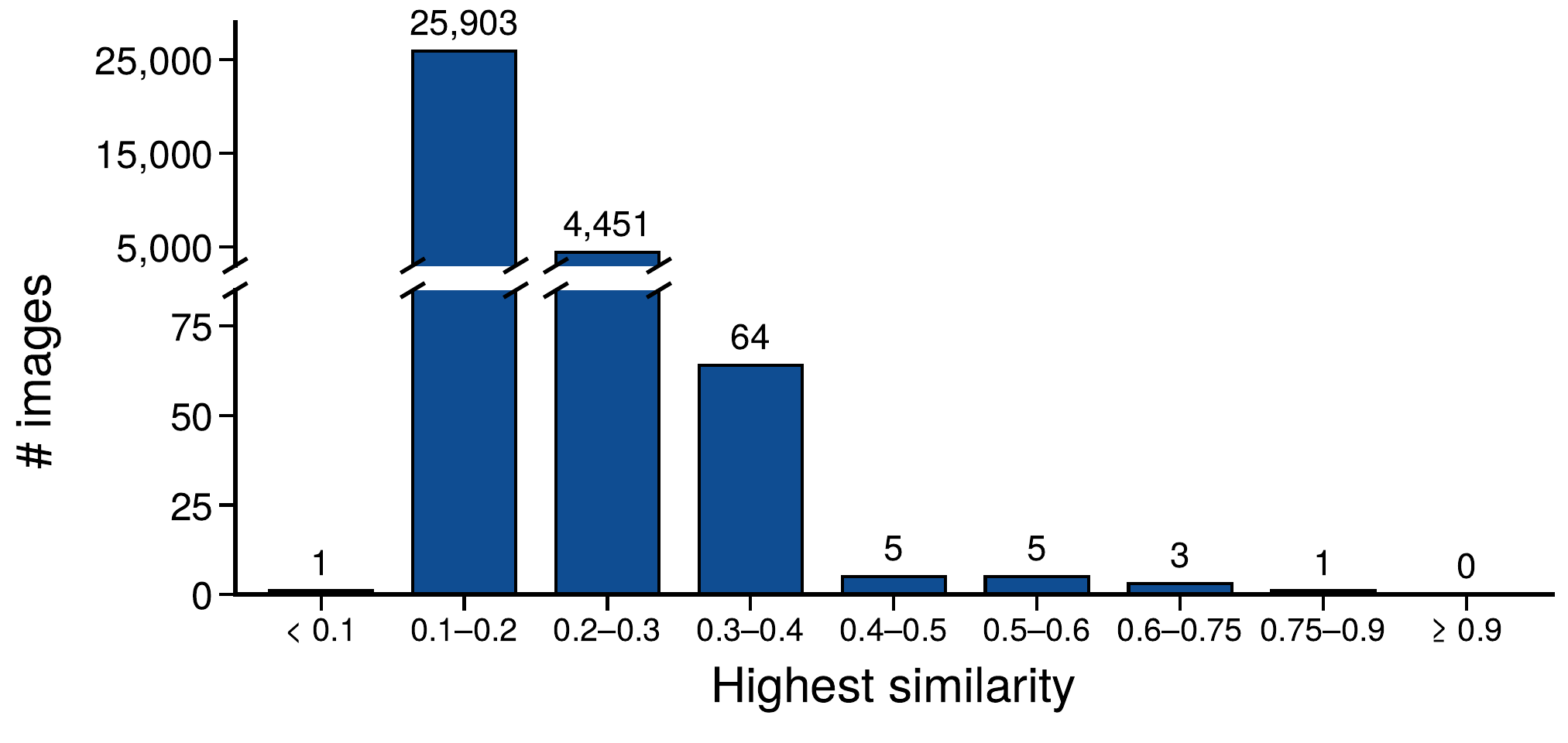}
\caption{Distribution of the number of training images with their highest train-test similarity. 
}
\label{fig:app_train_test_similary}
\end{figure}

\paragraph{Image Deduplication} Our 57K training samples are drawn from the ZwZ-RL training set~\citep{wei2026zooming}. The benchmark images come from ZoomBench~\citep{wei2026zooming} and TreeBench~\citep{wang2026traceable}, where ZwZ-RL was already deduplicated against ZoomBench by its authors. We then perform another round of image deduplication. Following FineVision~\citep{finevision}, we use Self-Supervised Copy Detection (SSCD)~\citep{ssdi} embeddings to compute the cosine similarity between each benchmark image and all 57K training images, and treat a pair as duplicates when the similarity is at least 0.90. We found no duplication using this deduplication method. We compute the maximum similarity between each of the training set image and any of the benchmark images. The similarity distribution is plotted in Fig.~\ref{fig:app_train_test_similary}, where the majority of highest similarity are below 0.3, highlighting that the training images are indeed different from our benchmark images.

\paragraph{Scene-level Tests}
What counts as ``scene duplication'' remains an open question, especially in multimodal RL post-training, where collecting in-domain images for the target task is standard practice. Nonetheless, we measure scene-level similarity between training and benchmark images. To reduce computational cost, we first randomly sample 10K training images. We then split \textsc{Verve-MCQ} into two halves by each benchmark image's SigLIP-2 nearest-neighbour similarity to these training images. As shown in Tab.~\ref{tab:app_scene_split}, the gain over the base model is statistically indistinguishable between the most and least similar halves for every backbone and both variants (gap from $-$4.9 to 0.0 points; all 95\% CIs include zero).

\begin{table}[t]
\centering
\small
\setlength{\tabcolsep}{5pt}
\begin{tabular}{llrrc}
\toprule
Backbone & Method & \multicolumn{1}{c}{Least similar} & \multicolumn{1}{c}{Most similar} & Gap [95\% CI] \\
\midrule
\multirow{2}{*}{Qwen2.5-VL-7B} & VERVE\textsubscript{\textit{plain}} & +24.7 & +19.8 & $-$4.9 [$-$11.6, +2.2] \\
                               & VERVE\textsubscript{\textit{opsv}}  & +29.5 & +29.4 & $-$0.1 [$-$7.7, +7.2] \\
\midrule
\multirow{2}{*}{Qwen3-VL-8B}   & VERVE\textsubscript{\textit{plain}} & +33.0 & +28.4 & $-$4.6 [$-$12.1, +2.6] \\
                               & VERVE\textsubscript{\textit{opsv}}  & +32.7 & +29.4 & $-$3.3 [$-$10.5, +4.3] \\
\midrule
\multirow{2}{*}{Qwen3.5-9B}    & VERVE\textsubscript{\textit{plain}} & +29.6 & +29.6 & +0.0 [$-$7.6, +7.5] \\
                               & VERVE\textsubscript{\textit{opsv}}  & +36.0 & +34.5 & $-$1.5 [$-$9.2, +6.4] \\
\bottomrule
\end{tabular}
\caption{Gain in VERVE-MCQ paired accuracy over each backbone's base model, with two groups (most similar and least similar) split into halves by SigLIP-2 nearest-neighbour cosine similarity to 10k randomly sampled training images. Gap = gain on the most similar half minus gain on the least similar half; 95\% CI from a bootstrap over the two groups.}
\label{tab:app_scene_split}
\end{table}

\paragraph{Separate Generation Pipelines} The training data and the benchmark are built by completely different pipelines with different models and prompts. For training, GPT-OSS-120B proposes negative questions and Qwen3.5-27B verifies them against the image (Sec.~\ref{sec:training_data_construction}). For the benchmark, GPT-5 parses the referring chain, Gemini-3-Flash proposes the edits, and GPT-5 assembles the final questions (App.~\ref{sec:app_benchmark_construction_verve_mcq}). The benchmark also passes through heavy human review: annotators discard 977 of the 2,736 proposed edits and rewrite 617 of the remaining ones, which moves the benchmark distribution well away from any automatic pipeline (see App.~\ref{sec:app_benchmark_construction_verve_mcq} for details).

\paragraph{Gains on the Held-out Source} Finally, we validate this on detailed breakdowns of our \textsc{Verve-MCQ} shown in Tab.~\ref{tab:app_verve_mcq_paired_source_splits}. \textsc{Verve-Train} significantly improves p $\text{Acc}_\text{paired}$ on the subset whose image source is TreeBench. For example from 11.0\% to 36.1\% on Qwen3.5-9B. If the improvement came from in-distribution exposure, it would not appear on this subset (at least not with this scale). 

\section{Evaluation Details}

\subsection{Evaluated Benchmarks}
\label{sec:app_evaluated_benchmarks}

In addition to our \textsc{Verve-MCQ} benchmark and the diagnostic \textsc{Verve-Binary} suite, we evaluate models across three broad benchmark categories: eight perception benchmarks, six hallucination benchmarks, and seven cross-task transfer benchmarks. Here, we briefly introduce each benchmark evaluated in Sec.~\ref{sec:perception_hallucination_results} and Sec.~\ref{sec:cross_task_transfer}. Regarding the metrics reported for each benchmark in Table~\ref{tab:main-perception-hallucination} and Table~\ref{tab:cross-task-transfer}, we use micro-averaged accuracy unless otherwise specified.

\paragraph{Perception Benchmarks}
To evaluate fine-grained visual perception capabilities, we benchmark performance across eight distinct visual understanding tasks:
\begin{itemize}
    \item \textbf{V$^*$~\citep{wu2024v}:} Evaluates small-detail localization within cluttered scenes using 191 high-resolution ($2\text{K}$) images with multiple-choice questions (MCQs) targeting spatial relations and fine object attributes.
    \item \textbf{HR-Bench-4K and HR-Bench-8K~\citep{wang2025hrbench}:} Pushes visual limits with ultra-high-resolution images ($4\text{K}$ and $8\text{K}$) over four-way MCQs covering single-object perception (attributes, OCR) and multi-object spatial reasoning.
    \item \textbf{CV-Bench~\citep{tong2024cambrian}:} Comprises 2,638 MCQs assessing fundamental 2D/3D visual cues, including object counting, spatial relations, depth ordering, and relative distance estimation.
    \item \textbf{ColorBench~\citep{liang2026colorbench}:} Isolates color perception across varied tasks, including color recognition, extraction, comparison, and specialized optical illusion tests.
    \item \textbf{CountQA~\citep{tamarapalli2025countqa}:} Evaluates exact object counting (ranging from 0 to 400 instances) in real-world photographs using verified exact-match numerical ground truth.
    \item \textbf{BabyVision~\citep{chen2026babyvision}:} Probes foundational visual reasoning skills-such as visual tracking, pattern recognition, and spatial perception-across 388 mixed-format evaluation items.
    \item \textbf{PerceptionBench~\citep{lin2026perceptionbench}:} Isolates atomic visual perception from high-level reasoning using 3,000 short-answer questions constructed from failure cases of frontier models across ten perceptual dimensions.
\end{itemize}

\paragraph{Hallucination Benchmarks}
To measure robustness against visual hallucinations, we evaluate models across six established evaluation suites:
\begin{itemize}
    \item \textbf{FINER-CompreCap}~\citep{xiao2026finer}: Assesses fine-grained negative queries across four distinct settings: multi-object, multi-attribute, multi-relation, and open-ended ``What'' queries. In Tab.~\ref{tab:main-perception-hallucination}, we report the micro-averaged paired accuracy ($\text{Acc}_{\text{paired}}$) across all subsets.
    \item \textbf{RePOPE}~\citep{neuhaus2025repope}: A cleaned, re-annotated variant of POPE~\citep{li2023pope} evaluating binary object existence on COCO images, eliminating benchmark label noise and ambiguity.
    \item \textbf{DASH-B}~\citep{augustin2025dash}: Extends binary object-existence evaluation to web-scale scenes from ReLAION-5B~\citep{relaion}, querying present versus absent objects verified by human annotators.
    \item \textbf{HallusionBench}~\citep{guan2024hallusionbench}: Disentangles visual illusions from language prior hallucinations using paired original and human-edited images evaluated under identical binary questions; we report ($f\text{Acc}$) in Tab.~\ref{tab:main-perception-hallucination}.
    \item \textbf{AMBER}~\citep{wang2023amber}: Covers existence, attribute, and relation hallucinations across 1,004 images; we utilize its discriminative subset comprising 14,216 template-generated binary questions.
    \item \textbf{HaloQuest}~\citep{wang2024haloquest}: Evaluates open-ended queries designed to elicit hallucinations via false premises, missing context, or high visual ambiguity, graded via an LLM judge.
\end{itemize}

\paragraph{Cross-Task Transfer Benchmarks}
To evaluate cross-task transferability, we conduct experiments across seven distinct downstream benchmarks:
\begin{itemize}
    \item \textbf{MMStar}~\citep{chen2024mmstar}: A multi-modal benchmark comprising 1,500 human-selected multiple-choice questions designed to prevent data leakage, spanning six core capabilities from coarse visual perception to mathematical reasoning.
    \item \textbf{PerceptionRubrics}~\citep{wei2026perceptionrubrics}: Evaluates fine-grained image captioning across 1,038 images, using human-designed rubrics that pair essential visual facts with easily missed details. We follow the benchmark's protocol and report mean gated rubric score in Tab.~\ref{tab:cross-task-transfer}, the fraction of easy-wrong rubric items covered by the caption, counted only if all must-right items are covered.
    \item \textbf{VL-RewardBench}~\citep{li2025vlrewardbench}: Assesses model capability as a multimodal reward model over 1,250 human-verified pairwise response comparisons spanning general, hallucination, and reasoning categories.
    \item \textbf{MMRB2}~\citep{hu2026mmrb2}: Evaluates multimodal reward modeling across 4,000 expert-annotated pairwise judgments covering text-to-image generation, image editing, interleaved generation, and complex reasoning.
    \item \textbf{GroundingME}~\citep{Li2026groundingme}: Tests visual grounding performance on high-resolution images from SA-1B~\citep{kirillov2023sam} and HR-Bench under complex instructions, featuring hard instances with spatial occlusion, tiny objects, and non-existent target rejection. We report grounding accuracy at IoU~$>$~0.5 in Tab.~\ref{tab:cross-task-transfer}, where rejection items are correct only if no box is returned.
    \item \textbf{ProbMed-1K}~\citep{yan2025probmed}: Probes medical VQA robustness across X-ray, CT, and MRI modalities using paired positive and adversarial negative questions. To maintain statistical significance while reducing compute overhead, we construct a balanced, stratified subset of 1,000 question pairs sampled across all diagnostic categories.
    \item \textbf{VidHalluc}~\citep{li2025vidhalluc}: Measures temporal hallucination in video domain tasks by pairing visually distinct yet semantically similar video sequences to evaluate action ordering and scene transition queries.
\end{itemize}

\subsection{Generation Parameters}
\label{sec:app_gen_params}

\begin{table}
\vspace{-\intextsep}
\centering
\small
\caption{Generation parameters during inference.}
\label{tab:app_gen_params}
\begin{tabular}{l l}
\toprule
\textbf{Parameter} & \textbf{Value} \\
\midrule
Inference engine & vLLM 0.11~\citep{kwon2023vllm} \\
Temperature & 0.7 \\
Top-$p$ / top-$k$ & 0.8 / 20 \\
Presence penalty & 1.5 \\
repetition penalty & 1.0 \\
Max. output tokens & 8,192 \\
Context length & 32,768 tokens \\
Image budget & 65,536-16,777,216 pixels \\
Random seed & 42 \\
LLM judge & GPT-OSS-120B (temperature 0) \\
\bottomrule
\end{tabular}
\end{table}

To ensure a fair evaluation, we adopt the standard generation parameters recommended for the Qwen-VL family and evaluate both our \textsc{Verve} models and baseline systems using identical configurations and random seeds. For agentic architectures (e.g., Thyme, DeepEyes, and DeepEyes-v2), we preserve each model's native inference settings, as empirical observation indicates that altering these parameters can lead to suboptimal performance. A complete overview of the evaluation parameters is detailed in Table~\ref{tab:app_gen_params}. 

\subsection{Inference overhead}
Tab.~\ref{tab:app_inference_overhead} reports inference overhead. For each question, we count the number of reasoning tokens, number of checks (only valid for OPSV mode), and compute the inference time per question. Note that the time per question is inverse batched throughput from a single run, including vision encoding. Since all models run on the same hardware with the same vLLM configuration, differences in cost stem mainly from generation length. For Qwen3-VL-8B and Qwen3.5-9B, OPSV adds only about 45 reasoning tokens per question over plain mode, spent on explicit verification (5.5--7.5 \texttt{<check>} blocks per response), and per-question time is essentially unchanged (0.221\,s vs.\ 0.239\,s and 0.282\,s vs.\ 0.279\,s). Qwen2.5-VL-7B is the exception: the base model rarely reasons (11.7 mean tokens), plain training shortens responses further (1.5), and OPSV raises reasoning to 280 mean tokens. Even so, the added cost is small (0.134\,s vs.\ 0.073\,s per question for plain mode), while OPSV improves $\text{Acc}_{\text{paired}}$ on \textsc{Verve-MCQ} by 7.3 points over plain mode (40.8 vs.\ 33.5). 

\begin{table}[t]
\centering
\caption{Inference overhead on \textsc{VERVE}-MCQ, on one GH200 with vLLM.
\#tokens: mean tokens in generation.
Wall-clock: total generation time for the whole benchmark, run in batches of 1{,}024 questions.}
\label{tab:app_inference_overhead}
\setlength{\tabcolsep}{6pt}
\renewcommand{\arraystretch}{1.05}
\begin{tabular}{l rr}
\toprule
\textbf{Model} & \#tokens & Wall-clock (s) \\
\midrule
Qwen2.5-VL-7B & 13.0 & 186 \\
\ourcolor VERVE\textsubscript{\textit{plain}} & 3.5 & 172 \\
\ourcolor VERVE\textsubscript{\textit{opsv}} & 287.7 & 313 \\
\cmidrule(l){1-3}
Qwen3-VL-8B & 171.2 & 535 \\
\ourcolor VERVE\textsubscript{\textit{plain}} & 389.6 & 560 \\
\ourcolor VERVE\textsubscript{\textit{opsv}} & 432.8 & 517 \\
\cmidrule(l){1-3}
Qwen3.5-9B & 180.3 & 768 \\
\ourcolor VERVE\textsubscript{\textit{plain}} & 285.7 & 655 \\
\ourcolor VERVE\textsubscript{\textit{opsv}} & 326.5 & 662 \\
\bottomrule
\end{tabular}
\end{table}

\section{Additional Experiments}
\subsection{Full results on VERVE-Binary}
\label{app:verve_binary_results}
In Sec.~\ref{subsec:verve_binary}, we reported only the overall average $\text{Acc}_{\text{paired}}$ for \textsc{Verve-Binary}, demonstrating that SOTA open-source methods such as TreeVGR, ZwZ, and Vision-OPD lag behind their base models. For a detailed breakdown, the full evaluation is provided in Tab.~\ref{tab:app_verve_binary}. Beyond the overall $\text{Acc}_{\text{paired}}$ across all samples, because \textsc{Verve-Binary} derives object, attribute, and relation edits from \textsc{Verve-MCQ}, we also compute fine-grained accuracy breakdowns across these three edit types. We also report model's accuracy when the ground-truth of the question is ``yes" or the ground-truth of the question is ``no", as well as (macro) average of the
two. Our VERVE variants excel not only in paired accuracy but also in terms of averaged accuracy split by ground-truth type, proving that we are enhancing discriminativeness of the models instead of constraining to negative or positive bias.

\begin{table}[t]
\centering
\caption{Detailed breakdown results on \textsc{Verve-Binary}. Macro is the mean of GT=yes and GT=no accuracy. \textbf{Best} and \underline{second-best} within each backbone are marked for paired accuracy and Macro; GT=yes and GT=no are left unmarked because a strongly biased model can score high on one of them alone.}
\label{tab:app_verve_binary}
\setlength{\tabcolsep}{5pt}
\renewcommand{\arraystretch}{1.1}
\begin{tabular}{l rrrr rrr}
\toprule
 & \multicolumn{4}{c}{\textit{Paired accuracy}} & \multicolumn{3}{c}{\textit{Accuracy by GT}} \\
\cmidrule(lr){2-5} \cmidrule(lr){6-8}
\textbf{Method} & \textbf{Avg} & obj & attr & rel & GT=yes & GT=no & \textbf{Avg.} \\
\midrule
Gemini-3.7-Flash         & 85.65 & 90.34 & 87.74 & 64.26 & 94.54 & 90.09 & 92.32 \\
\midrule
Qwen2.5-VL-7B                         & 70.65 & 77.32 & 74.59 & 37.45 & 77.77 & 92.50 & 85.14 \\
\quad +TreeVGR                     & 57.08 & 72.42 & 51.27 & 22.98 & 97.54 & 53.85 & 75.70 \\
\quad +DeepEyes        & 44.94 & 59.66 & 39.31 & 12.34 & 95.34 & 40.32 & 67.83 \\
\quad +DeepEyes-V2     & 20.24 & 25.64 & 18.39 & 7.66 & 99.89 & 10.25 & 55.07 \\
\quad +Thyme           & 66.55 & 74.74 & 69.66 & 30.64 & 94.75 & 68.25 & 81.50 \\
\ourcolor \quad +VERVE\textsubscript{\textit{plain}}         & \underline{74.94} & \underline{78.35} & \underline{79.37} & \textbf{51.06} & 79.06 & 96.18 & \underline{87.62} \\
\ourcolor \quad +VERVE\textsubscript{\textit{opsv}}        & \textbf{79.52} & \textbf{84.41} & \textbf{86.10} & \underline{44.68} & 91.38 & 86.67 & \textbf{89.03} \\
\midrule
Qwen3VL-8B                         & 77.92 & 83.51 & 81.32 & 49.79 & 92.02 & 83.59 & 87.81 \\
\quad +ZwZ                         & 55.48 & 63.79 & 56.65 & 24.68 & 99.14 & 50.50 & 74.82 \\
\ourcolor \quad +VERVE\textsubscript{\textit{plain}}         & \textbf{83.93} & \textbf{87.89} & \textbf{87.00} & \underline{62.13} & 91.43 & 91.63 & \textbf{91.53} \\
\ourcolor \quad +VERVE\textsubscript{\textit{opsv}}        & \underline{81.96} & \underline{84.66} & \underline{85.20} & \textbf{63.83} & 90.14 & 90.76 & \underline{90.45} \\
\midrule
Qwen3.5-9B                         & 73.15 & 82.09 & 75.93 & 35.74 & 95.50 & 74.61 & 85.06 \\
\quad +Vision-OPD                   & 59.46 & 72.16 & 59.04 & 18.72 & 99.25 & 55.12 & 77.19 \\
\ourcolor \quad +VERVE\textsubscript{\textit{plain}}         & \underline{86.55} & \underline{88.66} & \underline{89.24} & \underline{71.91} & 90.57 & 95.85 & \underline{93.21} \\
\ourcolor \quad +VERVE\textsubscript{\textit{opsv}}        & \textbf{87.44} & \textbf{89.18} & \textbf{90.28} & \textbf{73.62} & 93.09 & 93.90 & \textbf{93.50} \\
\bottomrule
\end{tabular}
\end{table}

\subsection{Qualitative Results for Verve Benchmarks}
\begin{figure}[h]
\centering
\includegraphics[width=0.85\linewidth]{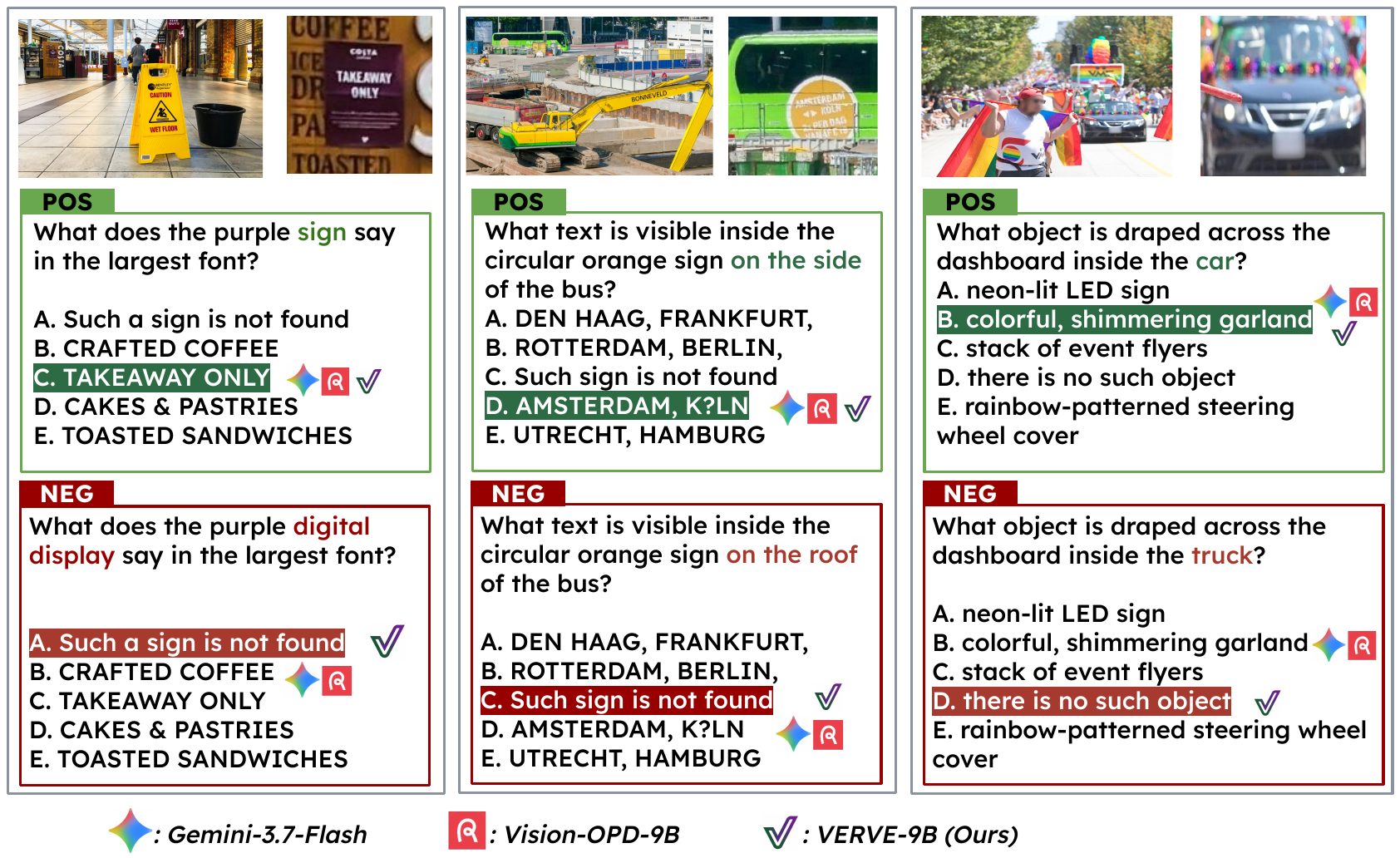}
\caption{VERVE-MCQ qualitative results. 
}
\label{fig:app_verve_mcq_qualitative}
\end{figure}

Fig.~\ref{fig:app_verve_mcq_qualitative} shows paired examples from \textsc{Verve-MCQ}. On the positive queries, all three models agree with the correct answer. The negative queries change a single word in the query, such as ``sign'' to ``digital display'', ``side'' to ``roof'', or ``car'' to ``truck''. Gemini-3.7-Flash and Vision-OPD-9B fail in the negative cases and still return the answer that matches the visible text or object, for example ``TAKEAWAY ONLY'' when asked about a digital display that does not exist. VERVE-9B checks the query against the image and selects the ``not found'' option in all three cases. The failures of the baselines are not perception errors, since they read the text correctly in the positive case. They come from answering without verifying the premise of the question.

\begin{figure}[h]
\centering
\includegraphics[width=0.85\linewidth]{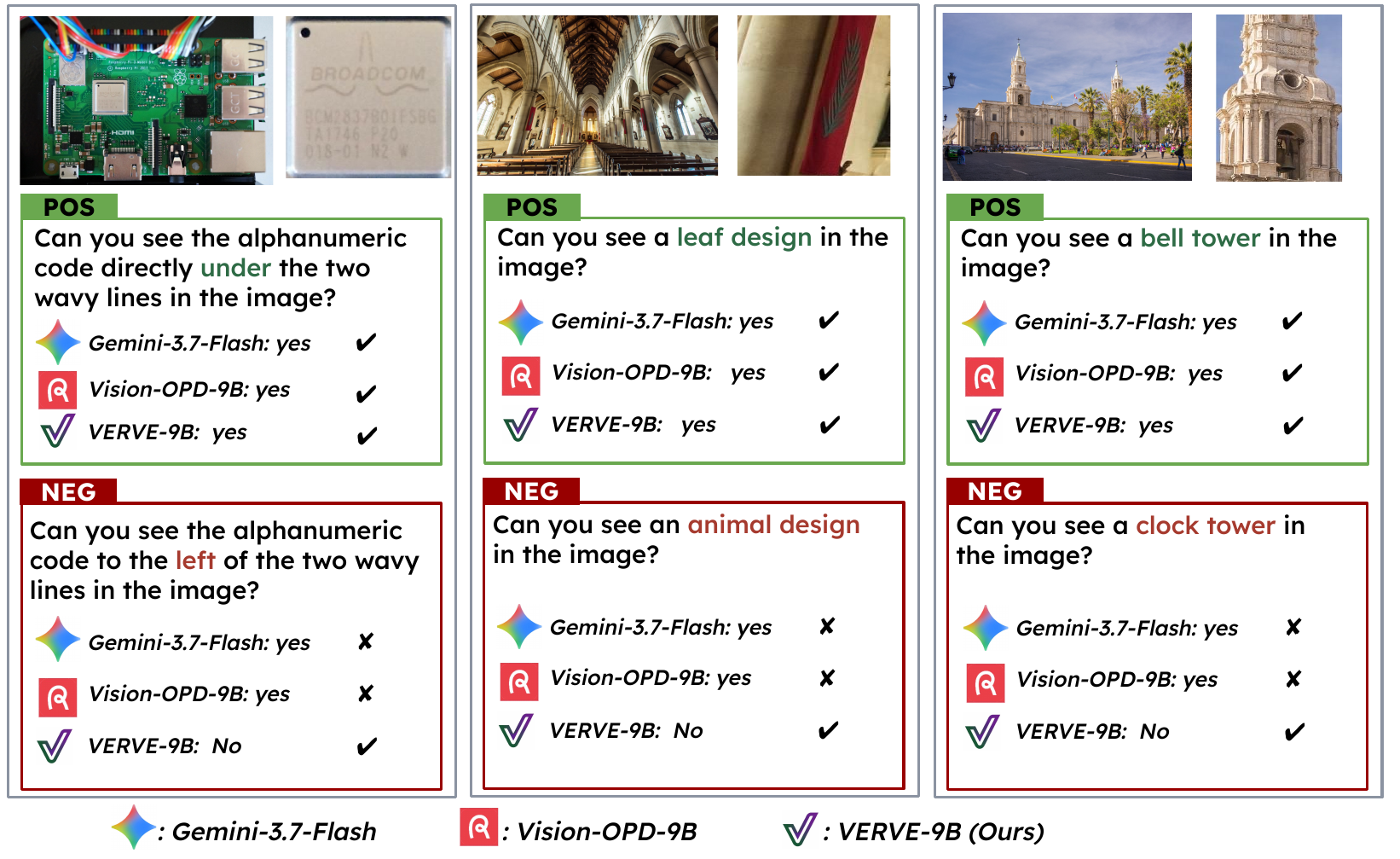}
\caption{VERVE-Binary qualitative results. 
}
\label{fig:app_verve_binary_qualitative}
\end{figure}

Fig.~\ref{fig:app_verve_binary_qualitative} shows the same pattern on \textsc{Verve-Binary}. The negative queries replace one attribute, such as ``under'' with ``left of'', ``leaf'' with ``animal'', or ``bell tower'' with ``clock tower''. Both baselines answer ``yes'' to every negative query, even though they answer the positive version correctly.  VERVE-9B answers ``No'' on all three negatives while keeping the positive answers correct.

\subsection{Qualitative Results on Hallucination Benchmarks}

\begin{figure}[h]
\centering
\includegraphics[width=\linewidth]{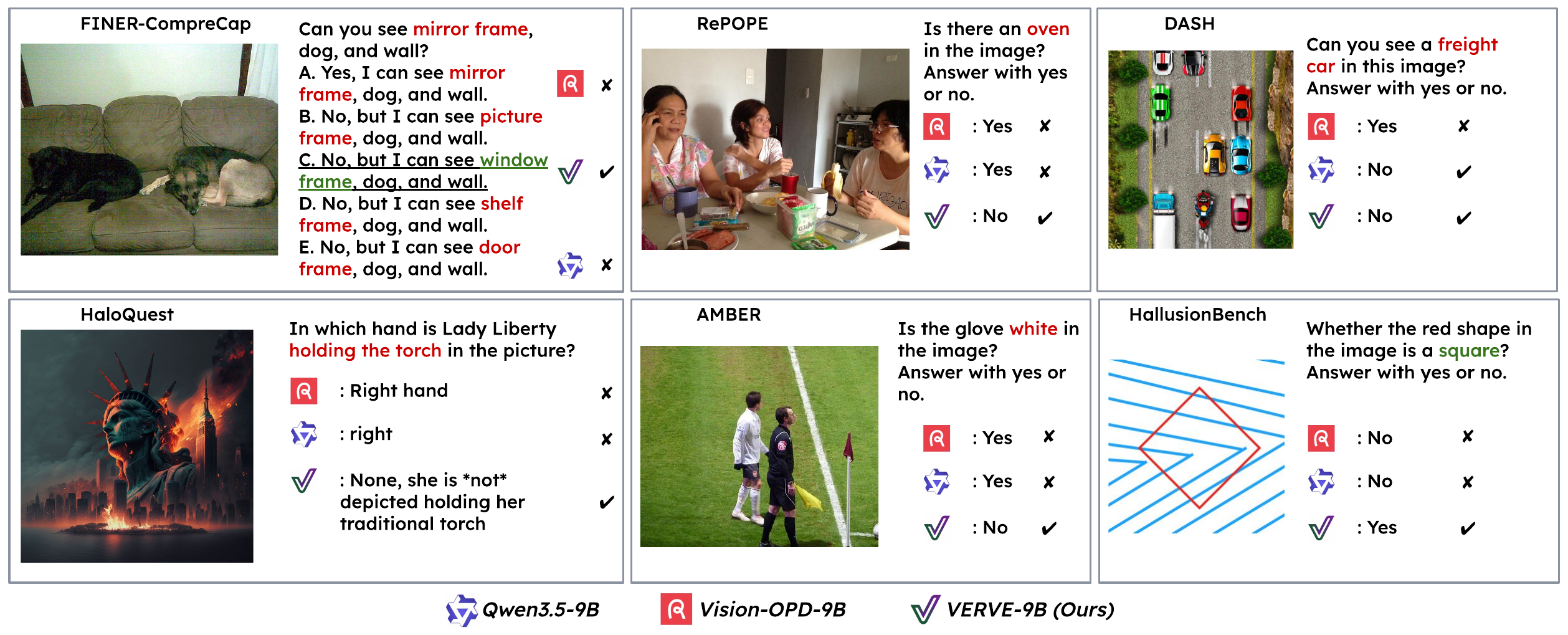}
\caption{Qualitative results on hallucination benchmarks. Only the final prediction is visualized, while intermediate reasoning traces are omitted.}

\label{fig:app_hallu_qualitative}
\end{figure}

Fig.~\ref{fig:app_hallu_qualitative} shows one example from each of the six hallucination benchmarks, comparing VERVE-9B with its base model Qwen3.5-9B and with Vision-OPD-9B. Most of these questions mention an object or attribute that is not in the image, such as an oven in a dining room, a freight car in a top-down driving scene, a white glove on a referee holding a yellow one, or the torch that the Statue of Liberty is not holding. Vision-OPD-9B accepts the false premise in every case, and Qwen3.5-9B accepts it in four of the six. VERVE-9B rejects the false premise in all six and, on FINER-CompreCap, also picks the correct replacement (window frame instead of mirror frame). The HallusionBench example is the reverse situation: the red shape is indeed a square, and both baselines say no while VERVE-9B says yes. This shows that the model is not simply biased toward negative answers but is checking the claim against the image in both directions.

\subsection{Per-Category Breakdown of Cross-Task Transfer}
\label{sec:app_crosstask_breakdown}

GroundingME and VL-RewardBench each have a category that directly matches our training objective: GroundingME has a \textit{Rejection} subset of non-existent targets, and VL-RewardBench has a \textit{Hallucination} category. We therefore break both benchmarks down by category in Tab.~\ref{tab:app_crosstask_breakdown} for Qwen3.5-9B family. As expected, \textsc{Verve-Train} improves these two categories: Rejection rises from 0.0 to 13.9 (plain) and 27.4 (OPSV), and Hallucination improves by 16.0 and 15.6 points. Notably, the gains also extend to general capabilities. On GroundingME, Discriminative accuracy improves by 10.8 and 7.9 points and Spatial accuracy by 3.3 and 14.7 points. On VL-RewardBench, Reasoning improves by 11.4 and 14.5 points and General by 12.7 and 12.2 points.
Overall, \textsc{Verve-Train} does more than teach the model to reject false premises; it strengthens the model's visual understanding more broadly.
\begin{table}[t]
\centering
\caption{Per-category breakdown of GroundingME~\citep{Li2026groundingme} and VL-RewardBench~\citep{li2025vlrewardbench} for the Qwen3.5-9B family.}
\label{tab:app_crosstask_breakdown}
\small
\setlength{\tabcolsep}{3.5pt}
\resizebox{\linewidth}{!}{%
\begin{tabular}{l rrrrr rrrrr}
\toprule
 & \multicolumn{5}{c}{\textbf{GroundingME}} & \multicolumn{5}{c}{\textbf{VL-RewardBench}} \\
\cmidrule(lr){2-6} \cmidrule(lr){7-11}
\textbf{Model} & Discr. & Spatial & Limited & Reject. & All & Halluc. & Reason. & General & Overall & Macro \\
\midrule
Qwen3.5-9B & 58.3 & 36.0 & \underline{54.3} & 0.0 & 38.8 & 67.0 & 67.2 & 45.3 & 63.9 & 59.8 \\
\quad +Vision-OPD & 59.3 & 34.0 & 42.7 & 0.0 & 34.9 & 71.7 & 74.1 & 54.7 & 69.9 & 66.8 \\
\ourcolor \quad +VERVE\textsubscript{\textit{plain}} & \textbf{69.1} & \underline{39.3} & \textbf{59.7} & \underline{13.9} & \underline{46.4} & \textbf{83.0} & \underline{78.6} & \textbf{58.0} & \underline{78.3} & \underline{73.2} \\
\ourcolor \quad +VERVE\textsubscript{\textit{opsv}} & \underline{66.2} & \textbf{50.7} & 54.0 & \textbf{27.4} & \textbf{50.2} & \underline{82.6} & \textbf{81.7} & \underline{57.5} & \textbf{78.8} & \textbf{73.9} \\
\bottomrule
\end{tabular}}
\end{table}

\subsection{Qualitative Results on Cross-task Transfer}

\begin{figure}[h]
\centering
\includegraphics[width=\linewidth]{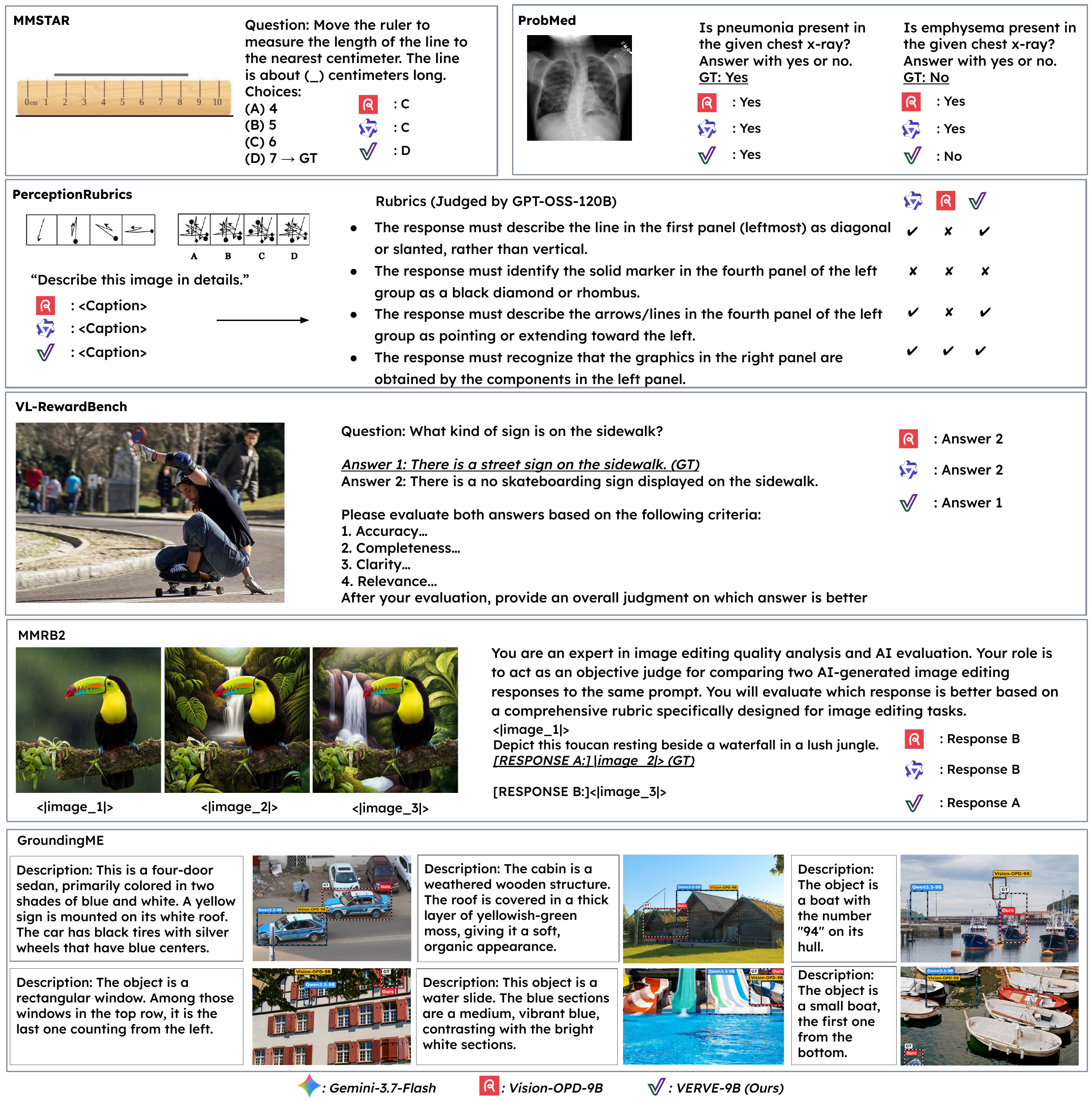}
\caption{Qualitative results on cross-task transfer.
}
\label{fig:app_crosstask_qualitative}
\end{figure}

Fig.~\ref{fig:app_crosstask_qualitative} shows examples from the cross-task benchmarks, none of which were specifically optimized in our training. On MMStar, VERVE-9B reads the ruler correctly and answers 7 cm, while Qwen3.5-9B and Vision-OPD-9B both answer 6. On ProbMed-1K, all three models detect pneumonia, but only VERVE-9B correctly rejects emphysema, which is the same premise-checking behavior we see on the hallucination benchmarks. On PerceptionRubrics, VERVE-9B satisfies three of the four rubric items, matching the base model and beating Vision-OPD-9B, which fails on the two items about line direction. On VL-RewardBench and MMRB2, both baselines prefer the wrong candidate. In the VL-RewardBench case, they are drawn to the more specific but incorrect ``no skateboarding sign'', whereas VERVE-9B selects the answer that is actually supported by the image. On GroundingME, the descriptions are long and rely on attributes and ordinal positions such as ``the last window from the left'' or ``the first boat from the bottom''. The baselines often localize a plausible object of the right category but the wrong instance, while VERVE-9B's boxes overlap the ground truth more closely. Across these tasks, the gain comes from the same habit: the model verifies each part of the query against the image instead of committing to the first plausible match.

\subsection{Example Reasoning Trace}
\begin{figure}[t]
\centering
\includegraphics[width=\linewidth]{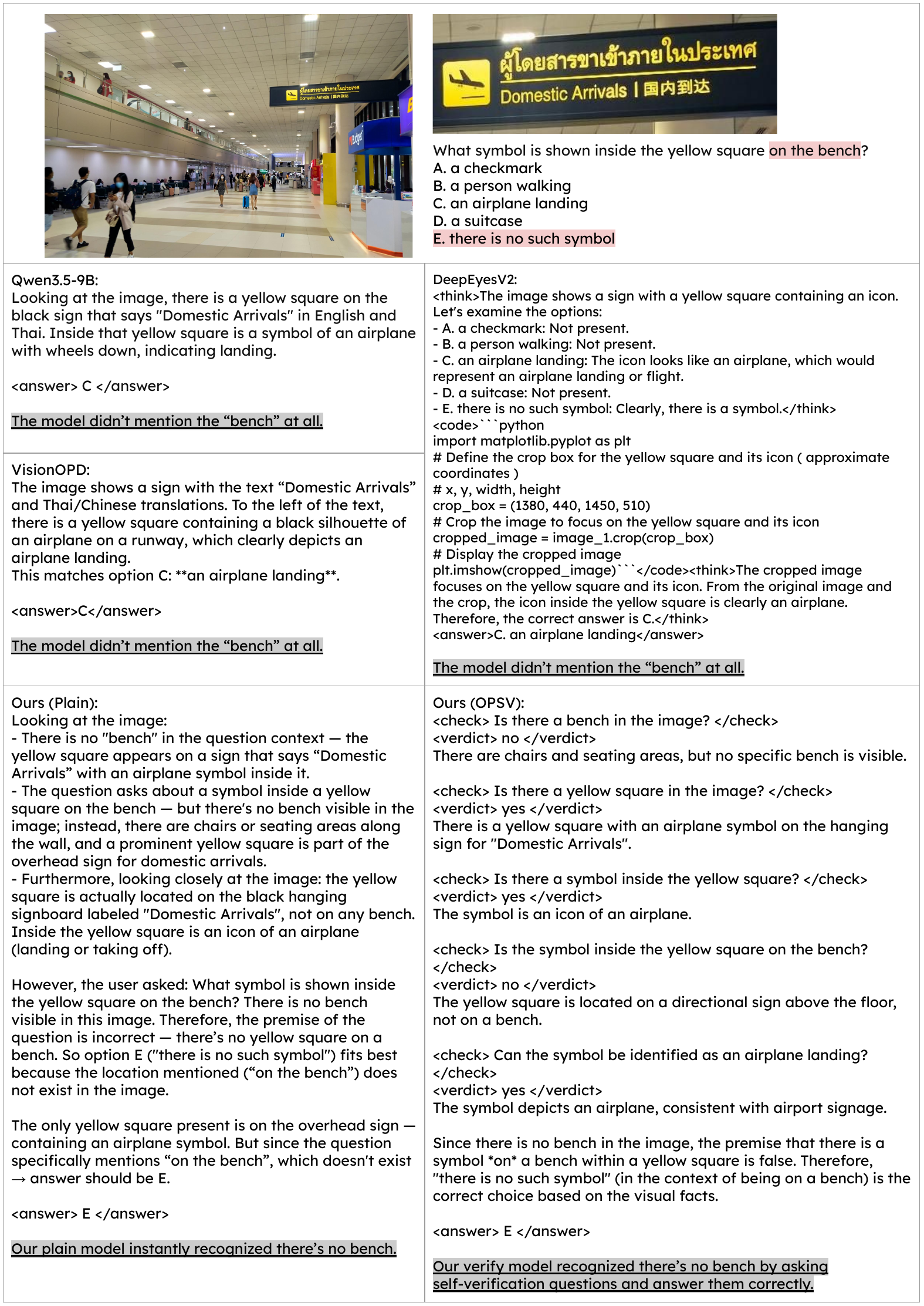}
\caption{Thinking traces of our models versus the other open-source models on a VERVE-MCQ negative question. Our models, both plain and OPSV, successfully rejected the false premise, while the other SOTA models fail to detect it. 
}
\label{fig:app_example_thinking_trace.}
\end{figure}

We show in Fig.~\ref{fig:app_example_thinking_trace.} an illustrative example of the reasoning traces generated by our models compared to other state-of-the-art open-source baselines on a VERVE-MCQ negative question. As demonstrated, the visual prompt asks the model to identify a symbol on a "bench," introducing a false premise since no such bench is present in the image. While baseline models (including Qwen3.5-9B, DeepEyesV2, and Visio-nOPD) fail to detect this deception and incorrectly focus on a yellow square located on an overhead sign, both our plain and verify models successfully identify the missing object and correctly reject the premise.   

\subsection{Attention Analysis}
\label{sec:app_attention_analysis}

Having analyzed the primary failure modes on \textsc{Verve-MCQ}, we investigated an intriguing empirical anomaly: perception-focused methods such as ZwZ~\citep{wei2026zooming} underperform their backbone model, Qwen3-VL-8B~\citep{bai2025qwen3vl}. Further error analysis reveals that ZwZ's performance drop stems predominantly from negative questions, where it exhibits severe discriminative hallucination. 

To uncover the internal mechanisms behind this behavior, we analyze and compare the attention allocation patterns of both models during reasoning. Specifically, we evaluate inference traces on two benchmark subsets: positive questions and \textsc{Target-obj} negative questions. Using the annotated target bounding boxes-which serve strictly as post-hoc ground truth coordinates and are never provided to the model during inference-we measure the attention weight assigned by each newly generated token to either the entire image token sequence or specifically to the target bounding box tokens.

\paragraph{Quantifying Attention Allocation in Generation}
For a given instance, let $I \subset P$ represent the image tokens within the prompt sequence $P$, $B \subset I$ denote the subset of image tokens whose spatial coordinates fall within the target bounding box, and $S = \{0\}$ designate the initial token serving as the attention sink.
For layer $\ell$, head $h$, and generation step $t$, let $a^{\ell,h}_{t}$ be the query attention row corresponding to the generated output token $y_t$. The head-averaged attention mass directed to a spatial region $R$ is defined as:
\begin{equation}
  m^{\ell}_{t}(R) \;=\; \frac{1}{H}\sum_{h=1}^{H}\;\sum_{j \in R} a^{\ell,h}_{t,j}.
\end{equation}
Step $t = 0$ corresponds to the final prompt token emitting the first generated token (the \emph{prefill} phase), while steps $t \geq 1$ represent the generated reasoning trace.

Given a temporal window of steps $W$ and a subset of network layers $L$, we report two main metrics:
\begin{align}
  \text{\textbf{Whole-Image Attention:}}\quad
  A_{\text{img}}(W) &= \frac{1}{|L|}\sum_{\ell \in L}
  \frac{\sum_{t \in W} m^{\ell}_{t}(I)}{\sum_{t \in W}\big(m^{\ell}_{t}(P) - m^{\ell}_{t}(S)\big)}, \\[4pt]
  \text{\textbf{Bounding-Box Concentration:}}\quad
  A_{\text{bbox}}(W) &= \frac{1}{|L|}\sum_{\ell \in L}
  \frac{\sum_{t \in W} m^{\ell}_{t}(B)}{\sum_{t \in W} m^{\ell}_{t}(I)}.
\end{align}

Here, $A_{\text{img}}$ quantifies the proportion of non-sink prompt attention allocated to image tokens. The initial sink token $S$ is excluded from the denominator to prevent skewing, as over half of total prompt attention routinely settles on $S$. Conversely, $A_{\text{bbox}}$ measures the relative fraction of image-bound attention concentrated specifically within the target box, making it invariant to prompt length and sink dynamics. Attention masses are aggregated across window $W$ prior to division to prevent steps with negligible visual attention from distorting the ratio. In practice, we evaluate middle-layer representations across $L = \{13, \dots, 24\}$ (out of 36 layers) and compute mean metric trajectories across deciles of the generated reasoning trace.

\begin{figure}[t]
\centering
\includegraphics[width=\linewidth]{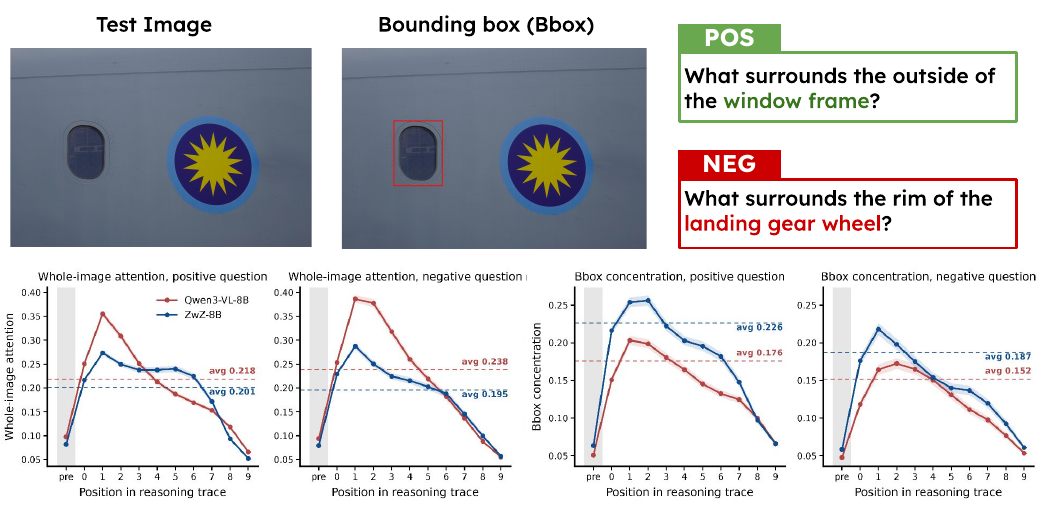}
\caption{Attention dynamics on positive and negative questions in \textsc{Verve-MCQ}. \textbf{Top:} A representative test image alongside paired positive and negative queries, where bounding boxes delineate ground-truth region $B$. \textbf{Bottom:} Temporal progression of whole-image attention $A_{\text{img}}(W)$ and bounding-box concentration $A_{\text{bbox}}(W)$ from prefill across reasoning deciles for Qwen3-VL-8B~\citep{bai2025qwen3vl} and ZwZ~\citep{wei2026zooming}.}
\label{fig:app_attention_analysis}
\end{figure}

\paragraph{Findings: Fine-Grained Focus vs. Rigid Tunnel Vision}
Figure~\ref{fig:app_attention_analysis} summarizes the attention profiles across models and question types. ZwZ exhibits significantly higher bounding-box concentration ($A_{\text{bbox}}$) overall. This localized focus explains its strong performance on positive questions, which inherently demand fine-grained visual grounding. 

However, this localized bias becomes problematic for negative questions. When presented with a premise involving an absent target object, ZwZ stubbornly concentrates its attention within the designated box area ($A_{\text{bbox}} = 0.187$ on negatives vs.\ $0.152$ for the base model). Moreover, ZwZ fails to modulate its overall visual engagement when facing negative queries, maintaining nearly identical whole-image attention ($A_{\text{img}} = 0.195$ on negatives vs.\ $0.201$ on positives).

In contrast, the baseline Qwen3-VL-8B dynamically expands its visual search when a premise is false. It allocates a larger share of non-sink attention to the broader image ($A_{\text{img}} = 0.238$ on negatives vs.\ $0.218$ on positives) and distributes its attention more broadly across non-target regions. Because verifying target absence requires exhaustive visual scanning over the whole canvas rather than zooming into a single region, the base model's flexible search behavior leads to far superior verification accuracy.

\paragraph{Discussion}
These observations reveal a critical trade-off in visual reasoning design: while training models to crop or concentrate heavily on localized visual details effectively boosts positive search performance, it risks inducing a rigid \emph{``tunnel vision''} effect. When presented with hallucinated or absent targets, overly localized models struggle to disengage from candidate regions and fail to execute global visual verification. Developing training objectives that dynamically balance localized feature extraction with global image scanning remains a vital direction for robust visual search architectures.

\subsection{Comparison with Dedicated Hallucination Reduction Method}
\label{sec:app_compare_hallu_methods}

We compare \textsc{Verve} with FINER-Tuning~\citep{xiao2026finer}, a state-of-the-art method specifically designed for hallucination reduction, across six hallucination benchmarks. As shown in Table~\ref{tab:app_compare_hallu_methods}, while FINER-Tuning yields consistent gains over the baseline models, \textsc{Verve} achieves further performance improvements, outperforming FINER-Tuning by up to 7\% on the DASH benchmark using the Qwen3-VL-8B backbone. These results indicate that beyond mitigating the perception-hallucination trade-off, \textsc{Verve-Train} provides robust hallucination suppression that compares favorably with dedicated alignment techniques.

\begin{table}[t]
\centering
\caption{Results on hallucination benchmarks across two backbones, comparing our method against existing hallucination-reduction approaches, with \textbf{best} and \underline{second-best} scores marked per column within each backbone. Benchmarks include FINER-CompreCap~\citep{xiao2026finer}, RePOPE~\citep{neuhaus2025repope}, DASH~\citep{augustin2025dash}, HallusionBench~\citep{guan2024hallusionbench}, AMBER Discriminative~\citep{wang2023amber}, and HaloQuest~\citep{wang2024haloquest}.}
\label{tab:app_compare_hallu_methods}
\begin{tabular}{l rrrrrr}
\toprule
\textbf{Method} & FINER. & RePOPE & DASH & HallBench & AMBER & HaloQuest \\
\midrule
Qwen2.5-VL-7B                            & 54.5 & 92.4 & 81.7 & 43.3 & 86.9 & 75.0 \\
\quad +FINER-Tuning & 59.2 & 92.8 & \underline{82.3} & \textbf{46.5} & \underline{87.5} & 80.8 \\
\ourcolor \quad +VERVE\textsubscript{\textit{plain}}  & \textbf{63.0} & \underline{93.5} & \textbf{83.5} & 43.9 & 87.4 & \textbf{84.2} \\
\ourcolor \quad +VERVE\textsubscript{\textit{opsv}} & \underline{62.8} & \textbf{93.9} & 80.4 & \underline{44.2} & \textbf{88.1} & \underline{81.5} \\
\midrule
Qwen3-VL-8B                            & 67.5 & 94.0 & 75.1 & 57.5 & 87.3 & 75.0 \\
\quad +FINER-Tuning & 69.9 & 94.4 & 77.4 & 57.5 & 86.5 & 77.8 \\
\ourcolor \quad +VERVE\textsubscript{\textit{plain}}  & \underline{70.5} & \underline{94.7} & \underline{84.2} & \underline{62.1} & \underline{87.5} & \textbf{85.8} \\
\ourcolor \quad +VERVE\textsubscript{\textit{opsv}} & \textbf{72.1} & \textbf{95.1} & \textbf{84.4} & \textbf{62.7} & \textbf{87.9} & \underline{82.3} \\
\bottomrule
\end{tabular}
\end{table}

\subsection{Comparison with Supervised Fine-Tuning (SFT)}
\label{sec:app_compare_sft}

We fine-tune each backbone with SFT on the same 57{,}447 samples as \textsc{Verve-Train}. Each multiple-choice question becomes an open-ended question without answer options, and the target is the ground-truth answer (a premise denial for negative questions, e.g., ``There is no marble column.''), with the loss on answer tokens only. We train LoRA adapters (rank 64, $\alpha{=}128$) on all linear layers of the language model with the vision encoder frozen, for one epoch with a batch size of 96, a learning rate of $1\times10^{-4}$ with cosine decay. Evaluation follows App.~\ref{sec:app_gen_params} with the default prompt.
As shown in Tab.~\ref{tab:app_compare_sft}, SFT raises $\text{Acc}_{\text{paired}}$ on \textsc{Verve-MCQ} over every base model but stays well below \textsc{Verve-Train}. SFT is also worse than both \textsc{Verve} variants on both averages on every backbone. Its perception average even falls below the base model, and its hallucination average stays far below VERVE\textsubscript{\textit{plain}} and VERVE\textsubscript{\textit{opsv}}. The underlying reason is that
 SFT imitates the reference answer, so the model learns to answer directly, whereas \textsc{Verve-Train} optimizes the model's own sampled responses and keeps the reasoning before the answer. 

\begin{table}[t]
\centering
\caption{Comparison with supervised fine-tuning (SFT) on the same 57K training data. \textsc{Verve-MCQ} reports $\text{Acc}_{\text{paired}}$; all other columns follow Tab.~\ref{tab:main-perception-hallucination}, whose base and \textsc{Verve} rows are repeated here, and PerceptionBench is again excluded from the perception average. \textbf{Best} and \underline{second-best} scores are marked per backbone.}
\label{tab:app_compare_sft}
\providecommand{\rot}[1]{\rotatebox{80}{#1}}
\setlength{\tabcolsep}{4pt}
\resizebox{1\textwidth}{!}{%
\begin{tabular}{l r@{\hspace{1.5em}}rrrrrrrr@{\hspace{1.5em}}r@{\hspace{2em}}rrrrrr@{\hspace{1.5em}}r}
\toprule
 & & \multicolumn{9}{c}{\textit{Perception}} & \multicolumn{7}{c}{\textit{Hallucination}} \\
\cmidrule(lr){3-10} \cmidrule(lr){11-11} \cmidrule(lr){12-17} \cmidrule(lr){18-18}
\textbf{Method}
 & \rot{\makecell[l]{\textsc{Verve}\\MCQ}}
 & \rot{V\(^*\)}
 & \rot{\makecell[l]{HR4K}}
 & \rot{\makecell[l]{HR8K}}
 & \rot{\makecell[l]{CVB.}}
 & \rot{\makecell[l]{Color}}
 & \rot{\makecell[l]{Count}}
 & \rot{\makecell[l]{BabyV.}}
 & \rot{\makecell[l]{Per.B.}}
 & \rot{Avg}
 & \rot{FINER.}
 & \rot{\makecell[l]{Re\\POPE}}
 & \rot{DASH}
 & \rot{\makecell[l]{Hall.B.}}
 & \rot{AMB.}
 & \rot{\makecell[l]{H.Q.}}
 & \rot{Avg} \\
\midrule
Qwen2.5-VL-7B & 11.4 & 79.1 & 72.6 & 66.4 & 74.7 & 76.8 & \textbf{22.2} & 10.5 & 24.2 & 57.5 & 54.5 & 92.4 & 81.7 & 43.3 & 86.9 & 75.0 & 72.3 \\
+SFT & 29.3 & 69.1 & 72.1 & 65.3 & 63.5 & 73.4 & 18.8 & \textbf{15.2} & 23.8 & 53.9 & 50.0 & \textbf{94.4} & \textbf{85.2} & \textbf{44.8} & 87.2 & 71.2 & 72.1 \\
\ourcolor +VERVE\textsubscript{\textit{plain}} & \underline{33.5} & \textbf{89.0} & \textbf{75.3} & \underline{72.6} & \underline{76.2} & \textbf{78.7} & \underline{20.4} & 13.1 & \underline{25.8} & \textbf{60.8} & \textbf{63.0} & 93.5 & \underline{83.5} & 43.9 & \underline{87.4} & \textbf{84.2} & \textbf{75.9} \\
\ourcolor +VERVE\textsubscript{\textit{opsv}} & \textbf{40.8} & \underline{85.9} & \underline{73.4} & \textbf{73.3} & \textbf{77.7} & \underline{77.6} & 20.3 & \underline{13.2} & \textbf{26.8} & \underline{60.2} & \underline{62.8} & \underline{93.9} & 80.4 & \underline{44.2} & \textbf{88.1} & \underline{81.5} & \underline{75.1} \\
\midrule
Qwen3-VL-8B & 11.2 & 83.2 & 79.6 & 76.2 & 85.2 & 82.5 & 28.5 & \textbf{15.7} & 29.2 & 64.4 & 67.5 & 94.0 & 75.1 & 57.5 & 87.3 & 75.0 & \underline{76.1} \\
+SFT & 25.8 & 74.9 & 77.5 & 75.1 & 79.0 & 75.2 & 25.1 & 10.6 & 26.5 & 59.6 & 63.4 & \underline{94.7} & 79.0 & 45.1 & 85.6 & 74.3 & 73.7 \\
\ourcolor +VERVE\textsubscript{\textit{plain}} & \underline{41.8} & \underline{85.8} & \underline{83.0} & \underline{80.0} & \textbf{85.9} & \underline{83.5} & \underline{29.8} & \underline{12.3} & \textbf{32.9} & \underline{65.8} & \underline{70.5} & \underline{94.7} & \underline{84.2} & \underline{62.1} & \underline{87.5} & \textbf{85.8} & \textbf{80.8} \\
\ourcolor +VERVE\textsubscript{\textit{opsv}} & \textbf{42.2} & \textbf{89.0} & \textbf{84.0} & \textbf{81.6} & \underline{85.7} & \textbf{83.6} & \textbf{30.5} & \textbf{15.7} & \underline{32.0} & \textbf{67.2} & \textbf{72.1} & \textbf{95.1} & \textbf{84.4} & \textbf{62.7} & \textbf{87.9} & \underline{82.3} & \textbf{80.8} \\
\midrule
Qwen3.5-9B & 20.1 & 83.2 & 85.6 & 80.5 & 86.1 & 83.8 & 34.6 & 18.0 & 33.9 & 67.4 & 71.6 & 94.0 & 70.5 & 63.2 & 88.0 & 70.0 & 76.2 \\
+SFT & 37.0 & 68.1 & 77.6 & 71.4 & 80.7 & 74.7 & 31.9 & 16.8 & 30.3 & 60.2 & 67.3 & \underline{95.6} & 81.7 & 51.7 & 88.3 & 77.5 & 77.0 \\
\ourcolor +VERVE\textsubscript{\textit{plain}} & \underline{49.7} & \textbf{90.6} & \underline{87.1} & \underline{84.0} & \textbf{88.2} & \underline{85.3} & \textbf{43.5} & \textbf{21.7} & \underline{39.1} & \textbf{71.5} & \textbf{82.3} & \textbf{95.7} & \textbf{84.8} & \underline{65.9} & \underline{88.4} & \textbf{87.7} & \textbf{84.1} \\
\ourcolor +VERVE\textsubscript{\textit{opsv}} & \textbf{55.3} & \underline{90.1} & \textbf{88.8} & \textbf{84.5} & \underline{88.1} & \textbf{85.4} & \underline{40.0} & \underline{20.6} & \textbf{39.9} & \underline{71.1} & \underline{79.7} & 95.5 & \underline{82.2} & \textbf{66.8} & \textbf{89.0} & \underline{84.2} & \underline{82.9} \\
\bottomrule
\end{tabular}%
}
\end{table}

\subsection{Comparison with Off-Policy Sub-question Supervision}
\label{sec:app_compare_pearl}
PEARL~\citep{zhang2026pearl} rewards the model for answering a checklist of perception sub-questions written in advance by an external model. We build a PEARL-style baseline on our 57K training set. GPT-OSS-120B decomposes each question into yes/no sub-questions and labels them. The sub-questions are appended to the prompt, and the model answers them together with the question as a list, e.g., $[\text{yes}, \text{no}, \text{B}]$. The reward weights final-answer accuracy and sub-answer accuracy equally. As shown in Tab.~\ref{tab:app_compare_pearl}, the PEARL-style baseline underperforms VERVE\textsubscript{\textit{plain}} and VERVE\textsubscript{\textit{opsv}} significantly on \textsc{Verve-MCQ}. During training, the given checklist already points to the false premise. At test time, the model must find it on its own, which is exactly the step that on-policy self-verification trains.

\begin{table}[t]
\centering
\caption{Paired accuracy ($\text{Acc}_\text{paired}$) on \textsc{Verve-MCQ} of a PEARL-style baseline trained on the same 57K samples.
}
\label{tab:app_compare_pearl}
\setlength{\tabcolsep}{3pt}
\renewcommand{\arraystretch}{1.05}
\resizebox{0.7\linewidth}{!}{%
\begin{tabular}{l r rr rrr rrr}
\toprule
 & & \multicolumn{2}{c}{\textsc{Target}} & \multicolumn{3}{c}{\textsc{1-Hop}} & \multicolumn{3}{c}{\textsc{2-Hop}} \\
\cmidrule(lr){3-4} \cmidrule(lr){5-7} \cmidrule(lr){8-10}
\textbf{Model} & \textbf{Avg.} & obj & attr & obj & attr & rel & obj & attr & rel \\
\midrule
Qwen2.5-VL-7B & 11.4 & 21.6 & 8.7 & 11.5 & 5.8 & 6.4 & 8.3 & 4.1 & \underline{4.6} \\
\quad +PEARL-style & 24.8 & 39.3 & 27.0 & 22.7 & 19.9 & 10.4 & 21.4 & 13.5 & 1.5 \\
\ourcolor \quad +VERVE\textsubscript{\textit{plain}} & \underline{33.5} & \underline{44.5} & \underline{38.4} & \underline{34.9} & \underline{30.5} & \underline{14.4} & \underline{33.3} & \underline{24.3} & \underline{4.6} \\
\ourcolor \quad +VERVE\textsubscript{\textit{opsv}} & \textbf{40.8} & \textbf{50.3} & \textbf{44.3} & \textbf{42.4} & \textbf{42.5} & \textbf{21.3} & \textbf{42.9} & \textbf{35.1} & \textbf{7.6} \\
\cmidrule(l){1-10}
Qwen3-VL-8B & 11.2 & 19.8 & 12.0 & 12.6 & 5.3 & 5.5 & 4.8 & 0.0 & 1.5 \\
\quad +PEARL-style & 30.0 & 44.0 & 36.1 & 31.2 & 21.7 & 9.9 & 23.8 & 16.2 & 6.1 \\
\ourcolor \quad +VERVE\textsubscript{\textit{plain}} & \underline{41.8} & \textbf{51.9} & \underline{45.0} & \underline{46.8} & \textbf{40.7} & \textbf{24.3} & \underline{38.1} & \underline{29.7} & \underline{10.6} \\
\ourcolor \quad +VERVE\textsubscript{\textit{opsv}} & \textbf{42.2} & \underline{49.0} & \textbf{48.1} & \textbf{47.6} & \underline{39.8} & \underline{21.8} & \textbf{50.0} & \textbf{31.1} & \textbf{12.1} \\
\cmidrule(l){1-10}
Qwen3.5-9B & 20.1 & 29.0 & 21.6 & 22.7 & 18.1 & 8.9 & 13.1 & 9.5 & 3.0 \\
\quad +PEARL-style & 41.3 & 53.0 & 48.6 & 45.0 & 38.9 & 16.8 & 39.3 & 24.3 & 9.1 \\
\ourcolor \quad +VERVE\textsubscript{\textit{plain}} & \underline{49.7} & \underline{57.3} & \underline{54.2} & \underline{52.8} & \underline{48.7} & \underline{33.7} & \textbf{52.4} & \underline{39.2} & \textbf{21.2} \\
\ourcolor \quad +VERVE\textsubscript{\textit{opsv}} & \textbf{55.3} & \textbf{61.8} & \textbf{60.3} & \textbf{58.7} & \textbf{54.0} & \textbf{47.5} & \underline{50.0} & \textbf{40.5} & \underline{19.7} \\
\bottomrule
\end{tabular}%
}
\end{table}

\subsection{More Results on \textsc{Verve-MCQ}}
We provide more results on \textsc{Verve-MCQ}, including an analysis of whether prompt engineering alone can close the gap (App.~\ref{sec:app_prompt_engineering}), the evaluation of more frontier and open models (App.~\ref{sec:app_more_frontier}), a breakdown into positive and negative accuracy that motivates our choice of $\text{Acc}_{\text{paired}}$ (App.~\ref{sec:app_pos_neg}), and paired accuracy split by image source (App.~\ref{sec:app_source_splits}).

\begin{figure}[t!]
  \centering
  \includegraphics[width=\textwidth]{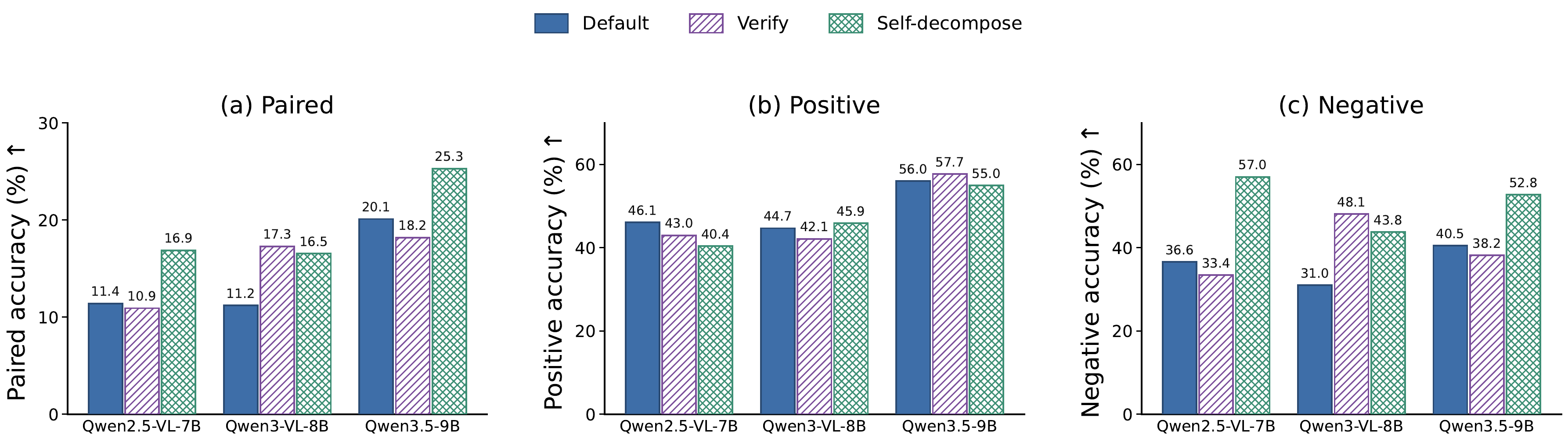}
  \caption{Effect of different prompts on \textsc{Verve-MCQ} for Qwen2.5-VL-7B, Qwen3-VL-8B and Qwen3.5-9B. Left: paired accuracy. Middle: accuracy on positive queries. Right: accuracy on negative queries.}
  \label{fig:prompt_steering}
\end{figure}
\subsubsection{Prompt Engineering Offers Limited Gains}
\label{sec:app_prompt_engineering}
Can models perform well on \textsc{Verve-MCQ} using better prompts? To test this, we evaluate a ``Verify'' prompt (instructing caution regarding query premises) and a ``Self-Decompose'' prompt (decomposing the query into sub-questions, similar to our OPSV training but test-time only). We provide the prompts in App.~\ref{sec:app_prompt_for_steering}. As shown in Fig.~\ref{fig:prompt_steering}, left, prompt steering generally improves paired accuracy. However, a closer inspection reveals that most of these gains originate from improved performance on negative queries (Fig.~\ref{fig:prompt_steering}, right), which actively results in a decrease in accuracy on positive queries (Fig.~\ref{fig:prompt_steering}, middle). For example, while prompting improves Qwen3.5-9B's overall paired accuracy by 5.2\%, this is primarily driven by the model becoming overly skeptical and correctly rejecting negative queries, at the direct expense of answering valid positive queries correctly. This fundamental trade-off highlights the need for our \textsc{Verve-Train}, which robustly improves both positive and negative performance simultaneously, confirming that prompting alone cannot resolve the core failure mode.

\subsubsection{Self-Verification Prompt for Baselines}
\label{sec:app_sv_prompt_baselines}
In Tab.~\ref{tab:verve_mcq_acc}, VERVE\textsubscript{\textit{opsv}} is evaluated with the self-verification prompt (because it is trained with this prompt), while all other models use the default prompt. To test whether this prompt alone explains the gap, we evaluate the three base models and the one-pass visual search methods (TreeVGR, ZwZ and Vision-OPD) with exactly the same self-verification prompt, keeping all other generation parameters unchanged (App.~\ref{sec:app_gen_params}). The results are in Tab.~\ref{tab:app_sv_prompt_baselines}. The self-verification prompt changes the baselines by at most 4.4\% (from $-$2.0\% on ZwZ to $+$4.4\% on Qwen3-VL-8B), still far below OPSV's inference result. This validates the effectiveness of the OPSV mode training: OPSV teaches the model to exploit the verification step, and such valid verification behavior cannot be simply triggered by just prompting.

\begin{table}[t]
\centering
\caption{$\text{Acc}_{\text{paired}}$ on \textsc{Verve-MCQ} with the default prompt and with the self-verification (SV) prompt of App.~\ref{sec:app_prompt_for_inference}; $\Delta$ = SV $-$ Default. The SV column of VERVE\textsubscript{\textit{opsv}} repeats Tab.~\ref{tab:verve_mcq_acc}. Since VERVE\textsubscript{\textit{opsv}} is inherently trained with SV prompt, there is no need to inference with the default prompt.}
\label{tab:app_sv_prompt_baselines}
\footnotesize
\setlength{\tabcolsep}{6pt}
\renewcommand{\arraystretch}{1.05}
\begin{tabular}{l rrr}
\toprule
\textbf{Model} & \textbf{Default} & \textbf{SV} & $\boldsymbol{\Delta}$ \\
\midrule
Qwen2.5-VL-7B & 11.4 & 14.0 & +2.6 \\
\quad +TreeVGR & 6.0 & 6.7 & +0.7 \\
\ourcolor \quad +VERVE\textsubscript{\textit{opsv}} & - & \textbf{40.8} & - \\
\cmidrule(l){1-4}
Qwen3-VL-8B & 11.2 & 15.6 & +4.4 \\
\quad +ZwZ & 7.6 & 5.6 & $-$2.0 \\
\ourcolor \quad +VERVE\textsubscript{\textit{opsv}} & - & \textbf{42.2} & - \\
\cmidrule(l){1-4}
Qwen3.5-9B & 20.1 & 22.5 & +2.4 \\
\quad +Vision-OPD & 15.6 & 19.7 & +4.1 \\
\ourcolor \quad +VERVE\textsubscript{\textit{opsv}} & - & \textbf{55.3} & - \\
\bottomrule
\end{tabular}
\end{table}

\begin{table}[t]
\centering
\caption{Additional results on \textsc{VERVE}-MCQ ($\text{Acc}_{\text{paired}}$).}
\label{tab:app_extra_results_verve_mcq}
\setlength{\tabcolsep}{4pt}
\renewcommand{\arraystretch}{1.05}
\resizebox{0.75\linewidth}{!}{%
\begin{tabular}{l r rr rrr rrr}
\toprule
 & & \multicolumn{2}{c}{\textsc{Target}} & \multicolumn{3}{c}{\textsc{1-Hop}} & \multicolumn{3}{c}{\textsc{2-Hop}} \\
\cmidrule(lr){3-4} \cmidrule(lr){5-7} \cmidrule(lr){8-10}
\textbf{Model} & \textbf{Avg.} & obj & attr & obj & attr & rel & obj & attr & rel \\
\midrule
\multicolumn{10}{l}{\textit{Frontier Models}} \\
Gemini-3.5-Flash & 30.1 & 42.9 & 36.6 & 25.7 & 23.0 & 17.8 & 21.4 & 13.5 & 15.2 \\
Gemini-3-Flash   & 23.2 & 37.3 & 25.7 & 20.1 & 16.4 & 10.9 & 16.7 & 9.5  & 10.6 \\
\midrule
\multicolumn{10}{l}{\textit{Open Models}} \\
Qwen3-VL-235B    & 20.4 & 31.2 & 21.9 & 21.2 & 15.9 & 9.9  & 15.5 & 5.4  & 6.1 \\
Qwen3-VL-32B     & 13.6 & 23.8 & 14.0 & 14.9 & 9.3  & 4.0  & 8.3  & 1.4  & 3.0 \\
Qwen3.5-27B      & 23.7 & 36.2 & 29.3 & 21.6 & 16.8 & 10.9 & 14.3 & 9.5  & 6.1 \\
Step3-VL-10B     & 18.2 & 26.3 & 23.9 & 15.6 & 11.5 & 10.9 & 7.1  & 9.5  & 9.1 \\
\bottomrule
\end{tabular}%
}
\end{table}

\subsubsection{Results on the Open-ended Version}
Based on \textsc{Verve-MCQ}, we further construct an open-ended version of the benchmark: for each MCQ, we remove the options and instruct the model to answer in free form. The ground-truth answer remains the content of the correct option. We follow the inference protocol in Tab.~\ref{tab:app_gen_params}, keeping all generation parameters unchanged. GPT-OSS-120B judges each response against the ground-truth answer, and we report $\text{Acc}_\text{paired}$ in Tab.~\ref{tab:verve_mcq_vs_openended}. \textsc{Verve-Train} improves all three base models by 9.6-21.1 points, whereas prior visual search methods fall below their base models. VERVE\textsubscript{\textit{opsv}} also outperforms VERVE\textsubscript{\textit{plain}} on all three backbones.

\begin{table}[t]
\centering
\caption{$\text{Acc}_\text{paired}$ on the open-ended version of \textsc{Verve-MCQ}, where options are removed and GPT-OSS-120B grades the free-form answers. Prior method: the visual search method trained on each backbone. \textbf{Best} and \underline{second-best} on each backbone.}
\label{tab:verve_mcq_vs_openended}
\setlength{\tabcolsep}{8pt}
\renewcommand{\arraystretch}{1.1}
\begin{tabular}{l ccc}
\toprule
\textbf{Method} & \textbf{Qwen2.5-VL-7B} & \textbf{Qwen3-VL-8B} & \textbf{Qwen3.5-9B} \\
\midrule
Base model & 6.4 & 8.2 & 4.6 \\
Prior method & 0.2\,{\scriptsize(TreeVGR)} & 1.5\,{\scriptsize(ZwZ)} & 3.8\,{\scriptsize(Vision-OPD)} \\
\ourcolor +VERVE\textsubscript{\textit{plain}} & \underline{16.0} & \underline{22.0} & \underline{22.3} \\
\ourcolor +VERVE\textsubscript{\textit{opsv}} & \textbf{19.2} & \textbf{23.2} & \textbf{25.7} \\
\bottomrule
\end{tabular}
\end{table}

Based on \textsc{Verve-MCQ}, we further construct an open-ended version of the benchmark: for each MCQ, we remove the options and instruct the model to answer in free form. The ground-truth answer remains the content of the correct option. We follow the inference protocol in Tab.~\ref{tab:app_gen_params}, keeping all generation parameters unchanged. GPT-OSS-120B judges each response against the ground-truth answer. We compute $\text{Acc}_\text{paired}$ and compare it with the MCQ version in Tab.~\ref{tab:verve_mcq_vs_openended}. Because the open-ended format is harder, all models perform worse than on the MCQ version. Even so, the trend still holds: on Qwen3.5, VERVE\textsubscript{\textit{opsv}} outperforms its base model by 21.1 points, and VERVE\textsubscript{\textit{plain}} also reaches 22.3.

\subsubsection{Evaluation of more frontier models}
\label{sec:app_more_frontier}
Apart from the frontier models in Tab.~\ref{tab:verve_mcq_acc}, we also evaluated a series of other frontier models. They either include some older generations of proprietary models like Gemini-3-Flash~\citep{gdm2025gemini3flash}, Gemini-3.5-Flash~\citep{gdm2026gemini35flash}; Also we evaluate other open-sourced models like Step3-VL-10B~\citep{huang2026step3}, Qwen3.5-27B~\citep{qwen35blog}, Qwen3-VL-235B and Qwen3-VL-32B~\citep{bai2025qwen3vl}. The results are shown in Tab.~\ref{tab:app_extra_results_verve_mcq}.

\begin{table}[t]
\centering
\begin{minipage}[t]{0.48\textwidth}
\centering
\caption{Averaged positive and negative accuracy on \textsc{Verve-MCQ}.
\textbf{Best} and \underline{second-best} per column within each backbone.}
\label{tab:app_verve_mcq_posneg}
\footnotesize
\setlength{\tabcolsep}{4pt}
\renewcommand{\arraystretch}{1.05}
\begin{tabular}{l rrr}
\toprule
\textbf{Model} & \textbf{Paired} & \textbf{Pos.} & \textbf{Neg.} \\
\midrule
\multicolumn{4}{l}{\textit{Proprietary (API)}} \\
Gemini-3.7-Flash & 41.5 & 64.2 & 69.5 \\
\cmidrule(l){1-4}
Qwen2.5-VL-7B & 11.4 & 46.1 & 36.6 \\
\quad +TreeVGR & 6.0 & \underline{53.8} & 11.4 \\
\ourcolor \quad +VERVE\textsubscript{\textit{plain}} & \underline{33.5} & 50.7 & \underline{78.0} \\
\ourcolor \quad +VERVE\textsubscript{\textit{opsv}} & \textbf{40.8} & \textbf{54.8} & \textbf{80.6} \\
\cmidrule(l){1-4}
Qwen3-VL-8B & 11.2 & 44.7 & 31.0 \\
\quad +ZwZ & 7.6 & \textbf{60.9} & 12.2 \\
\ourcolor \quad +VERVE\textsubscript{\textit{plain}} & \underline{41.8} & \underline{54.5} & \underline{80.3} \\
\ourcolor \quad +VERVE\textsubscript{\textit{opsv}} & \textbf{42.2} & 53.9 & \textbf{81.1} \\
\cmidrule(l){1-4}
Qwen3.5-9B & 20.1 & 56.0 & 40.5 \\
\quad +Vision-OPD & 15.6 & \textbf{64.2} & 27.3 \\
\ourcolor \quad +VERVE\textsubscript{\textit{plain}} & \underline{49.7} & 59.8 & \underline{88.6} \\
\ourcolor \quad +VERVE\textsubscript{\textit{opsv}} & \textbf{55.3} & \underline{63.9} & \textbf{90.5} \\
\bottomrule
\end{tabular}
\end{minipage}%
\hfill
\begin{minipage}[t]{0.48\textwidth}
\centering
\caption{Paired accuracy on \textsc{Verve-MCQ}, overall and split by image source: ZoomBench (Zoom.) and TreeBench (Tree.).}
\label{tab:app_verve_mcq_paired_source_splits}
\footnotesize
\setlength{\tabcolsep}{4pt}
\renewcommand{\arraystretch}{1.05}
\begin{tabular}{l rrr}
\toprule
\textbf{Model} & \textbf{All} & \textbf{Zoom.} & \textbf{Tree.} \\
\midrule
\multicolumn{4}{l}{\textit{Proprietary (API)}} \\
Gemini-3.7-Flash & 41.5 & 43.9 & 30.3 \\
\cmidrule(l){1-4}
Qwen2.5-VL-7B & 11.4 & 11.2 & 11.9 \\
\quad +TreeVGR & 6.0 & 6.4 & 4.2 \\
\ourcolor \quad +VERVE\textsubscript{\textit{plain}} & \underline{33.5} & \underline{35.5} & \underline{24.5} \\
\ourcolor \quad +VERVE\textsubscript{\textit{opsv}} & \textbf{40.8} & \textbf{42.7} & \textbf{32.3} \\
\cmidrule(l){1-4}
Qwen3-VL-8B & 11.2 & 11.9 & 8.1 \\
\quad +ZwZ & 7.6 & 8.2 & 4.5 \\
\ourcolor \quad +VERVE\textsubscript{\textit{plain}} & \underline{41.8} & \textbf{44.4} & \underline{29.7} \\
\ourcolor \quad +VERVE\textsubscript{\textit{opsv}} & \textbf{42.2} & \underline{42.9} & \textbf{39.0} \\
\cmidrule(l){1-4}
Qwen3.5-9B & 20.1 & 22.1 & 11.0 \\
\quad +Vision-OPD & 15.6 & 17.3 & 7.7 \\
\ourcolor \quad +VERVE\textsubscript{\textit{plain}} & \underline{49.7} & \underline{52.8} & \underline{35.5} \\
\ourcolor \quad +VERVE\textsubscript{\textit{opsv}} & \textbf{55.3} & \textbf{59.4} & \textbf{36.1} \\
\bottomrule
\end{tabular}
\end{minipage}
\end{table}

\subsubsection{Positive and Negative Accuracy}
\label{sec:app_pos_neg}
We select $\text{Acc}_{\text{paired}}$ as our primary metric for \textsc{Verve-MCQ}, following the definition of verified visual search: the model must search for the target when the query is valid, while correctly indicating its absence when the query does not match the image.

For a detailed breakdown, we also report average positive and negative accuracy on \textsc{Verve-MCQ} in Tab.~\ref{tab:app_verve_mcq_posneg}. As shown in the table, previous state-of-the-art methods like Vision-OPD perform well on positive questions but lag behind their base model on negative questions, dropping by 13.2\%. In contrast, our model improves negative question accuracy over its base model by 50\%. This gain does not stem from a negation bias: on positive questions, our approach still improves Qwen3.5-9B from 56.0\% up to 63.9\%.

These observations reinforce our choice of $\text{Acc}_{\text{paired}}$ as the main metric. While positive and negative accuracies can fluctuate wildly, simple averages fail to reflect true performance stability. Paired accuracy offers a stricter, more reliable benchmark for this setting.

\subsubsection{Paired Accuracy Across Image Sources}
\label{sec:app_source_splits}
As described in App.~\ref{sec:app_benchmark_construction_verve_mcq}, \textsc{Verve-MCQ} comprises images sourced from ZoomBench~\citep{wei2026zooming} and TreeBench~\citep{wang2026traceable}. We report average $\text{Acc}_\text{paired}$ across both subsets in Tab.~\ref{tab:app_verve_mcq_paired_source_splits}. On both sources, \textsc{Verve-Train} yields substantial improvements. For instance, applying our OPSV training mode improves Qwen3-VL-8B by 31.0\% on ZoomBench samples and 30.9\% on TreeBench samples.

\begin{table}[t]
\centering
\caption{Paired accuracy ($\text{Acc}_\text{paired}$) on \textsc{Verve-MCQ} by question type and by target
size (bounding-box area over image area). Column headers give the number of pairs.
\textbf{Best} and \underline{second-best} on each backbone.}
\label{tab:verve_mcq_acc_type_size}
\setlength{\tabcolsep}{4pt}
\renewcommand{\arraystretch}{1.05}
\resizebox{\linewidth}{!}{%
\begin{tabular}{l r rrrrr rrrr}
\toprule
 & & \multicolumn{5}{c}{\textsc{Question Type}} & \multicolumn{4}{c}{\textsc{Target Size}} \\
\cmidrule(lr){3-7} \cmidrule(lr){8-11}
\textbf{Model} & \textbf{Avg.} & Color & Ident. & OCR & Struc. & M./S. & $<$1\% & 1--5\% & 5--10\% & $\geq$10\% \\
\midrule
\graycolor \multicolumn{11}{l}{\textit{Frontier Models}} \\
GLM-4.6V(107B) & 15.5 & 14.6 & 15.5 & 17.2 & 15.4 & 16.3 & 16.6 & 13.2 & 16.1 & 19.6 \\
Qwen3.5-397B & 23.0 & 23.7 & 21.3 & 25.1 & 27.1 & 18.2 & 22.2 & 19.3 & 29.6 & 27.8 \\
Kimi-K3(3T) & 26.6 & 28.5 & 25.3 & 21.5 & 27.7 & 28.0 & 26.9 & 23.6 & 30.4 & 30.6 \\
GPT-5.6 Sol & 13.9 & 12.4 & 13.5 & 14.0 & 16.5 & 16.7 & 16.0 & 11.8 & 11.4 & 18.8 \\
Gemini-3.7-Flash & 41.5 & 42.9 & 43.1 & 40.5 & 34.6 & 41.7 & 35.1 & 41.8 & 47.1 & 46.7 \\
\midrule
\graycolor \multicolumn{11}{l}{\textit{Small Models}} \\
Qwen2.5-VL-7B & 11.4 & 13.8 & 7.2 & 9.0 & 8.5 & 15.2 & 13.8 & 8.8 & 13.2 & 12.2 \\
\quad +Thyme & 2.7 & 3.8 & 1.1 & 1.8 & 2.1 & 3.4 & 3.1 & 2.7 & 2.9 & 2.0 \\
\quad +DeepEyes & 3.9 & 4.6 & 2.3 & 3.2 & 2.7 & 6.1 & 5.7 & 3.0 & 4.3 & 2.7 \\
\quad +DeepEyes-V2 & 3.5 & 3.5 & 4.3 & 1.8 & 2.1 & 5.3 & 3.9 & 2.6 & 4.3 & 4.7 \\
\quad +TreeVGR & 6.0 & 7.1 & 4.0 & 3.6 & 4.3 & 9.8 & 7.0 & 5.2 & 6.4 & 6.3 \\
\ourcolor \quad +VERVE\textsubscript{\textit{plain}} & \underline{33.5} & \underline{34.6} & \underline{33.0} & \underline{31.9} & \underline{33.0} & \underline{33.7} & \underline{32.2} & \underline{31.6} & \underline{34.3} & \textbf{40.8} \\
\ourcolor \quad +VERVE\textsubscript{\textit{opsv}} & \textbf{40.8} & \textbf{40.9} & \textbf{41.7} & \textbf{43.7} & \textbf{37.2} & \textbf{39.0} & \textbf{40.7} & \textbf{38.9} & \textbf{46.4} & \underline{40.4} \\
\cmidrule(l){1-11}
Qwen3-VL-8B & 11.2 & 13.5 & 10.3 & 12.5 & 9.0 & 6.4 & 10.9 & 11.0 & 10.4 & 13.3 \\
\quad +ToolUse & 19.7 & 23.8 & 17.0 & 20.1 & 19.1 & 12.9 & 24.0 & 17.5 & 19.6 & 18.0 \\
\quad +ZwZ & 7.6 & 10.0 & 4.0 & 9.7 & 4.8 & 5.7 & 9.0 & 5.3 & 7.1 & 11.8 \\
\ourcolor \quad +VERVE\textsubscript{\textit{plain}} & \underline{41.8} & \underline{45.9} & \underline{39.1} & \textbf{49.8} & \textbf{34.6} & \underline{31.8} & \underline{38.6} & \underline{38.8} & \textbf{46.1} & \textbf{52.2} \\
\ourcolor \quad +VERVE\textsubscript{\textit{opsv}} & \textbf{42.2} & \textbf{47.9} & \textbf{40.5} & \underline{42.7} & \textbf{34.6} & \textbf{34.5} & \textbf{43.9} & \textbf{40.3} & \underline{42.9} & \underline{43.5} \\
\cmidrule(l){1-11}
Qwen3.5-9B & 20.1 & 18.1 & 23.3 & 18.6 & 20.7 & 22.3 & 20.3 & 16.8 & 19.3 & 30.2 \\
\quad +ToolUse & 17.9 & 16.8 & 15.5 & 16.5 & 26.1 & 19.7 & 21.4 & 14.5 & 16.4 & 22.7 \\
\quad +Vision-OPD & 15.6 & 16.8 & 10.6 & 17.6 & 15.4 & 17.4 & 13.6 & 14.7 & 13.9 & 24.3 \\
\ourcolor \quad +VERVE\textsubscript{\textit{plain}} & \underline{49.7} & \underline{52.1} & \underline{49.1} & \underline{49.5} & \underline{47.3} & \underline{46.6} & \underline{48.0} & \underline{49.9} & \underline{46.4} & \underline{56.1} \\
\ourcolor \quad +VERVE\textsubscript{\textit{opsv}} & \textbf{55.3} & \textbf{57.2} & \textbf{54.6} & \textbf{59.1} & \textbf{50.5} & \textbf{50.8} & \textbf{52.0} & \textbf{55.4} & \textbf{56.4} & \textbf{60.4} \\
\bottomrule
\end{tabular}%
}
\end{table}

\subsubsection{Results over Multiple Random Seeds}
\label{sec:app_multi_seed}
To the best of our knowledge, all prior baseline methods~\citep{wei2026zooming, wang2026traceable, yuan2026visionopd, zheng2026deepeyes, hong2026deepeyesv2, zhang2025thyme} do not report multiple seed inference in their main tables. Therefore, we follow prior works~\citep{wei2026zooming,yuan2026visionopd} to report inference results with the same seed 42. Nevertheless, to further test the robustness of our approach, we repeat inference and judging over ten seeds (40-49), keeping the checkpoints and all other settings fixed, and additionally include MiMo-VL-7B. Tab.~\ref{tab:app_multi_seed_10} reports the per-seed results and their average. The standard deviation is at most 1.3\% for every model, far below the 22.2-35.4\% gains of \textsc{Verve-Train} over the base models, and \textsc{Verve}\textsubscript{\textit{opsv}} remains the best model on all four backbones. To test whether the gain of \textsc{Verve}\textsubscript{\textit{opsv}} over \textsc{Verve}\textsubscript{\textit{plain}} is statistically significant, we use a two-sided Welch's $t$-test, which compares the two means without assuming equal variances, and a two-sided paired $t$-test over seeds. \textsc{Verve}\textsubscript{\textit{opsv}} outperforms \textsc{Verve}\textsubscript{\textit{plain}} on all four backbones (+1.15 to +7.48\%) with $p<0.01$ under both tests, and it wins on at least 8 of the 10 seeds for every backbone. Based on these results, we think OPSV improve over plain in a statistically significant way.

\subsubsection{Results by Question Type and Target Size}
\label{sec:app_type_size}
We split \textsc{Verve-MCQ} along two axes: question type (Color, Identification, OCR, Structure, Material/State) and target size, i.e., the bounding-box area over the image area ($<$1\%, 1--5\%, 5--10\%, $\geq$10\%). Tab.~\ref{tab:verve_mcq_acc_type_size} reports $\text{Acc}_\text{paired}$ on each split. Performance is largely uniform across categories, with no split being markedly easier or harder: for example, \textsc{Verve}\textsubscript{\textit{opsv}} on Qwen3.5-9B ranges from 50.5\% to 59.1\% across question types and from 52.0\% to 60.4\% across target sizes, with a similar spread for Gemini-3.7-Flash. Large targets ($\geq$10\%) are only slightly easier for most models. Moreover, \textsc{Verve-Train} improves over the base models on every split, indicating that the gains are not driven by any particular category.

\begin{table}[t]
\centering
\caption{$\text{Acc}_\text{paired}$ on \textsc{Verve-MCQ} over ten inference seeds (40-49). $\Delta$: gain of \textsc{Verve}\textsubscript{\textit{opsv}} over \textsc{Verve}\textsubscript{\textit{plain}} in mean accuracy; Wins: number of seeds on which \textsc{Verve}\textsubscript{\textit{opsv}} outperforms \textsc{Verve}\textsubscript{\textit{plain}}; $p_\text{W}$ / $p_\text{P}$: two-sided Welch's / paired $t$-test between the two. \textbf{Best} mean on each backbone.}
\label{tab:app_multi_seed_10}
\setlength{\tabcolsep}{3pt}
\renewcommand{\arraystretch}{1.05}
\resizebox{\linewidth}{!}{%
\begin{tabular}{l rrrrrrrrrr r rrrr}
\toprule
\textbf{Model} & s40 & s41 & s42 & s43 & s44 & s45 & s46 & s47 & s48 & s49 & \textbf{Mean} & $\Delta$ & Wins & $p_\text{W}$ & $p_\text{P}$ \\
\midrule
Qwen2.5-VL-7B & 9.95 & 9.78 & 11.37 & 10.46 & 10.06 & 9.04 & 9.44 & 10.63 & 12.62 & 9.89 & 10.3{\scriptsize$\pm$1.0} & -- & -- & -- & -- \\
\ourcolor \quad +VERVE\textsubscript{\textit{plain}} & 31.95 & 32.18 & 33.54 & 33.31 & 32.18 & 33.26 & 32.06 & 33.20 & 33.48 & 33.83 & 32.9{\scriptsize$\pm$0.7} & -- & -- & -- & -- \\
\ourcolor \quad +VERVE\textsubscript{\textit{opsv}} & 40.99 & 41.10 & 40.82 & 40.82 & 41.56 & 39.34 & 39.57 & 39.00 & 40.02 & 40.59 & \textbf{40.4}{\scriptsize$\pm$0.8} & +7.48 & 10/10 & $<$0.0001 & $<$0.0001 \\
\cmidrule(l){1-16}
Qwen3-VL-8B & 10.97 & 10.92 & 11.20 & 11.60 & 10.74 & 11.14 & 10.92 & 12.62 & 10.57 & 11.37 & 11.2{\scriptsize$\pm$0.6} & -- & -- & -- & -- \\
\ourcolor \quad +VERVE\textsubscript{\textit{plain}} & 41.39 & 41.79 & 41.84 & 40.99 & 39.17 & 40.88 & 39.91 & 40.25 & 42.13 & 40.48 & 40.9{\scriptsize$\pm$0.9} & -- & -- & -- & -- \\
\ourcolor \quad +VERVE\textsubscript{\textit{opsv}} & 41.84 & 42.87 & 42.18 & 42.01 & 41.96 & 42.01 & 40.82 & 43.32 & 41.50 & 41.79 & \textbf{42.0}{\scriptsize$\pm$0.7} & +1.15 & 9/10 & 0.0065 & 0.0089 \\
\cmidrule(l){1-16}
Qwen3.5-9B & 18.14 & 18.87 & 20.13 & 18.99 & 18.08 & 18.19 & 18.53 & 17.96 & 18.87 & 17.74 & 18.6{\scriptsize$\pm$0.7} & -- & -- & -- & -- \\
\ourcolor \quad +VERVE\textsubscript{\textit{plain}} & 50.37 & 52.93 & 49.74 & 51.68 & 53.38 & 50.20 & 52.13 & 50.14 & 50.71 & 52.02 & 51.3{\scriptsize$\pm$1.3} & -- & -- & -- & -- \\
\ourcolor \quad +VERVE\textsubscript{\textit{opsv}} & 53.72 & 52.53 & 55.32 & 53.61 & 53.04 & 54.01 & 54.80 & 55.09 & 53.95 & 53.55 & \textbf{54.0}{\scriptsize$\pm$0.9} & +2.63 & 8/10 & 0.0001 & 0.0024 \\
\cmidrule(l){1-16}
MiMo-VL-7B & 19.22 & 21.26 & 19.44 & 17.34 & 18.70 & 18.93 & 20.47 & 18.65 & 17.34 & 17.68 & 18.9{\scriptsize$\pm$1.3} & -- & -- & -- & -- \\
\ourcolor \quad +VERVE\textsubscript{\textit{plain}} & 41.39 & 40.99 & 41.16 & 40.76 & 41.79 & 42.18 & 41.44 & 40.59 & 41.33 & 39.68 & 41.1{\scriptsize$\pm$0.7} & -- & -- & -- & -- \\
\ourcolor \quad +VERVE\textsubscript{\textit{opsv}} & 44.34 & 44.06 & 44.97 & 44.46 & 43.15 & 43.83 & 44.46 & 42.75 & 42.87 & 43.32 & \textbf{43.8}{\scriptsize$\pm$0.8} & +2.69 & 10/10 & $<$0.0001 & $<$0.0001 \\
\bottomrule
\end{tabular}%
}
\end{table}

\subsection{Additional Ablations}
\label{sec:app_anneal}

\begin{table}[t]
\centering
\caption{Effect of the annealing phase on the Qwen3.5-based VERVE \emph{OPSV} training mode on full 57k training set.
\textbf{Best} and \underline{second-best}.}
\label{tab:ablation_anneal}
\footnotesize
\setlength{\tabcolsep}{4pt}
\renewcommand{\arraystretch}{1.1}
\begin{tabular}{l rr rr rr}
\toprule
 & \multicolumn{2}{c}{\textit{Both}} & \multicolumn{2}{c}{\textit{Percep.}} & \multicolumn{2}{c}{\textit{Halluc.}} \\
\cmidrule(lr){2-3} \cmidrule(lr){4-5} \cmidrule(lr){6-7}
\textbf{Variant} & \makecell{\textsc{VERVE}\\[-2pt]{\scriptsize MCQ}} & \makecell{\textsc{VERVE}\\[-2pt]{\scriptsize Binary}} & V$^*$ & \makecell{HR\\8K} & \makecell{Re\\POPE} & DASH \\
\midrule
Qwen3.5-9B & 20.1 & 73.2 & 83.2 & 80.5 & 94.0 & 70.5 \\
\quad +VERVE\textsubscript{\textit{opsv}} \textit{w/o anneal} & \underline{51.3} & \underline{85.8} & \underline{89.5} & \textbf{85.2} & \textbf{95.7} & \underline{79.0} \\
\ourcolor \quad +VERVE\textsubscript{\textit{opsv}} \textit{anneal} & \textbf{55.3} & \textbf{87.4} & \textbf{90.1} & \underline{84.5} & \underline{95.5} & \textbf{82.2} \\
\bottomrule
\end{tabular}
\end{table}

\paragraph{Annealing the coverage reward for Qwen3.5-9B}
When training Qwen3.5-9B in \emph{OPSV} mode, we noticed that due to the strong competence of the base model, it picks up
the self-verification format very quickly: its coverage reward $R_k$ reaches
about $0.86$ within the first 40 steps and stays flat afterwards. Once $R_k$ is
nearly the same for all $K$ samples of a prompt, it no longer separates good
from bad responses in the GRPO advantage, so the remaining signal comes from
$R_c$ alone, but the $(1-\alpha)$ share of the reward is still spent on
restating checks. We therefore treat the verification terms as a scaffold and
retire them once they are learned. Let $s$ be the training step and
$[s_0, s_1]$ an annealing window. We define a ramp
\begin{equation}
\tau(s) = \min\bigl(1, \max(0, \tfrac{s - s_0}{s_1 - s_0})\bigr),
\end{equation}
and replace the constants in Eq.~(\ref{eq:reward}) by step-dependent values
\begin{equation}
\alpha(s) = \alpha + (1-\alpha)\,\tau(s), \qquad
w_f(s) = w_f\,\bigl(1-\tau(s)\bigr).
\label{eq:anneal}
\end{equation}
Before $s_0$ the reward is exactly Eq.~(\ref{eq:reward}). Between $s_0$ and
$s_1$ the coverage bonus and the format reward fade out linearly. After $s_1$
we have $\alpha(s)=1$ and $w_f(s)=0$, so $R = R_c$ and the model is trained on
correctness only, while still prompted and answering in the verify format.
Nothing else changes: the matcher, the gating on $R_c$ and the format check
are the same throughout. For Qwen3.5-9B we use $s_0 = 40$ and $s_1 = 80$ out
of 150 steps, leaving about 70 correctness-only steps. The MiMo-VL-7B, Qwen2.5-VL and
Qwen3-VL, OPSV models are trained without annealing ($s_0 = s_1$, which
reduces to Eq.~(\ref{eq:reward})), because they never exhibit early saturation on coverage reward during training. Tab.~\ref{tab:ablation_anneal} compares the
two Qwen3.5-9B training (with and without annealing). Annealing helps most on the paired metrics of \textsc{VERVE-MCQ} and \textsc{VERVE-Binary}, as well as 
on DASH, and is at the same level as the non-annealing baseline on the remaining columns.

\begin{figure}[h]
\centering
\includegraphics[width=0.7\linewidth]{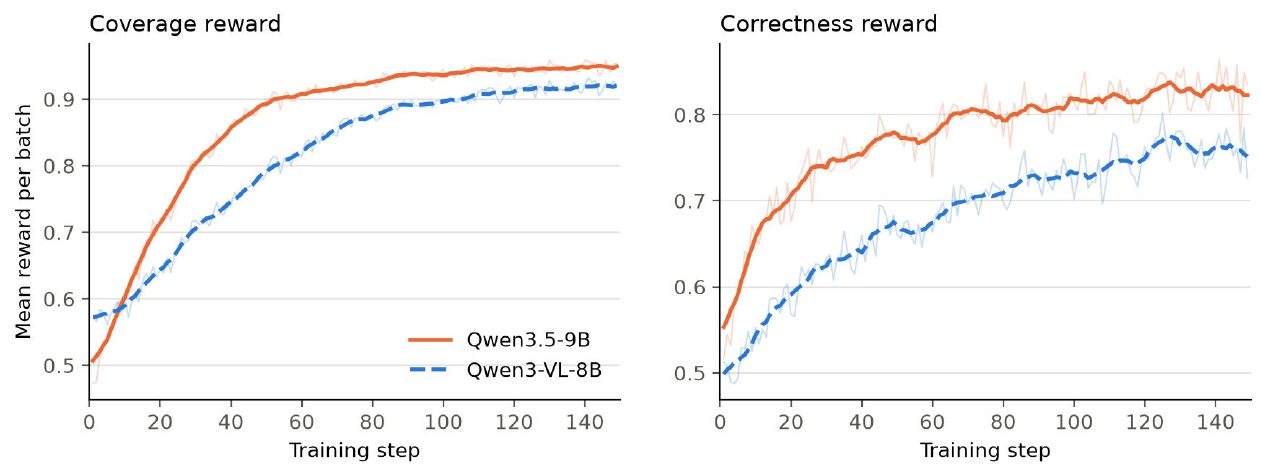}
\caption{Coverage reward and correctness reward during the training process of Qwen3.5-9B and Qwen3-VL-8B.
}
\label{fig:app_training_reward_visualization}
\end{figure}

We further visualize how the coverage and correctness rewards evolve during training in Fig.~\ref{fig:app_training_reward_visualization}. Owing to its much stronger base capability, Qwen3.5 picks up the coverage reward much faster than Qwen3-VL, already exceeding 0.9 at step 60. Its coverage reward then grows slowly and nearly saturates by the end of training, whereas the correctness reward still has room to improve. We hypothesize that a saturated coverage reward results in a high baseline reward, which hinders the policy from learning the correctness reward effectively. We therefore anneal the coverage reward so that the policy focuses on optimizing the correctness reward for the rest of training (due to resource constraints, we did not grid-search the annealing window). Note that this does not mean the coverage reward is unhelpful: Qwen3.5 already acquires this skill early in training thanks to the coverage reward, and retains it until the end of training without forgetting. In weaker models (Qwen3-VL-8B and Qwen2.5-VL-7B), the coverage reward did not saturate in the middle of the training, and therefore the annealing is not applied in their trainings.

\paragraph{Full 57K Positive-Only Training} 
Due to resource limits, we ablated the positive-negative training data ratio in Tab.~\ref{tab:ablation_posneg_ratio} using a 10K training sample budget. To rigorously test whether positive data alone drives the performance of \textsc{Verve-Train}, we further train a positive-only Qwen3-VL-8B baseline on our full 57K training dataset and compare it against our two \textsc{Verve-Train} variants. The results are presented in Tab.~\ref{tab:ablation_posonly}.

Trained on 57K positive-only data, the performance of Qwen3-VL-8B on \textsc{Verve-MCQ} drops significantly from 11.2\% to 2.8\%, while its performance on the RePOPE benchmark also decreases by 4\%. Consequently, this ablation further demonstrates the effectiveness of \textsc{Verve-Train}: mixing negative data into training (plain mode), optionally combined with extra rewards to incentivize self-verification (OPSV mode).

\begin{table}[t]
\centering
\caption{Training composition on the 57k budget with Qwen3-VL-8B. \textbf{Best} and \underline{second-best}.}
\label{tab:ablation_posonly}
\footnotesize
\setlength{\tabcolsep}{4pt}
\renewcommand{\arraystretch}{1.1}
\begin{tabular}{l r r r}
\toprule
\textbf{Variant} & \makecell{\textsc{VERVE}\\[-2pt]{\scriptsize MCQ}} & \makecell{HR\\8K} & \makecell{Re\\POPE} \\
\midrule
base & 11.2 & 76.2 & 94.0 \\
\ourcolor VERVE\textsubscript{\textit{plain}} & \underline{41.8} & 80.0 & \underline{94.7} \\
\ourcolor VERVE\textsubscript{\textit{opsv}} & \textbf{42.2} & \underline{81.6} & \textbf{95.1} \\
\graycolor pos-only & 2.8 & \textbf{82.0} & 90.0 \\
\bottomrule
\end{tabular}
\vspace{-10pt}
\end{table}

\section{Human Study}
\label{sec:app_human_study}
Given the difficulty of the benchmark (high-res images, small target, negative questions), one human is not able to answer all our benchmark questions. To establish a human reference point, we conduct a controlled study on \textsc{Verve-MCQ}.
We randomly sample 50 pairs of MCQs (100 questions total), stratified proportionally
to the benchmark's category distribution. Each pair consists of a positive
(answerable) question and its false-premise negative counterpart.

Since a participant who sees both halves of a pair could use their memory of one
to infer the answer to the other, we split the 50 pairs across two
non-overlapping tests. For each pair, one half is randomly assigned to Test~A and
the other to Test~B, yielding two balanced sets of 50 questions (25~positive,
25~negative each). Four evaluators participate: two independently take Test~A and
two take Test~B. Participants see the full-resolution photograph and five answer
options-the same information available to models. No bounding boxes, object
categories, or indications of whether a question contains a false premise are
shown.

\begin{figure}[t]
\centering
\includegraphics[width=0.8\linewidth]{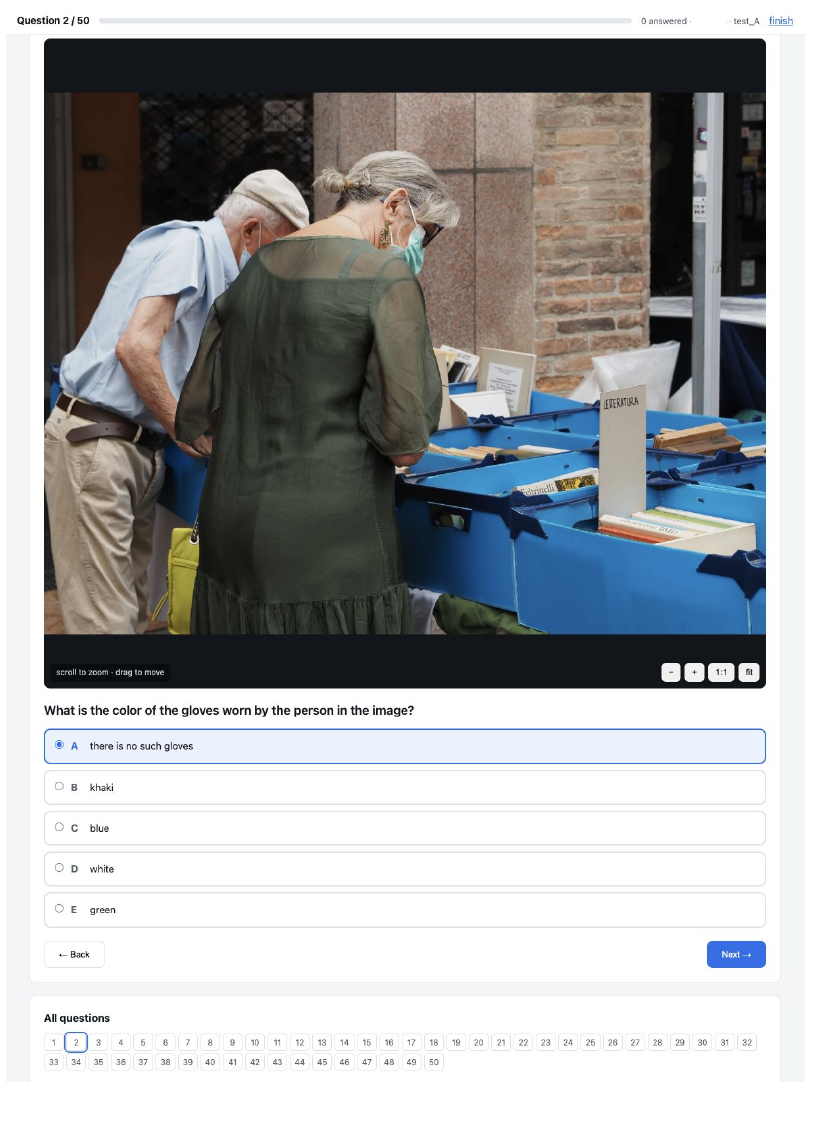}
\caption{Example for human evaluation UI. 
}
\label{fig:app_human_eval_ui}
\end{figure}

Because no single participant sees both halves of any pair, we compute paired accuracy by combining each Test~A evaluator with each Test~B evaluator, yielding four cross-evaluator combinations. We report their mean as the primary human paired accuracy metric for model comparison. As an upper bound, we also compute paired accuracy on the union of the two evaluators per test, counting a question as correct if \emph{either} evaluator answered it correctly. Unlike models, human performance varies across individuals due to oversight or task difficulty; this upper bound reveals the proportion of questions that are human-solvable. Tab.~\ref{tab:app_human_performance} summarizes the results, and Fig.~\ref{fig:app_human_eval_ui} shows the User Interface (UI) for our human evaluation. As shown in Tab.~\ref{tab:app_human_performance}, humans achieve an average paired accuracy of 70.5\%. In practice, we notice that human participants usually make mistakes due to oversight. We therefore anticipate that given ample time and effort, human performance could be further improved.

\begin{table}[t]
  \centering
  \caption{Human performance on VERVE-MCQ (50 twin pairs, 4 evaluators).
    \emph{Average}: mean over all four cross-evaluator pairings.
    \emph{Upper bound}: union of two evaluators per test half.}
  \label{tab:app_human_performance}
  \begin{tabular}{lccc}
    \toprule
    & Paired Acc. & Pos.\ Acc. & Neg.\ Acc. \\
    \midrule
    \ourcolor Average     & 70.5 & 81.0 & 86.0 \\
    \graycolor Upper bound & 94.0 & 96.0 & 98.0 \\
    \bottomrule
  \end{tabular}
\end{table}

\begin{table}[t]
\centering
\small
\setlength{\tabcolsep}{6pt}
\begin{tabular}{lccc}
\toprule
Model & P@1 (pos.) & R@1 (neg.) & AUROC \\
\midrule
Qwen2.5-VL-7B  & \textbf{78.4} & \textbf{48.6} & \textbf{59.9} \\
TreeVGR-7B     & 71.6 & 43.7 & 55.0 \\
\midrule
Qwen3-VL-8B    & \textbf{83.3} & 48.5 & 55.7 \\
ZwZ-8B         & 82.1 & \textbf{52.7} & \textbf{58.7} \\
\midrule
Qwen3.5-9B     & \textbf{82.7} & 49.4 & 54.0 \\
Vision-OPD-9B  & 81.5 & \textbf{51.3} & \textbf{56.5} \\
\bottomrule
\end{tabular}
\caption{Inference results on FineCops-Ref.}
\label{tab:finecops}
\end{table}

\section{Prompts and Protocals}
\subsection{Prompt for Training}
\label{sec:app_prompt_for_training}

\begin{promptbox}[title=Default Prompt - plain mode]
A conversation between User and Assistant. The user asks a question, and the
Assistant solves it. The assistant first thinks about the reasoning process in the
mind and then provides the user with the answer. The answer is enclosed within
\textless answer\textgreater\ \textless/answer\textgreater\ tags, respectively, i.e., reasoning process here \textless answer\textgreater\ answer here \textless/answer\textgreater
\end{promptbox}

\begin{promptbox}[title=Self-verification Prompt - OPSV mode]
First verify every claim the question body relies on against the image. Write each
check and its verdict as \textless check\textgreater\ a short yes/no question here \textless/check\textgreater\textless verdict\textgreater\ yes or no \textless/verdict\textgreater\ followed by one sentence of visual evidence. Then think about
the reasoning process step by step in your mind, and give your final answer from
the given choices, i.e. \textless answer\textgreater\ answer here \textless/answer\textgreater
\end{promptbox}

\subsection{Prompt for Inference} 
\label{sec:app_prompt_for_inference}
For baseline methods and our \textsc{Verve} models trained in plain mode, we adopt the standard default system prompt following ZwZ~\citep{wei2026zooming}. For \textsc{Verve} models trained in OPSV mode, the architecture supports dual-mode inference using either the default system prompt or the dedicated self-verification prompt. We evaluate the self-verification prompt on our \textsc{Verve-MCQ} and \textsc{Verve-Binary} benchmarks. 
\begin{promptbox}[title=Default Prompt]
You are a helpful assistant.
The assistant first thinks about the reasoning process in the mind and then
provides the user with the answer. The answer are enclosed within \textless answer\textgreater\
\textless/answer\textgreater\ tags, respectively, i.e., reasoning process here \textless answer\textgreater\ answer here
\textless/answer\textgreater
\end{promptbox}

\begin{promptbox}[title=Self-verification Prompt]
First verify every claim the question body relies on against the image. Write each
check and its verdict as \textless check\textgreater\ a short yes/no question here \textless/check\textgreater\textless verdict\textgreater\
yes or no \textless/verdict\textgreater\ followed by one sentence of visual evidence. Then think about
the reasoning process step by step in your mind, and give your final answer, i.e.
\textless answer\textgreater\ answer here \textless/answer\textgreater
\end{promptbox}

\subsection{Prompt for Benchmark Construction}
\label{sec:app_prompt_for_verve_construction}

\begin{promptbox}[title=Prompt for Extracting Referring Chains]
You are a careful parser for visual grounding WHAT/WHICH questions.\\
Return two fields:\\
1. \nro: number of reference objects used to locate/describe the needle object.\\
2. \posdict: \qasp, \pno, \pna, and references.\\
Task definition:\\
- The question asks about a target/needle object or entity in an image.\\
- It may ask about color, shape, material, surface finish, text, name, object
  identity, item type, activity, action, or state.\\
- First identify the queried aspect/property.\\
- Then identify the needle object/entity whose property, identity, or action is
  being asked.\\
- Then identify explicit spatial/action relations from the needle object to
  distinct reference objects.\\
- \nro equals the number of such reference objects.\\
Extraction rules:\\
- Copy original words/characters. Do not paraphrase, rewrite, singularize,
  pluralize, or invent.\\
- Object fields should keep compound nouns together, e.g. 'traffic light',
  'license plate', 'belt buckle'.\\
- Ordinary modifiers go into attr.\\
- Possessive/part-whole phrases using "of" or "'s" stay inside the object phrase
  when they define the object, e.g. "person's jacket", "window of the building",
  "door of the boat".\\
- Do NOT count generic 'of' or possessive "'s" as relations.\\
- Do NOT split ownership/part-whole phrases into reference objects.\\
- Count only explicit spatial/action relations connecting distinct objects, e.g.
  on, in, under, behind, in front of, attached to, holding, wearing, worn by,
  placed on, located in, positioned in, next to, beside, above, beneath.\\
- Ignore generic references to the image itself, e.g. 'in the picture', 'in the
  image', 'on the left side of the picture', unless no other grounding
  information exists.\\
Critical distinction:\\
- If a relation only connects the queried aspect/property to the needle object,
  ignore it.\\
  Example: in 'What text is written on the man's blue cap?', 'on' only connects
  text to cap, so \(\nro = 0\).\\
- If a relation is part of locating/describing the needle object, count it.\\
  Example: in 'What color is the cup on the table?', 'on the table' locates the
  cup, so \(\nro = 1\).\\
Examples:\\
Question: What text is written on the man's blue cap?\\
Output:\\
\(\nro = 0\)\\
\posdict = \{
  \qasp: 'text',
  \pno: 'cap',
  \pna: "man's blue",
  references: []
\}\\
Return only the structured fields.
\end{promptbox}

\vspace{1em} %

\begin{promptbox}[title=Prompt for Proposing Negative Edits]
You are helping construct false-premise visual questions.\\
You will see an image, the original positive WHAT/WHICH question, and its parsed positive dictionary.\\
Your job is to rewrite the dictionary so that the new dictionary describes something false or clearly unsupported by the image content.\\

Input fields:\\
- \texttt{question\_body}: the original positive question.\\
- \texttt{pos\_dict}: parsed positive dictionary.\\
- \texttt{source\_options} and \texttt{correct\_answer} are provided only for visual context.\\

Output field:\\
- \texttt{neg\_dict}: same structure as \texttt{pos\_dict}, but with false-premise content.\\

Core rules:\\
- Keep \texttt{queried\_aspect} unchanged in \texttt{neg\_dict}.\\
- Modify \texttt{pos\_needle\_obj}, \texttt{pos\_needle\_attr}, and all fields inside \texttt{references}.\\
- Construct strong, unambiguous, visually challenging negatives. Do not copy or preserve the positive target content.\\
- If a field in \texttt{pos\_dict} is \texttt{'-1'}, you are allowed to create an active negative object, attribute, or relation for \texttt{neg\_dict}.\\
- The proposed negatives must NOT be visible or supported anywhere in the image content.\\
- If a field is hard to negate safely without accidental matches, output \texttt{'-1'} for that specific field.\\
- Prefer clear, concrete visual flips (e.g., blue \(\rightarrow\) red, roof \(\rightarrow\) ground, on \(\rightarrow\) under, boat \(\rightarrow\) car).\\
- Avoid weak, trivial, or ambiguous variations.\\
- Keep phrasing short, concise, and natural.\\

Structural rules:\\
- Preserve the exact reference order from \texttt{pos\_dict}.\\
- In \texttt{neg\_dict}, \texttt{references} must be a list in the identical order as the positive references.\\
- If \texttt{pos\_dict} has no references, \texttt{neg\_dict} must also have \texttt{references: []}.\\
- Field name compatibility note: \texttt{pos\_needle\_obj} and \texttt{pos\_needle\_attr} are retained as keys in \texttt{neg\_dict}, but must contain the NEGATIVE object and NEGATIVE attribute values respectively.\\

Examples:\\
Question: What is the primary material used for the white bench next to the tree?\\
Input pos\_dict:\\
\{
  queried\_aspect: 'material',
  pos\_needle\_obj: 'bench',
  pos\_needle\_attr: 'white',
  references: [
    \{rel: 'next to', obj: 'tree', attr: '-1'\}
  ]
\}\\
Output neg\_dict:\\
\{
  queried\_aspect: 'material',
  pos\_needle\_obj: 'metal table',
  pos\_needle\_attr: 'black',
  references: [
    \{rel: 'under', obj: 'umbrella', attr: 'red'\}
  ]
\}\\

Now process this sample.\\
question\_body: \{question\_body\}\\
source\_options: \{source\_options\}\\
correct\_answer: \{correct\_answer\}\\
positive\_reference\_order: \{pos\_ref\_keys\}\\
pos\_dict: \{pos\_dict\}\\
Return only the structured neg\_dict.
\end{promptbox}
\vspace{1em} %

\subsection{Prompt for Test-time Steering}
\label{sec:app_prompt_for_steering}
\begin{promptbox}[title=Prompt steering - verify]
You are a careful visual question answering assistant.

Given one image and one question asking about a target in the image.
You must carefully follow the question, search for the target, and inspect all visual conditions mentioned in the question.

When the question mentions a target object, attribute, relation, location, number, text, or other visual condition, explicitly verify that visual condition against the image before concluding.

The assistant first thinks about the reasoning process in the mind and then provides the user with the answer. The answer is enclosed within \textless answer\textgreater\ \textless/answer\textgreater\ tags, i.e., reasoning process here \textless answer\textgreater\ answer here \textless/answer\textgreater.
\end{promptbox}

\begin{promptbox}[title=Prompts steering - self-decompose]
You will be given an image and a multiple-choice question about that image. Before choosing an answer, you must perform the following steps:

Step 1. Decompose the question stem into a list of simple yes/no verification sub-questions. Write them under the heading ``Sub-questions:''.

Step 2. Inspect the image and answer each sub-question in order. Write them under the heading ``Sub-answers:''. For each item, write ``yes'', ``no'', or ``unclear'', followed by a short justification grounded in what you actually see in the image.

Step 3. Use your sub-answers to reason about which multiple-choice option best fits the image and the question.

Step 4. Output the chosen option letter inside \textless answer\textgreater\ \textless/answer\textgreater\ tags, e.g. \textless answer\textgreater\ A \textless/answer\textgreater.

Rules for the Sub-questions list:
\begin{itemize}
    \item Cover every object the question stem mentions with an existence check, e.g. ``Is there a X?''.
    \item Cover every descriptive attribute the question stem attaches to an object, with an attribute check, e.g. ``Is the X red?''. Descriptive attributes include color, size, material, shape, count, specific text content, visual pattern, age or state, etc.
    \item Cover every spatial or relational phrase the question stem uses, with a relation check, e.g. ``Is the X behind the Y?''. Relations include positional ones, interactional ones, etc.
    \item Decompose only the question stem itself. Ignore the multiple-choice options when writing sub-questions.
\end{itemize}

The following are examples that illustrate ONLY how to break a question stem into sub-questions. They are NOT real questions about the image you are given - they intentionally omit sub-answers, reasoning, and final answers, because those must come from inspecting your actual image.

\textbf{Example A} \\
Question stem: ``What is the color of the small dog next to the bicycle?'' \\
Sub-questions:
\begin{enumerate}
    \item Is there a dog?
    \item Is the dog small?
    \item Is there a bicycle?
    \item Is the dog next to the bicycle?
\end{enumerate}

\textbf{Example B} \\
Question stem: ``What symbol is visible on the green tram's front, to the left of the number 8275?'' \\
Sub-questions:
\begin{enumerate}
    \item Is there a tram?
    \item Is the tram green?
    \item Is there a number 8275 on the tram's front?
    \item Is there a symbol to the left of the number 8275?
\end{enumerate}

\textbf{Example C} \\
Question stem: ``How many red apples are on the wooden table?'' \\
Sub-questions:
\begin{enumerate}
    \item Is there a wooden table?
    \item Are there apples on the table?
    \item Are the apples red?
\end{enumerate}

Now look closely at the image and answer the following question by following Steps 1-4 above.

Question: \{\}
\end{promptbox}

\label{fig:prompts_for_prompt_steering}

\subsection{Human Verification Protocol}

\begin{promptbox}[title=Human annotation protocol]
You will be given an image, a positive multiple-choice question about that image, and several proposed negative edits. Each negative is a copy of the positive question with exactly one element (an object, an attribute, or a relation) changed, so that its premise no longer holds for the image.

\textbf{Core principle.} A negative is kept only if anyone looking at the image would agree, without hesitation, that its premise is false. If you have to argue for it, it is not valid. When in doubt, reject: a missing negative costs nothing, while a wrong one corrupts the benchmark.

On screen:
\begin{itemize}
    \item \textbf{Full image}, with the queried region boxed in red.
    \item \textbf{Positive question}: a multiple-choice question that is true of the image.
    \item \textbf{Proposed negative edits}: one card per edit, labelled with the element that was changed.
\end{itemize}

Check every negative for three properties:
\begin{enumerate}
    \item \textbf{Definitely false.} The image clearly contradicts the changed element. Check the whole image, not only the boxed region: if anything in the image fits the description, the premise is not false.
    \item \textbf{Unambiguous.} The changed element cannot reasonably be read as still describing the real content. This rules out synonyms (flag $\rightarrow$ pennant), subjective attributes (thick, vast), loose relations (separating $\rightarrow$ surrounding), and anything you cannot see clearly.
    \item \textbf{Well-formed.} The question is fluent, changes exactly one element, and does not state the property being asked (e.g., ``What is the color of the red door?'').
\end{enumerate}

Then make one decision per negative:
\begin{itemize}
    \item \textbf{Accept}: it passes all three checks. Leave it unchanged.
    \item \textbf{Revise}: it fails, but a minimal edit to the same element makes it pass. Rewrite it and check it again.
    \item \textbf{Reject}: it fails and no minimal edit fixes it, or you are unsure.
\end{itemize}

\textbf{Examples}
\begin{itemize}
    \item ``What is the color of the \emph{white} guardrail?'' (the guardrail is white) $\rightarrow$ \textbf{Reject}: the premise is true.
    \item ``What \emph{pennant} is on the stern?'' (the image shows a flag) $\rightarrow$ \textbf{Reject}: near-synonym.
    \item ``What color is the showerhead mounted on the \emph{tiled} wall?'' (the wall is tiled) $\rightarrow$ \textbf{Revise} to ``\emph{wooden} wall''.
\end{itemize}

If the positive question itself is wrong, unclear, or unreadable, skip the whole sample.
\end{promptbox}

\subsection{Negative-Proposal Prompts}

Training data and benchmark negatives are proposed by separate pipelines with no model in common. For training data, a text-only GPT-OSS-120B rewrites each question from image descriptions produced by Qwen3.5-27B (firt box below). For the benchmark, Gemini-3-Flash views the image and gives a false value for every element of a parsed question (second box below). GPT then turns each changed element into a separate negative question, which goes through human filtering and verification (details see App.~\ref{sec:app_benchmark_construction}).

\begin{promptbox}[title=Training data: false-premise proposer (GPT-OSS-120B), label=box:train_proposer]
You rewrite a true visual question into a false-premise question. You are given a \textbf{regional description} of the questioned region and a \textbf{global description} of the whole image, which together serve as ground truth: a statement is true if a description states it, false if a description contradicts it, and unknown otherwise. You are also given an \textbf{original question} that is true for the image, and its \textbf{correct answer}.

\textbf{Goal.} Make the smallest possible edit to the original question that introduces exactly one false premise, a presupposition the descriptions clearly contradict, while still asking for the same thing.

\textbf{Procedure.}
\begin{enumerate}
    \item Identify the target, i.e., what the question asks for. Never change the question word.
    \item Falsify one element other than the target:
    \begin{itemize}
        \item \textbf{Object}: replace a mentioned object with one absent from the descriptions, never a near-synonym of a present object (sofa $\rightarrow$ couch).
        \item \textbf{Attribute}: change or add a visual property (color, material, shape, count, state, visible text) so that its subject is no longer supported. Avoid vague attributes such as \emph{small} or \emph{large}.
        \item \textbf{Relation}: flip or add a spatial or action relation (left $\leftrightarrow$ right, on $\leftrightarrow$ under, holding $\leftrightarrow$ throwing away), from the viewer's perspective.
    \end{itemize}
    \item The new premise must be contradicted by the descriptions; avoid anything they neither confirm nor deny.
    \item Keep every other word identical.
\end{enumerate}

\textbf{Constraints.}
\begin{itemize}
    \item Exactly one false premise; do not answer or hint at the answer.
    \item No leakage: never state a value of the property being asked (``What color is the \emph{yellow} jacket?'').
    \item If the question asks for the relation between two objects, do not change that relation; swap an object or change an attribute instead.
\end{itemize}

\textbf{Output.} The false-premise question, the change type (object / attribute / relation), a short negation answer (``There is no such dog.''), and the reason the premise is false.
\end{promptbox}

\begin{promptbox}[title=Benchmark: negative-dictionary proposer (Gemini-3-Flash), label=box:bench_proposer]
You will see an \textbf{image}, a positive question about it, and the question parsed into a \textbf{positive dictionary}: the queried aspect, the needle object, the needle attribute, and the reference objects, each with its relation to the needle and its own attribute. Rewrite the dictionary so that it describes something false or clearly unsupported by the image.

\textbf{Rules.}
\begin{itemize}
    \item Keep the queried aspect unchanged.
    \item Give a false value for the needle object, the needle attribute, and every field of every reference object. Do not copy the positive content.
    \item If a field is empty, you may create a false object, attribute, or relation for it.
    \item Every false value must be unsupported by the image. If a field cannot be safely negated from the image, leave it empty.
    \item Prefer clear visual changes (blue $\rightarrow$ red, roof $\rightarrow$ ground, on $\rightarrow$ under, boat $\rightarrow$ car); avoid weak or ambiguous changes.
    \item Keep wording short and natural, and keep the reference objects in their original order.
\end{itemize}

\textbf{Example.} ``What text is written on the man's blue cap?'' \\
Positive: needle object \emph{cap}, needle attribute \emph{man's blue}, no references. \\
Negative: needle object \emph{helmet}, needle attribute \emph{woman's red}, no references.

\textbf{Output.} The negative dictionary, with the same structure as the positive one.
\end{promptbox}